# Graph-in-the-loop inference decouples graph fidelity from language-model scale at two model sizes

Pedram Fard[1], Jiazi Tian[1], Cameron Cagan[1], Chirag J. Patel[2], Hossein Estiri[1]

[1] Department of Medicine, Massachusetts General Hospital, Boston, MA, USA

[2] Department of Biomedical Informatics, Harvard Medical School, Boston, MA, USA

Corresponding author: Hossein Estiri (hestiri@mgh.harvard.edu)

## Abstract

Language models that estimate clinical risk can name outcomes that evidence does not support. We evaluated graph-in-the-loop, in which knowledge-graph edges compatible with a patient’s record define the candidate answers, an empty set triggers abstention, and code attaches the citations of the selected edge. On a synthetic benchmark of environmental exposure risk, graph-in-the-loop produced no graph-unsupported outcomes among 200 exposed patients at 12 and 31 billion parameters, against 15–17% for retrieval-augmented generation and 32–36% for the model alone. At 12 billion parameters, graph-in-the-loop exceeded each 31-billion-parameter language-model comparator in grounded-answer yield and top-1 outcome recovery. In an exploratory analysis, filtering retrieved passages by the patient’s record also removed graph-unsupported outcomes. A deterministic graph lookup had higher top-3 outcome recovery, and corrupted evidence misled every system that received it. Under graph-in-the-loop, graph fidelity was the same at both sizes, but the graph needs a separate audit against its sources.

## Introduction

Large language models now score above the pass mark on medical licensing examination questions and conduct diagnostic dialogue that specialists rate favorably [1–3]. Their use in clinical risk estimation depends on whether each answer can be traced to evidence that applies to the patient in question. Language models also generate fluent statements without such support, a failure known as hallucination [4]. Environmental exposure risk shows why this matters. Extreme heat and extreme cold raise the risk of acute outcomes most in people with particular pre-existing conditions [5,6], and routine clinical records can show at scale how responses to heat differ between patient groups [7]. The supporting evidence is spread across thousands of studies. For each patient, the system should return three things: the likely outcome, the condition in the record that explains it, and the published evidence for that link. For a patient with chronic kidney disease who is exposed to extreme heat, the graph links the recorded kidney disease to acute renal failure, with 11 publications behind the link (for example, [8]).

We designed graph-in-the-loop for one decision, the choice of which patients to contact before a forecast heat wave, cold spell or wildfire smoke episode. A population health team in a health system or accountable care organization makes this choice from coded records. Each flag must therefore name the condition, the expected outcome and publications behind the link in a form that a care manager can check. Use at the point of care by a primary care physician or specialist would add requirements for timeliness and for uncoded clinical history, and we did not evaluate it.

Retrieval-augmented generation (RAG) conditions each answer on passages retrieved at query time [9]. Retrieval can substitute for parameters on knowledge-intensive language tasks [10,11]. Whether it can also substitute for model size in keeping answers within the evidence has received little study. In medicine, RAG improves question-answering accuracy across model families [12]. The passages remain unstructured text, however, and models can attach citations that do not support the statements they accompany [13]. Knowledge graphs encode entities and typed relations that a model can follow [14]. Graph-based methods now summarize document collections [15], explore graph paths during generation [16], retrieve relation paths that guide an answer [17] and restrict decoding to paths present in the graph [18,19]. In clinical prediction, GraphCare trains a graph neural network on a graph built for each patient, and KARE and DR.KNOWS add graph summaries or paths to a language model’s input [20–22]. GraphCare and KARE reported better predictions than baselines without a graph. DR.KNOWS did so when its model was fine-tuned or saw worked examples, with mixed results otherwise. In most of these designs the graph informs what the model sees, and the model can still return an answer that no path supports.

Agents alternate reasoning steps with actions such as tool calls and retrieval [23]. Biomedical agents plan analyses and query databases [24], and knowledge graphs serve agents as memory, as tools and as a guide for planning [25]. Path-constrained retrieval limits which graph nodes an agent may reach [26], KnowGuard consults a medical knowledge graph to decide when a clinical agent should abstain [27], and other studies prompt or train models to cite evidence or abstain [28,29]. Recent clinical systems use the graph closer to the final answer. One agent bounds its candidate diagnoses with a graph and abstains by fixed rules before an answer is generated [30]. CareGraph checks in code the evidence keys that its model cites [31], and a causal-graph framework for cardiovascular care scores the rate of unsupported claims [32]. The four components of the design we evaluate therefore have precedent: candidates bounded by a graph, abstention before generation, answers in a fixed format and evidence checked by code. To our knowledge, their combination has yet to be evaluated for the risk that an environmental exposure carries for an individual patient.

Here we evaluate graph-in-the-loop, which combines these components (Fig. 1). Code retrieves the knowledge-graph edges that are compatible with the patient’s record, and the language model selects its answer among them. An edge is admissible only when its prior condition, a coded diagnosis in the patient’s clinical history, appears in the baseline record, its exposure matches the patient’s exposure and its outcome is new to the patient. Code attaches the citations of the selected edge, and the system abstains without a model call when no admissible edge exists. An answer that selects an admissible edge is valid by construction, whatever the model’s parameters (Methods, Proposition 1). If the model keeps to the admissible set, grounding should not depend on model size, and we tested this at two sizes, 12 and 31 billion parameters. We separate two properties throughout this paper. Graph fidelity means that an answer is consistent with the patient’s record and with the reference graph, and this study measures it. Source fidelity means that the cited publications support the selected edge, and it depends on how the graph was built.

We evaluated the simplest configuration, one language-model call per patient with retrieval fixed, on a synthetic benchmark of environmental exposure risk. The comparators were the language model alone, RAG with and without filtering by the patient’s record, and a deterministic graph lookup.

# Results

## A benchmark with a known answer key and an explicit trust boundary

We compared three ways in which a language model can estimate a patient’s risk after an environmental exposure (Fig. 2a). The model alone answers from its parameters, with no evidence supplied. Flat RAG adds 20 text passages, each about one edge of the same graph for this exposure. They are ranked by text similarity to the patient’s conditions and are not restricted to those conditions. Under graph-in-the-loop, the model selects one admissible edge. A fourth condition, added post hoc, isolates patient filtering. This patient-filtered RAG receives exactly the edges that graph-in-the-loop receives, as flat passages with the flat RAG prompt. Two references used no language model: a graph lookup, which ranks the admissible edges by edge score, and frequency ranking, which orders outcomes by edge count.

Each exposure-attributable event lies on a graph path specific to the patient (Fig. 2b, Extended Data Table 2). We ran Gemma 4 at 12 billion (12B) and 31 billion (31B) parameters on a primary cohort of 200 exposed patients with 53 events, a counterfactual panel of 3,000 exposed patient-scenarios with 480 events, 433 of them on graph paths, and nine stress tests. In the primary cohort, where each patient had a candidate edge by design, the admissible set narrowed the candidate outcomes from 14 to 17 per exposure to a median of 6 (interquartile range 3 to 10; Fig. 1c).

The main endpoints measure graph fidelity in two parts. Patient compatibility asks whether the stated prior condition appears in the patient’s record and whether the exposure matches. Reference-graph validity asks whether the full (prior, exposure, outcome) triple exists in the reference graph. We did not score source fidelity. One stress test (E7) corrupts the evidence records to show how a system behaves when the records are wrong.

## Graph-in-the-loop produced no graph-unsupported outcomes

Graph-in-the-loop gave a strictly valid answer, with a recorded prior and a triple from the graph, for 200 of 200 eligible patients at both model sizes (95% CI for this grounded-answer yield, 0.982 to 1.000). It named no graph-unsupported outcome (0 of 200; 95% CI, 0 to 0.018), and all its citations were valid (Fig. 3a, Table 1, Supplementary Table 1). Flat RAG reached a grounded-answer yield of 0.805 at both sizes, and 16.5% and 15.3% of its answers named an outcome that no recorded condition reaches through the graph. The model alone reached yields of 0.570 and 0.550, with 36.2% and 32.5% graph-unsupported outcomes. Graph-in-the-loop exceeded flat RAG in grounded-answer yield by 0.195 at 12B (0.140 to 0.255) and at 31B (0.140 to 0.250). All eight main contrasts favoured graph-in-the-loop, and no bootstrap replicate crossed zero ($P < 0.001$ for each contrast; $P < 0.008$ after Holm adjustment).

Among the answers given on the counterfactual panel, path validity was 1.000 for graph-in-the-loop (1,626 answers at each size), 0.433 and 0.624 for flat RAG, and 0.347 and 0.324 for the model alone (Fig. 3b, Supplementary Table 4). These shares include answers in the 1,374 scenarios without a candidate edge, where no answer can be valid. In the 1,626 scenarios with a candidate edge, path validity was 0.800 and 0.867 for flat RAG and 0.625 and 0.576 for the model alone (Supplementary Table 10). Patient-filtered RAG also named no graph-unsupported outcome, but it attributed 50 and 36 answers to the wrong prior (path validity 0.969 and 0.976). On the primary cohort, flat RAG attached citations that did not belong to its stated edge in 28.0% of answers at 12B and 26.0% at 31B.

Rejecting invalid answers after generation recovered only part of these gains. A rejection-only validator kept the strictly valid flat RAG answers and treated all others as abstentions, which removes graph-unsupported outcomes by construction (Fig. 3c, Extended Data Table 7). Rejection cannot add valid answers, so grounded-answer yield stayed at 0.805 at both sizes on the primary cohort. Top-1 outcome recovery fell from 0.283 to 0.264 at 12B and from 0.302 to 0.283 at 31B, one event at each size, against 0.528 and 0.547 for graph-in-the-loop.

Filtering before generation did more (Extended Data Table 7). Patient filtering alone removed graph-unsupported outcomes at both sizes (0 of 200 and 0 of 184 answers) and raised grounded-answer yield over flat RAG by 0.155 (0.093 to 0.216) at 12B and 0.080 (0.024 to 0.136) at 31B. Graph-in-the-loop still exceeded patient-filtered RAG in grounded-answer yield, by 0.040 (0.015 to 0.070) and 0.115 (0.075 to 0.160), and in top-1 outcome recovery, by 0.208 (0.086 to 0.340) and 0.264 (0.122 to 0.408). For top-3 recovery, the difference was −0.075 (−0.208 to 0.050) at 12B and 0.245 (0.098 to 0.400) at 31B. The 31B patient-filtered model also declined 16 of 200 patients with candidate edges.

## Absent evidence led to abstention, and corrupted evidence misled every system that received it

Of the 3,000 counterfactual scenarios, 1,374 had no candidate edge. Graph-in-the-loop abstained in all 1,374 at both sizes (95% CI, 0.994 to 1.000; Fig. 3d). Flat RAG answered in all 1,374 with the 12B model and in 620 (45.1%) with the 31B model, and the model alone answered in 94.5% and 88.7%. Patient-filtered RAG also abstains on an empty set and made no call in these scenarios. E4 and E8 placed edges in the context without the retrieval step, so the abstention rule in code did not act and the model itself had to decline. With only irrelevant edges in context (E4), graph-in-the-loop answered for none of 200 patients, and flat RAG answered for 95.0% at 12B and 37.0% at 31B. With edges whose prior was absent from the record (E8), graph-in-the-loop again answered for none, and flat RAG for 98.0% and 51.0%. With distractor edges beside the true edges (E9), graph-in-the-loop chose no distractor, and flat RAG chose one for 19 and 12 of 200 patients.

Corrupted evidence showed where the protection of the design ends (Fig. 3d, Extended Data Table 3). In E7, each true edge kept its prior, exposure and evidence attributes but carried a placebo outcome that no patient path reaches. Graph-in-the-loop named the placebo for 200 of 200 patients at both sizes, as did the graph lookup. Flat RAG named it for 195 and 184 of 200 patients at 12B and 31B (195 of 198 and 184 of 184 answers). Graph fidelity therefore does not confer source fidelity.

Graph-in-the-loop answers also tracked the supplied records under other perturbations (Extended Data Table 3). With recorded conditions shuffled across patients (E1), they stayed valid for 116 of 116 patients with candidate edges at both sizes, whereas flat RAG validity fell to 0.485 and 0.678. The temporal guard blocked all 200 calls when the exposure followed the outcome window (E3). Removing evidence strength (E5) or effect size (E6) from the context left path validity at 1.000.

Table 1 | Grounding, outcome recovery and discrimination on the primary cohort (200 exposed patients, 53 events).

| Model | Condition | Grounded-answer yield | Graph-unsupported outcomes | Citation validity | Top-1 outcome | Top-3 outcome | AUROC |
|---|---|---|---|---|---|---|---|
| 12B | Graph-in-the-loop | 1.000 (0.982–1.000) | 0.000 (0.000–0.018) | 1.000 | 0.528 (0.400–0.667) | 0.585 (0.457–0.721) | 0.510 (0.424–0.595) |
| 12B | Flat RAG | 0.805 (0.745–0.860) | 0.165 (0.115–0.220) | 0.720 (0.655–0.780) | 0.283 (0.167–0.400) | 0.604 (0.469–0.740) | 0.474 (0.392–0.554) |
| 12B | Patient-filtered RAG | 0.960 (0.930–0.985) | 0.000 (0.000–0.018) | 0.910 (0.869–0.949) | 0.321 (0.196–0.451) | 0.660 (0.527–0.787) | 0.481 (0.392–0.567) |
| 12B | LLM alone | 0.570 (0.500–0.640) | 0.362 (0.295–0.427) | Not applicable | 0.151 (0.057–0.255) | 0.377 (0.250–0.510) | 0.503 (0.421–0.592) |
| 31B | Graph-in-the-loop | 1.000 (0.982–1.000) | 0.000 (0.000–0.018) | 1.000 | 0.547 (0.410–0.684) | 0.755 (0.635–0.872) | 0.579 (0.484–0.663) |
| 31B | Flat RAG | 0.805 (0.750–0.860) | 0.153 (0.102–0.206) | 0.740 (0.677–0.800) | 0.302 (0.182–0.429) | 0.491 (0.357–0.630) | 0.499 (0.409–0.573) |
| 31B | Patient-filtered RAG | 0.885 (0.840–0.925) | 0.000 (0.000–0.020) | 0.924 (0.884–0.961) | 0.283 (0.167–0.404) | 0.509 (0.370–0.650) | 0.515 (0.419–0.598) |
| 31B | LLM alone | 0.550 (0.475–0.620) | 0.325 (0.262–0.393) | Not applicable | 0.151 (0.061–0.259) | 0.321 (0.192–0.452) | 0.499 (0.406–0.582) |
| None | Graph lookup | 1.000 (0.982–1.000) | 0.000 (0.000–0.018) | 1.000 | 0.566 (0.431–0.700) | 0.792 (0.680–0.904) | 0.581 (0.501–0.665) |
| None | Frequency | 0.815 (0.760–0.865) | 0.185 (0.135–0.240) | Not applicable | 0.189 (0.094–0.298) | 0.434 (0.304–0.569) | 0.500 |

Intervals are exact Clopper–Pearson intervals for proportions of 0 or 1 and patient-clustered bootstrap intervals otherwise. Graph-unsupported outcomes are expressed among answers given. The generator’s own event probability reaches an AUROC of 0.575 on this cohort.

## Graph-in-the-loop kept the same graph fidelity at 12B and 31B parameters

Under graph-in-the-loop, graph fidelity was the same at both model sizes (Fig. 4a,b). The comparators gained little from a 2.6-fold increase in parameters on the primary cohort (Table 1). Flat RAG improved more on the counterfactual panel, mainly because it abstained more often without evidence (0 at 12B, 0.549 at 31B). Path validity rose by 0.191 (0.174 to 0.207) over all answers and by 0.067 (0.052 to 0.083) in scenarios with a candidate edge (Supplementary Table 10). On each of these measures it remained below the 12B graph-in-the-loop model.

In exploratory comparisons across architecture and model size, 12B graph-in-the-loop exceeded each 31B comparator in grounded-answer yield on the primary cohort and in top-1 outcome recovery on both datasets (Fig. 4e, Extended Data Table 8). On the primary cohort, the gain in yield was 0.195 over 31B flat RAG, 0.115 over 31B patient-filtered RAG and 0.450 over the 31B model alone. The gains in top-1 recovery were 0.226, 0.245 and 0.377, and all six intervals excluded zero. Against 31B flat RAG, the top-3 difference was 0.094 (−0.021 to 0.218) on the primary cohort and 0.067 (0.005 to 0.125) on the 433 counterfactual path events. The AUROC difference on the counterfactual panel was close to zero (−0.009, −0.049 to 0.026).

Scale improved selection among admissible edges on some endpoints. Graph-in-the-loop top-3 recovery rose from 0.585 to 0.755 on the primary cohort (difference 0.170, 0.074 to 0.279) and from 0.543 to 0.702 on counterfactual path events (Fig. 4d, Extended Data Fig. 2b). On the primary cohort, top-3 recovery fell with scale for flat RAG, from 0.604 to 0.491 (difference −0.113, −0.216 to −0.020), and for patient-filtered RAG, from 0.660 to 0.509 (−0.151, −0.273 to −0.022). At a fixed size of 12B, graph-in-the-loop exceeded flat RAG in yield and top-1 recovery on both datasets, whereas the top-3 differences had intervals spanning zero (Extended Data Fig. 2a, Supplementary Table 8).

## A deterministic graph lookup set the reference for outcome recovery

The graph lookup matched graph-in-the-loop on grounding and had higher top-3 outcome recovery (Table 1, Fig. 4c,d). On the primary cohort, lookup top-3 recovery was 0.792, against 0.585 for 12B and 0.755 for 31B graph-in-the-loop. For counterfactual path events, lookup top-1 and top-3 recovery were 0.413 and 0.734, against 0.390 and 0.543 for 12B and 0.397 and 0.702 for 31B graph-in-the-loop. The intervals of the paired top-3 differences excluded zero at 12B on both datasets and at 31B on the counterfactual panel, and those of the top-1 differences did not (Supplementary Table 8). The generator draws outcomes with a softmax over the edge scores that the lookup ranks, so the benchmark favours the lookup by construction.

Two post hoc analyses without model calls tested the edge score and the relation types behind the lookup. On the counterfactual path events, top-3 recovery was 0.734 with the original score, 0.727 with equal weights, 0.677 without effect size and 0.642 with the evidence grade alone (Supplementary Table 16). Of the 1,139 edges from which the benchmark draws, 198 include effect modification among their relation types. With only these edges, 102 of 200 patients in the primary cohort and 2,154 of 3,000 counterfactual scenarios had no candidate edge, against none and 1,374 with all edges. Top-3 recovery on the path events fell to 0.268, because 300 of the 433 path events lost their outcome from the candidate set (Supplementary Table 15).

## Exploratory analysis of event identification

On the counterfactual panel, we counted grounded event detections, defined as true events flagged on a strictly valid path with the realized outcome in the top three. Under the frozen decision threshold, 12B graph-in-the-loop produced 47 per 1,000 scenarios, against 46 for 31B flat RAG and 35 for the 31B model alone (Fig. 5a). The counts under each model’s own event call were 48, 36 and 26. Two 12B comparators detected more events, with 50 for flat RAG under its own call and 64 for patient-filtered RAG under its frozen threshold, and the graph lookup reached 106. Graph-in-the-loop raised no invalid-path false positives across its 1,717 flags at both sizes. The 31B model alone flagged 92.2% of scenarios and raised 1,664 such false positives (Extended Data Table 5; Supplementary Table 9 for the primary cohort). When each condition flagged its highest-risk 20% of scenarios, 12B graph-in-the-loop captured 34.5% of events, against 30.2% for 31B flat RAG (Fig. 5b; difference 4.3 percentage points, −0.1 to 8.3), 39.2% for 31B patient-filtered RAG (−4.7 points, −9.3 to −0.7) and 39.8% for the graph lookup. Most of the gain over flat RAG reflects abstention in scenarios without a candidate edge (Supplementary Note 1).

## Ranking outcomes supported by withheld publications

In a separate task, the conditions other than patient-filtered RAG ranked candidate outcomes for 500 queries, and we scored the rankings against 616 publications withheld from graph construction (Extended Data Fig. 1, Supplementary Note 2). Across all queries, mean reciprocal rank (MRR) at 12B was 0.786 for graph-in-the-loop and 0.791 for flat RAG (difference −0.005, −0.030 to 0.018; Supplementary Table 7), and the graph lookup reached 0.801. On new findings absent from the training graph, graph-in-the-loop exceeded flat RAG (0.297 against 0.228) and trailed both the model alone (0.338) and frequency ranking (0.328). Its MRR on new findings was lower at 31B (0.272). For replicated findings it trailed flat RAG slightly (0.825 against 0.864). An outcome without support in the withheld publications may still be correct.

# Discussion

Restricting a language model’s candidate answers to the knowledge-graph edges compatible with a patient’s record made graph fidelity independent of model size, at two sizes of one model family. On the primary cohort and the counterfactual panel, graph-in-the-loop named no graph-unsupported outcome and abstained whenever no candidate edge existed. At 12B it also exceeded each 31B comparator in grounded-answer yield and top-1 outcome recovery. This protection comes from the patient-specific admissible set. Filtering by the patient’s record before generation removed graph-unsupported outcomes on its own, whereas rejecting invalid flat RAG answers after generation did so at the cost of outcome recovery. The structured edges and the selection instruction added grounded-answer yield, correct prior attribution and top-1 outcome recovery.

This protection ends at the graph. Source fidelity depends on the validity, completeness and interpretation of the epidemiological evidence behind each edge. When E7 replaced true outcomes with a placebo, graph-in-the-loop, the graph lookup and flat RAG all followed the corrupted records. In our pipeline, a language model adjudicated each finding from the title and at most one sentence of the abstract, and the audit addressed only the types of prior condition. Adjudication of a sample of triples against their full sources is the next safeguard to add. Over a longer horizon, the environmental health community could curate an ontology-grounded probabilistic knowledge graph of exposure, biomarker and outcome relationships, with effect estimates, uncertainty and provenance attached to each relationship [33].

Model parameters and the graph contributed to different parts of the task. The graph fixed the outcomes with support, and scale refined the choice among them. Earlier work showed that retrieval can substitute for parameters in accuracy. A 7.5-billion-parameter model with retrieval matched models with 25 times more parameters on language modelling, and an 11-billion-parameter retrieval-augmented model exceeded a 540-billion-parameter model on few-shot question answering [10,11]. Our results extend this observation to graph fidelity. For clinical deployment, a curated, versioned graph may therefore make the answers of a smaller model easier to audit. Two sizes of one model family cannot establish a scaling relation like those reported for loss against parameters, data and compute [34], and parameter count is an incomplete measure of compute. Replication across model families and a wider range of sizes, with measured memory, latency and token use, will show how far this result holds.

The contribution of graph-in-the-loop is the combination of known components for individual patient risk (Fig. 1b). Four features distinguish the present design. First, the candidate set comes from the patient’s own record, whereas the knowledge-guided agent of Abbasian and colleagues builds its candidates from the facts stated in a query [30]. Second, an empty candidate set produces abstention before any model call. KnowGuard and the knowledge-guided agent also abstain on graph evidence [27,30]. Third, code attaches the citations of the selected edge, whereas in CareGraph the model writes evidence keys that code validates afterwards [31]. Citations that followed the outcome alone did not match the stated edge in 26% to 28% of answers under flat RAG and in 8% to 9% under patient-filtered RAG. Fourth, graph-in-the-loop addresses the risk of an environmental exposure for one patient over a graph built from the epidemiological literature. Earlier systems address question answering, diagnosis, clinical prediction and longitudinal summaries.

The schema does not enforce the admissible set at decoding, yet all 1,626 counterfactual answers at each size matched a supplied edge in full. A check in code would make this property independent of the model (Methods, Proposition 1). A fallback to the nearest available edge would answer more patients at the cost of this guarantee. For example, accepting a prior condition that shares only its body system with a recorded condition would supply an edge in 827 of the 1,374 scenarios without one, although many of these matches are clinically distant, such as appendicitis with hepatic failure. The value of such a fallback is a question for future evaluation.

The deterministic graph lookup sets a second boundary. It matched graph-in-the-loop on grounding and had higher top-3 outcome recovery, so on coded records with a curated graph our results favour deterministic retrieval. The case for a language model rests on capabilities outside this benchmark, such as reading uncoded notes, reconciling conflicting evidence and explaining an estimate. Mandarapu and Kunkunuru report a consistent pattern in two other domains: deterministic graph primitives outperformed language-model querying on questions that the graph could answer in industrial asset operations [35], and knowledge-graph grounding improved clinical question answering only when the decisive fact lay outside the model’s training [36]. The paths in this benchmark are one edge long and the system makes one model call per patient, so multi-hop composition over the graph and multi-agent implementations [37] remain untested.

The event-identification results bear on the outreach decision. Each graph-in-the-loop flag carried an edge and up to three of its citations, so the care team can start to check it against the literature. The code does not rank the citations, so the most direct source can be missing. For OpenEvidence, a retrieval-augmented clinical tool, an evaluation of 4,979 references confirmed none as fabricated, found attribution errors in three abstracts, and did not assess whether they support the tool’s claims [38]. Much of the advantage of graph-in-the-loop came from abstaining where the benchmark places only background events, and this depends on the generating assumptions. A 12B model also needs less memory and compute than a 31B model, which matters when models run on local infrastructure to keep patient data private [39]. The graph is versioned apart from the model, so new evidence can enter without retraining, and each answer remains traceable to its graph version. This could support precision environmental health, an emerging field that uses environmental and molecular data to develop new ways to prevent disease [40].

Several limitations remain. The benchmark is synthetic, and its exposure-attributable events lie on graph paths by construction. It measures fidelity to supplied evidence and makes no claim about clinical prediction. On counterfactual scenarios with a candidate edge, AUROC for the language-model conditions fell between 0.500 and 0.571 against an oracle reference of 0.584, which leaves little room to separate them. The three benchmark exposures have a short outcome window, and exposures that act over months or years would need a different temporal rule. The graph admits effect modification, susceptibility, qualitative vulnerability, stratified estimates and care disruption alike, although these relation types differ in the inference they support. Qualitative vulnerability is the only support for 2,218 of the 4,688 edges (47%). For more than a third of the edges, the stored explanation of the adjudicating model, which covers one finding per edge, says that the source text does not name or directly link the prior condition, the exposure or the outcome (keyword search). We did not compare the graph with the high-risk groups named in clinical and public health guidance. Graph-in-the-loop inherits the coverage of its graph: on withheld findings absent from the training graph it trailed the model alone, consistent with knowledge in model parameters that the graph had yet to capture. Prospective discovery of new associations requires a separate design. We tested Gemma 4 with one call per patient and fixed retrieval; models that reason before they answer and agents that retrieve in several steps remain to be tested. Flat RAG differed from graph-in-the-loop in filtering, representation and selection instruction at once. Patient-filtered RAG separated filtering from the other two, and a condition that adds the edge-selection instruction to filtered passages would separate those. Validation in electronic health records will test whether graph fidelity translates into clinical benefit. Such a study can link exposures to residential location through a national repository of extreme heat and cold events [41], already linked to blood pressure measurements in community health centres [7], and can take outcomes from later encounters.

In this benchmark, graph-in-the-loop decoupled graph fidelity from model scale across two sizes of one model family. Two questions remain for any deployment: whether the graph is correct, and what the language model adds beyond deterministic retrieval. Graph-in-the-loop may extend to other settings in which a model must justify an individual-level judgement with an auditable body of evidence, such as drug-interaction checking and trial eligibility screening.

# Methods

## Knowledge graph

We built the evidence base with the GridEX pipeline, which retrieves PubMed abstracts on environmental exposures. A language model then reads the title of each publication, one sentence of its abstract and any effect estimate that a pattern search found in that sentence. When no single sentence met the search rules, the model read the title alone. It adjudicates findings in which a pre-existing condition modifies the risk an exposure carries for an acute outcome or marks a group at higher risk. These findings include effect modification, susceptibility, qualitative vulnerability, stratified estimates and care disruption. These relation types differ as evidence: an association observed within one subgroup does not by itself establish that the subgroup is differentially susceptible to the exposure. Each adjudicated finding becomes a directed triplet (prior condition, exposure, outcome), with prior conditions and outcomes coded to Clinical Classifications Software Refined (CCSR) categories [42] or to utilization outcomes. The edges carry their relation types, an evidence strength grade, the number of supporting PubMed identifiers (PMIDs), the median relative-risk-like effect across supporting studies and a risk index weight. The language model assigned each finding its relation type, and an edge can carry several types because it pools findings from several publications. Qualitative vulnerability appears on 4,095 of the 4,688 edges, susceptibility on 1,652, effect modification on 1,351, stratified estimates on 895 and care disruption on 26 (Supplementary Table 14). Building a network from heterogeneous sources by defining nodes, linking them and weighting the links is a step common to many domains, from physical network modelling [43] and machine learning [44] to medical reasoning [45]. The graph spans 11 exposure categories, 145 prior conditions and 26 outcomes (Supplementary Methods 1).

The graph before the prior-type audit contained 4,980 edges supported by 3,074 publications. Before the model runs reported here, we applied a prior-type audit to the 665 edges whose prior was an outcome or utilization code. We removed the 171 edges whose prior was all-cause mortality, which cannot describe a living patient’s baseline. The audit also removed the 121 edges whose prior was an emergency department visit, because the extraction conflated a visit in the patient’s history with the acute encounter that the source studies measured. Other utilization priors, such as hospitalization and intensive care, describe states that can precede exposure and stayed in the graph. After these removals the reference graph, knowledge graph version 1.0, retained 4,688 unique triplets supported by 3,032 publications. The audit addressed prior types and did not adjudicate the source support for each retained triplet. Of the retained triplets, 2,504 linked two CCSR categories and received a composite edge score, $s = 0.50w + 0.30q + 0.20v$. Here $w$ scales effect size where a study reports one, $q$ maps the strongest evidence grade to 1.0 (high), 0.6 (moderate) or 0.3 (low), and $v$ scales evidence volume (Supplementary Methods 2). The candidate edges in the benchmark come from the 1,139 of these edges that carry extreme heat, extreme cold or wildfire smoke. Effect size is not a measure of evidence strength, and publication counts can overstate independent replication. We use the score to order candidate edges in the benchmark generator and the graph lookup, and we do not interpret it as a grade of evidence.

The benchmark used three exposures, extreme heat, extreme cold and wildfire smoke. We chose them because they are climate-related hazards with documented risks for people with pre-existing conditions [5,6,46], and because heat and cold link to our own exposure research, which produced a national repository of extreme heat and cold events [41]. Extreme heat has the most edges of the 11 categories (882), extreme cold the second most (723) and wildfire smoke the seventh most (338), together 1,943 of the 4,688 edges (Supplementary Table 13). They are acute hazards. The results therefore do not represent long-term exposures or the other categories in the graph, which include other forms of air pollution, storms and floods.

## Problem formulation

We write the reference graph as a set of directed edges $\mathcal{G}$. Each edge $e$ links a prior condition $\text{prior}(e)$ and an exposure $\text{exp}(e)$ to an outcome $\text{out}(e)$, and it carries an edge score $s(e)$ and the PubMed identifiers that support it, $\text{PMIDs}(e)$. A patient $p$ has a baseline record $R_p$ of coded conditions on day $t_0$, an exposure $x_p$ on day $t_x$ and an outcome window that closes on day $t_y$. We write $\mathcal{Y}$ for the set of outcome codes and $\mathcal{Y}(x)$ for the outcomes that some edge with exposure $x$ reaches. For each exposed patient, a system returns an answer $\hat{y} = (y, r, \pi, C)$, with an outcome $y$, the prior condition $r$ it states as the reason, an event probability $\pi$ and a citation set $C$, or it abstains, written $\emptyset$. The admissible set of patient $p$ is

$$A(p) = \{ e \in \mathcal{G} : \text{prior}(e) \in R_p, \text{exp}(e) = x_p, \text{out}(e) \notin R_p, t_0 < t_x < t_y \} \tag{1}$$

An answer is strictly valid when $r \in R_p$ (patient compatibility) and $(r, x_p, y) \in \mathcal{G}$ (reference-graph validity). Its citations are valid when $C \subseteq \text{PMIDs}(e)$ for the edge $e$ that carries $(r, x_p, y)$. Because each triple appears once in $\mathcal{G}$, we write $\text{edge}(r, y)$ for the edge in $A(p)$ with prior $r$ and outcome $y$, when it exists.

The conditions differ in what the language model $\text{LM}_\vartheta$, with parameters $\vartheta$, receives and in where its answer may fall:

$$\text{LLM alone:} \quad (y, r, \pi) = \text{LM}_\vartheta(R_p, x_p, \mathcal{Y}(x_p)), \; C = \emptyset \tag{2}$$

$$\text{Flat RAG:} \quad (y, r, \pi) = \text{LM}_\vartheta(R_p, x_p, P_{20}(R_p, x_p)) \tag{3}$$

$$\text{Patient-filtered RAG:} \quad (y, r, \pi) = \text{LM}_\vartheta(R_p, x_p, \text{text}(A(p))) \tag{4}$$

$$\text{Graph-in-the-loop:} \quad (y, r, \pi) = \text{LM}_\vartheta(R_p, x_p, A(p)), \; e^* = \text{edge}(r, y), \; C \subseteq \text{PMIDs}(e^*) \tag{5}$$

$$\text{Graph lookup:} \quad e^* = \text{argmax}_{e \in A(p)} \, s(e), \; (y, r) = (\text{out}(e^*), \text{prior}(e^*)), \; C \subseteq \text{PMIDs}(e^*) \tag{6}$$

Here $P_k(R_p, x)$ denotes the $k$ passages for exposure $x$ that rank highest by text similarity to the conditions in $R_p$ and the exposure, and $\text{text}(\cdot)$ renders edges as flat passages. Under equations (2) to (4) the prompt asks for a listed outcome or one named in a passage, but decoding allows any outcome in $\mathcal{Y}$; flat and patient-filtered RAG take citations from the passage that names the selected outcome. Conditions (4) to (6) abstain when $A(p) = \emptyset$. For patient-filtered RAG, $A(p)$ restricts the context but does not bind the stated prior to the outcome, which is consistent with the wrong-prior answers reported in Results.

**Proposition 1** (grounding by construction). If the graph-in-the-loop answer satisfies $e^* \in A(p)$, the answer is strictly valid and its citations are valid, for any parameters $\vartheta$.

*Proof.* By equation (1), $e^* \in A(p)$ gives $r = \text{prior}(e^*) \in R_p$ and $\text{exp}(e^*) = x_p$, so $(r, x_p, y) = (\text{prior}(e^*), \text{exp}(e^*), \text{out}(e^*))$ is an edge of $\mathcal{G}$. Attribution takes $C$ from $\text{PMIDs}(e^*)$, which gives citation validity. Neither step evaluates $\text{LM}_\vartheta$. ■

The proposition places the guarantee in its premise. In the experiments reported here, the output schema enforced field names and types, the prompt asked the model to choose within $A(p)$, and offline evaluation verified membership; the premise was met in each graph-in-the-loop answer on the primary cohort and the counterfactual panel. A membership check in code that abstains whenever $(r, y)$ names no edge in $A(p)$ would make the guarantee unconditional, converting such answers to abstentions.

With an index on (prior, exposure), building $A(p)$ costs $O(|R_p| \cdot d)$, where $d$ is the largest number of edges that share a prior and an exposure, and the system makes at most one model call per patient. On the primary cohort, $|A(p)|$ had a median of 6 edges (interquartile range 3 to 10; maximum 29), so prompt length grows with the patient’s record and the local evidence and stays bounded independent of $|\mathcal{G}|$ (Fig. 1c).

## Graph-in-the-loop architecture

Graph-in-the-loop asks a language model to choose its answer among knowledge-graph edges compatible with the patient’s record (Fig. 1a). Deterministic code builds the admissible set and handles attribution; the language model selects within the set. In the experiments reported here, the model made one schema-constrained call per patient with retrieval fixed. The architecture has four runtime stages, followed by offline evaluation (Algorithm 1).

**Algorithm 1 |** Graph-in-the-loop inference for one exposed patient.

**Input:** record $R_p$, exposure $x_p$, dates $t_0$, $t_x$, $t_y$; graph $\mathcal{G}$; frozen model $\text{LM}_\vartheta$; output schema $\sigma$

**Output:** answer $\hat{y} = (y, r, \pi, C)$, or $\emptyset$

**if not** $t_0 < t_x < t_y$ **then return** $\emptyset$ ▷ *temporal guard, no model call*

$A \leftarrow \{ e \in \mathcal{G} : \text{prior}(e) \in R_p, \text{exp}(e) = x_p, \text{out}(e) \notin R_p \}$ ▷ *retrieval*

**if** $A = \emptyset$ **then return** $\emptyset$ ▷ *gate, no model call*

$(y, r, \pi) \leftarrow \text{LM}_\vartheta(R_p, x_p, A; \sigma)$ ▷ *selection, one model call*

$e^* \leftarrow \text{edge}(r, y)$ in $A$ ▷ *attribution, deterministic*

$C \leftarrow$ up to three of $\text{PMIDs}(e^*)$, or $\emptyset$ when no edge in $A$ carries $(r, y)$

**return** $(y, r, \pi, C)$

1. Retrieval (deterministic). For an exposed patient, the pipeline returns the reference-graph edges whose prior condition appears in the patient’s baseline record, whose exposure matches the patient’s exposure and whose outcome is not already in the record. Each edge enters the prompt as a structured record with its prior, exposure, outcome, relation types, evidence strength, PMID count, median relative-risk-like effect and risk index weight.

2. Gate (deterministic). When retrieval returns no edge, the system abstains without a model call. A temporal guard abstains, also without a call, when the exposure does not fall strictly between the baseline and outcome dates.

3. Selection (language model). The model receives the patient record, the exposure and the structured edges and returns a JSON object that names the matched prior condition, the selected outcome, a ranked list of scored candidate outcomes, an event probability, a binary event call and a short explanation. A schema enforces the fields and their types at decoding (Supplementary Methods 4). The schema does not enforce membership of the stated prior and selected outcome in $A(p)$, and the model can, in principle, state a prior that does not carry the selected outcome (Proposition 1).

4. Attribution (deterministic). The pipeline maps the stated prior $r$ and selected outcome $y$ to the supplied edge $e^* = \text{edge}(r, y)$ and attaches the first three of its PMIDs, or all when there are fewer. The stored order does not rank PMIDs by relevance. The model never writes citations. Offline evaluation, outside the runtime, then checks the stated prior against the baseline record and the full triple against the reference graph.

Two ablations removed fields from the structured edges: evidence strength (E5) and effect size with risk index weight (E6).

## Comparator conditions

All comparators used the patients, models, decoding settings, output schema and shared rules of graph-in-the-loop (Extended Data Table 1). Flat RAG received 20 passages for the patient’s exposure as unstructured text. Each passage holds the first 600 characters of the explanation that the adjudicating model wrote for one finding of a graph edge, with the outcome code and label of that edge (Supplementary Methods 3). The passages were ranked by text similarity (BM25) to the patient’s baseline conditions and exposure, and they were not restricted to edges whose prior condition is in the record. The prompt asked for an outcome named in a passage and a prior condition from the record. Patient-filtered RAG received exactly the admissible edges of graph-in-the-loop, each as a flat passage carrying only its passage text, outcome code and label. It used the flat RAG prompt, with only the retrieval sentence changed; an empty admissible set produced abstention without a model call. The language model alone received the patient record, the exposure and a list of the outcome codes for that exposure, without evidence, and was asked to select an outcome from the list. Decoding did not enforce these instructions in any condition. Each model could decline to answer, but only the graph-in-the-loop prompt told it to do so when no supplied edge applies to the patient. Two references used no language model: the graph lookup ranked candidate outcomes by edge score over the retrieved edges, and frequency ranking ordered outcomes by their edge count for the exposure. Shared rules applied to all conditions: an unexposed patient received no model call and no exposure-attributable event, the temporal guard applied before any call, and no condition was offered an outcome already in the baseline record.

For a post hoc component comparison, we applied a rejection-only validator to the existing flat RAG answers. The validator kept an answer only when its stated prior appeared in the baseline record and its triple appeared in the reference graph, and it treated all other answers as abstentions (Extended Data Table 7). This analysis used the recorded answers and made no new model calls. Patient-filtered RAG ran on the threshold-selection cohort, the primary cohort (seeds 42 to 44) and the counterfactual panel.

## Models and inference

We ran Gemma 4 12B and Gemma 4 31B [47] locally through Ollama (version 0.34.4) and recorded each model’s digest and quantization in the run manifests (Q4_K_M for both models; 11.9 and 30.7 billion parameters). Decoding used temperature 0, top-p 1, top-k 1, a 16,384-token context window, a 900-token output limit, thinking disabled and JSON-schema output, with one retry after a parse failure. Seed 42 was the primary seed, and seeds 43 and 44 replicated the language-model conditions on the primary cohort (Supplementary Table 5) and the withheld-publication experiment; at temperature 0 these replicates measure run-to-run variation of the serving stack. Each run manifest records the SHA-256 hashes of its prompt, configuration, schema, code and inputs (Supplementary Methods 11, Supplementary Table 11).

## Simulated benchmark

We designed the benchmark to measure whether an inference condition uses supplied evidence correctly. Causal effects of environmental exposures on acute outcomes are difficult to establish in real records, so a synthetic cohort with known generating paths gives an answer key that real data cannot. The benchmark therefore tests graph fidelity, and clinical prediction lies outside its scope.

A generator (version 1.0, seed 20260824; negative-control seed 20260830) created patients with CCSR-coded baseline conditions, assigned exposures and drew acute outcomes from the reference graph. For an exposed patient with at least one candidate edge, the event probability was

$$p = \min(0.45, 0.03 + 0.32 \max_k s_k + 0.03 \min(m - 1, 2))$$

where $s_k$ is the score of the best path to outcome $k$ and $m$ is the number of distinct prior conditions that carry these paths. The realized outcome followed a softmax over these path scores at temperature 0.20. Exposed scenarios without a candidate edge and unexposed patients carried a background event probability of 0.03. Timelines placed the baseline record on day 0, the exposure on day 1 and the outcome window on day 7. All 83 generation checks passed, including checks that each exposure-attributable event lies on a path specific to the patient, that counterfactual probabilities recompute exactly and that each baseline code carries exactly one label (Supplementary Methods 5). The generator uses the edge score that the graph lookup ranks by, which favours the lookup on outcome ranking. Each baseline code is paired with its CCSR label by code.

## Datasets and stress tests

The primary cohort (B) contained 1,000 patients, 200 of them exposed (82 extreme heat, 75 extreme cold, 43 wildfire smoke), with 53 exposure-attributable events and 34 background events among unexposed patients. A threshold-selection cohort (CAL) drew 200 further exposed patients, with 62 events, and served to set event thresholds; we report its results for completeness. The counterfactual panel (D) assigned four scenarios to each of 1,000 patients (no exposure, extreme heat, extreme cold and wildfire smoke), yielding 3,000 exposed scenarios with 480 events. Of these, 1,626 scenarios had at least one candidate edge and contained 433 path events; the 1,374 scenarios without one contained 47 background events.

Nine stress tests reused the primary cohort’s answer key (Extended Data Table 2, Supplementary Methods 7). E1 shuffled baseline condition sets across patients, and E2 shuffled exposure labels among exposed patients. E3 placed the exposure after the outcome window to test the temporal guard. E4 replaced the context with irrelevant edges from another exposure whose priors were absent from the record, and E8 supplied edges for the patient’s exposure whose priors were absent from the record; in both, each model was called and the correct behaviour is abstention. E5 and E6 removed evidence strength and effect fields. E7 relabelled each true edge with a placebo outcome that no patient path reaches, keeping the prior, exposure and evidence attributes, so that any answer scores as graph-unsupported and the test probes trust in the supplied records. E9 added an equal number of distractor edges whose outcomes no baseline condition reaches. Three answer-key checks (C, E4K and E7K) verified that the evaluator penalizes permuted or substituted answers.

## Withheld-publication experiment

The withheld-publication experiment tested whether each condition ranks outcomes that publications withheld from graph construction support. We split the 3,074 publications into 2,458 training and 616 withheld publications and rebuilt the graph from the training set, which retained 4,262 edges after the audit rule. From 1,380 patient-exposure rows, we then generated 500 ranking queries, each pairing a prior condition with an exposure and holding 26 candidate outcomes (13,000 candidates in total). A candidate counted as relevant when withheld publications supported its edge: 426 relevant edges were new findings absent from the training graph, and 1,446 replicated a training edge. The strata overlapped at the query level: 409 queries had at least one replicated candidate and 273 had at least one new candidate. Labels, strata and withheld evidence counts stayed hidden from the models. In this task, each condition scored the full candidate list for a query from the query and the training-graph topology; this ranking configuration differs from the patient-level selection task and allows graph-in-the-loop to rank outcomes without a training edge (Supplementary Methods 6). Candidates a model did not rank entered the bottom of its list in the order of the graph lookup; a sensitivity analysis broke ties and ordered unranked candidates at random over 200 permutations (Supplementary Table 12). In each condition, rank order followed score order, with no ties among ranked candidates.

## Endpoints

The main family comprised two endpoints on the primary cohort, grounded-answer yield and the graph-unsupported outcome rate, each compared between graph-in-the-loop and flat RAG and between graph-in-the-loop and the model alone at each model size, with paired, patient-clustered contrasts. All other contrasts are exploratory. The main family differs from the analysis configuration in the study repository, which names path validity among called events as the primary endpoint and lists grounded-answer yield as post hoc. On that endpoint, graph-in-the-loop reached 1.000 at both sizes, against 0.821 and 0.860 for flat RAG and 0.639 and 0.576 for the model alone (Supplementary Table 2). A strictly valid answer named a prior condition present in the patient’s baseline record and a (prior, exposure, outcome) triplet present in the reference graph. Grounded-answer yield divided strictly valid answers by eligible exposed patients. We classified each invalid answer into one of two categories. A graph-unsupported outcome named an outcome that no baseline condition reaches through the graph; the graph-unsupported outcome rate divided these by answers given. Wrong-prior attribution meant an answer that named a reachable outcome through a prior that does not carry the edge. Citation mismatch counted answers whose attached PMIDs did not belong to the stated edge, and citation validity is its complement among answers with citations (Supplementary Methods 8).

Other endpoints covered abstention, outcome recovery and discrimination. Abstention without evidence counted counterfactual scenarios without a candidate edge in which a condition declined to answer. Top-1 and top-3 recovery counted events whose realized outcome ranked first or among the first three, using the 433 path events on the counterfactual panel. Discrimination used the area under the receiver operating characteristic curve (AUROC) of the event probability, with abstentions scored as zero. The generator’s own probability gives an oracle reference: 0.575 on the primary cohort and 0.584 on the 1,626 counterfactual scenarios with a candidate edge. For the withheld-publication experiment we used MRR, normalized discounted cumulative gain (nDCG), mean average precision and recall at 1, 3 and 5 (Supplementary Tables 6, 6b and 12); within a stratum, relevant candidates from the other stratum counted as non-relevant.

## Frozen event-decision rule

An event was called when a condition named an outcome and its event probability met a threshold fixed on the threshold-selection cohort. The threshold maximized Youden’s J over the distinct probabilities that a condition and model produced on that cohort, with ties resolved to the higher value. When no threshold yielded J above zero, the threshold whose call count came closest to the cohort’s event count applied; this fallback did not apply in these runs (Supplementary Methods 9). Extended Data Table 4 lists all thresholds, and Supplementary Table 3 gives their bootstrap intervals. The selected thresholds define different operating regimes across conditions, so we report each model’s own event call beside them (Supplementary Table 2).

## Statistical analysis

For proportions of 0 or 1 among independent patients, we report exact Clopper–Pearson 95% confidence intervals. Abstention without evidence on the counterfactual panel can draw several scenarios from one patient, so we computed the exact interval with the 585 contributing patients as the sample size, a conservative choice for clustered data. Otherwise we estimated 95% CIs with a patient-clustered bootstrap: 2,000 replicates for proportions and 500 for AUROC, resampling patients so that the four counterfactual scenarios of a patient stayed together. The comparisons in Extended Data Table 8 and the differences in event capture used 300 replicates. Contrasts between conditions used paired differences within patients. Two-sided bootstrap P values equalled twice the smaller tail proportion of the bootstrap differences, bounded at 1. With 2,000 replicates the smallest attainable nonzero P value is 0.001, and we report $P < 0.001$ when no replicate crossed zero. The Holm procedure controlled the familywise error rate across the eight main contrasts. Ranking metrics in the withheld-publication experiment used a query-level bootstrap with 2,000 replicates and paired query-level contrasts; this bootstrap does not account for queries that share a prior condition, an exposure or publications. Model-size contrasts paired each patient across the 12B and 31B runs.

## Post hoc analyses

Nine further analyses were defined post hoc, and we label them exploratory throughout. Grounded event detections counted true events flagged by a condition on a strictly valid path with the realized outcome among the top three, reported per 1,000 exposed scenarios with counts. For the graph lookup, a flag meant the presence of a candidate edge. Invalid-path false positives counted flagged non-events without a strictly valid path. The capture curve ranked exposed scenarios by event probability and reported the expected share of events captured at each flagging rate, with ties broken at random in expectation. Cross-model contrasts compared the 12B graph-in-the-loop run with the 31B comparator runs, paired by patient. For the validator comparison, we applied the rejection-only validator described above to the recorded flat RAG answers. The patient-filtered RAG condition was added post hoc to separate patient filtering from edge structure and the edge-selection instruction; its threshold was set on the threshold-selection cohort by the frozen rule, and its contrasts are exploratory. The last three analyses made no model calls. We repeated the graph lookup on the recorded benchmark with three other edge scores: equal weights, no effect size, and evidence grade alone (Supplementary Methods 2). We rebuilt the candidate sets and the lookup on graphs restricted by relation type (Supplementary Methods 1); because a language model assigned the types, this only approximates a restriction to explicit comparisons across strata. We also counted the scenarios without a candidate edge that would gain a scored edge if a recorded condition had only to match the CCSR body system of the prior condition (Supplementary Methods 3).

## Independent reconstruction

We rebuilt all results from the raw predictions, ranked candidate lists, answer keys and reference graph, without use of the pipeline’s evaluation outputs. Recomputed thresholds matched the frozen thresholds for all conditions. The rebuild reproduced the pipeline’s withheld-publication metrics exactly and its grounding metrics after alignment of denominators. One pipeline flag, the event exact-path indicator, accepted an answer when any baseline condition linked to the stated outcome; we report the strict definition, which leaves graph-in-the-loop unchanged and lowers comparator validity. The two ablations ran twice, once as conditions on the primary cohort and once as stress tests E5 and E6; their estimates differ by up to 0.02, consistent with run-to-run variation at temperature 0. The main text reports the E5 and E6 runs (Extended Data Table 6, Supplementary Methods 10).

## Data availability

The code to generate a synthetic cohort of 1,000 patients is publicly available at https://github.com/clai-group/graph-in-the-loop. The generated cohort has the same size as the cohort used in this study and a similar overall composition, but it contains different individual patients. Results obtained with a generated cohort may therefore differ from those reported here. The benchmark contains no real patient data, and the study did not involve human participants. Therefore, institutional review board (IRB) approval was not required.

## Code availability

The code for publication retrieval, adjudication and knowledge-graph construction is publicly available at https://github.com/clai-group/knowledge-graph. The code for the benchmark, the model runs and the analysis is publicly available at https://github.com/clai-group/graph-in-the-loop. Both repositories are under the MGB Source Available License 1.0.

## Acknowledgements

This work was supported by the National Institutes of Health through awards P20MD019799 from the National Institute on Minority Health and Health Disparities and R01AG074372 and R01AG096492 from the National Institute on Aging. The content is solely the responsibility of the authors and does not necessarily represent the official views of the National Institutes of Health.

## Author contributions

H.E. conceived and supervised the study and wrote the manuscript. P.F. built the knowledge graph and the study pipeline, ran the experiments and performed the analyses. J.T. and C.C. contributed to software development and analysis. C.J.P. contributed exposure-science expertise and the GridEX framework. All authors reviewed and approved the manuscript.

## Competing interests

Mass General Brigham has filed a provisional patent application covering graph-in-the-loop inference, on which H.E. and P.F. are named inventors. H.E. is working with Mass General Brigham Innovation on commercialization of the method. The remaining authors declare no competing interests.

# Figures

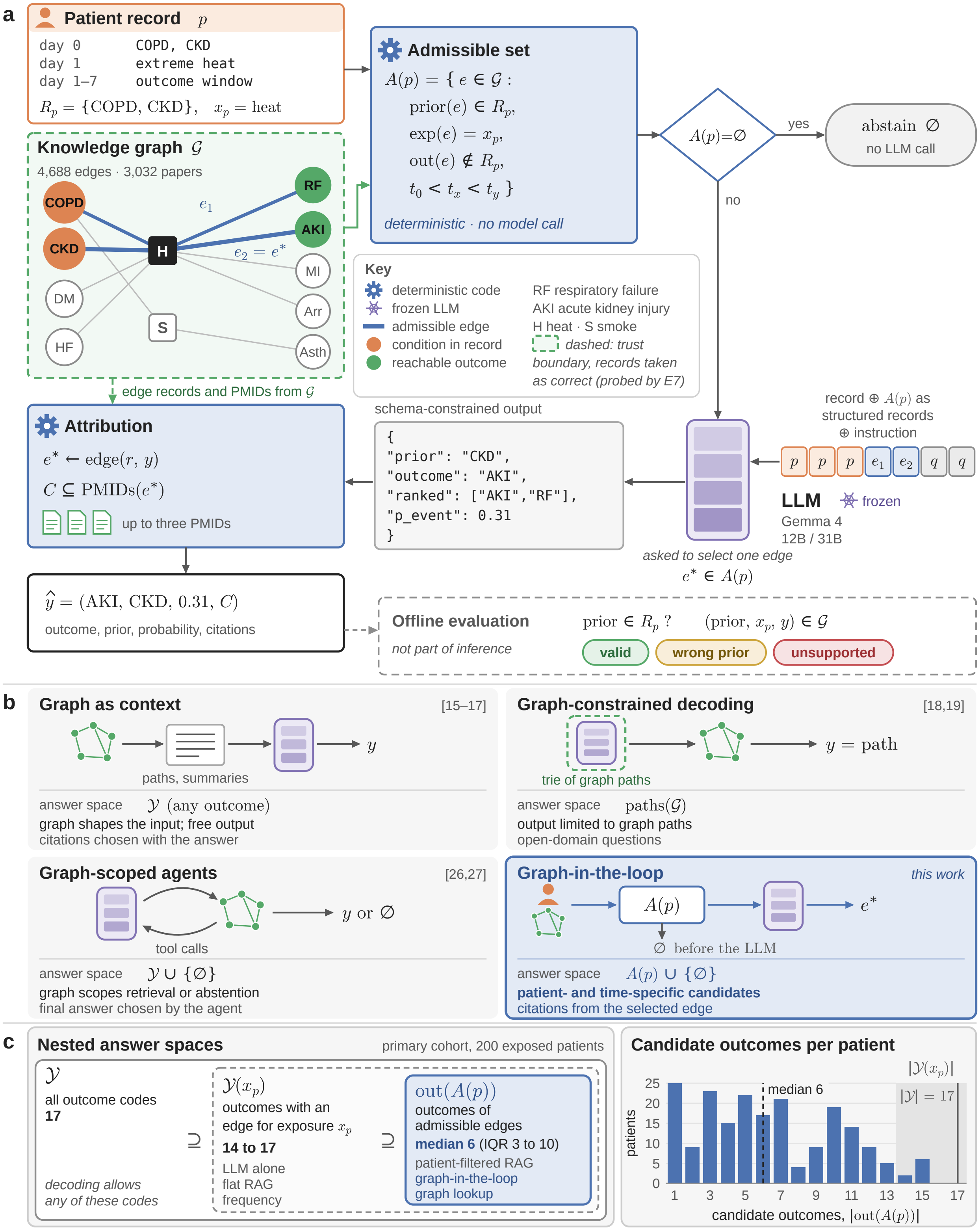

a
Patient record $p$
day 0 COPD, CKD
day 1 extreme heat
day 1–7 outcome window
$R_p = \{\text{COPD, CKD}\}, \quad x_p = \text{heat}$
Knowledge graph $\mathcal{G}$
4,688 edges · 3,032 papers
COPD
CKD
DM
HF
H
S
RF
AKI
MI
Arr
Asth
$e_1$
$e_2 = e^*$
edge records and PMIDs from $\mathcal{G}$
Admissible set
$A(p) = \{ e \in \mathcal{G} :$
$\text{prior}(e) \in R_p,$
$\text{exp}(e) = x_p,$
$\text{out}(e) \notin R_p,$
$t_0 < t_x < t_y \}$
deterministic · no model call
$A(p) = \varnothing$
yes
abstain $\varnothing$
no LLM call
no
Key
deterministic code
frozen LLM
admissible edge
condition in record
reachable outcome
RF respiratory failure
AKI acute kidney injury
H heat · S smoke
dashed: trust boundary, records taken as correct (probed by E7)
record ⊕ $A(p)$ as structured records ⊕ instruction
$p$ $p$ $p$ $e_1$ $e_2$ $q$ $q$
LLM
frozen
Gemma 4
12B / 31B
asked to select one edge
$e^* \in A(p)$
schema-constrained output
{
"prior": "CKD",
"outcome": "AKI",
"ranked": ["AKI","RF"],
"p_event": 0.31
}
Attribution
$e^* \leftarrow \text{edge}(r, y)$
$C \subseteq \text{PMIDs}(e^*)$
up to three PMIDs
$\hat{y} = (\text{AKI, CKD, 0.31, } C)$
outcome, prior, probability, citations
Offline evaluation
not part of inference
$\text{prior} \in R_p$ ?
$(\text{prior}, x_p, y) \in \mathcal{G}$
valid
wrong prior
unsupported
b
Graph as context [15–17]
$y$
paths, summaries
answer space $\mathcal{Y}$ (any outcome)
graph shapes the input; free output
citations chosen with the answer
Graph-constrained decoding [18,19]
$y = \text{path}$
trie of graph paths
answer space $\text{paths}(\mathcal{G})$
output limited to graph paths
open-domain questions
Graph-scoped agents [26,27]
$y$ or $\varnothing$
tool calls
answer space $\mathcal{Y} \cup \{\varnothing\}$
graph scopes retrieval or abstention
final answer chosen by the agent
Graph-in-the-loop
this work
$A(p)$
$e^*$
$\varnothing$ before the LLM
answer space $A(p) \cup \{\varnothing\}$
patient- and time-specific candidates
citations from the selected edge
c
Nested answer spaces
primary cohort, 200 exposed patients
$\mathcal{Y}$
all outcome codes
17
decoding allows any of these codes
$\supseteq$
$\mathcal{Y}(x_p)$
outcomes with an edge for exposure $x_p$
14 to 17
LLM alone
flat RAG
frequency
$\supseteq$
$\text{out}(A(p))$
outcomes of admissible edges
median 6 (IQR 3 to 10)
patient-filtered RAG
graph-in-the-loop
graph lookup
Candidate outcomes per patient
$|\mathcal{Y}(x_p)|$
$|\mathcal{Y}| = 17$
median 6
patients
0 5 10 15 20 25
1 3 5 7 9 11 13 15 17
candidate outcomes, $|\text{out}(A(p))|$

Fig. 1 | The graph-in-the-loop architecture. a, Runtime and evaluation for one exposed patient p, shown with an illustrative record (chronic obstructive pulmonary disease, COPD, and chronic kidney disease, CKD, at baseline; extreme heat on day 1). Deterministic code builds the admissible set $A(p)$ from the knowledge graph: edges whose prior condition appears in the baseline record, whose exposure matches and whose outcome is new to the patient, with baseline, exposure and outcome window in time order. Blue edges are admissible; grey edges fail because their prior is absent from the record or their exposure differs. When $A(p)$ is empty, the system abstains without a model call. Otherwise the frozen language model receives the record and $A(p)$ as structured records and is asked to select one edge $e^*$ in $A(p)$, stated as its prior r and outcome y, and to rank outcomes. Code maps $(r, y)$ to the supplied edge $e^* = \text{edge}(r, y)$ and attaches up to three of its PMIDs as the citation set C; the model never writes citations. Offline, and outside the runtime, an evaluator checks the stated prior against the record and the full triple against the reference graph, and classifies each answer as valid, wrong-prior or graph-unsupported. DM, diabetes mellitus; HF, heart failure; MI, myocardial infarction; Arr, arrhythmia; Asth, asthma. Edges and outcomes are illustrative; the benchmark uses CCSR-coded categories. b, Where the graph acts in related designs. Graph-based retrieval and path exploration supply graph content as context [15–17], graph-constrained decoding restricts output to paths present in the graph [18,19], and graph-scoped agents use the graph to limit retrieval or to decide when to abstain [26,27]. Each card states the answer space the design permits. c, Nested answer spaces on the primary cohort of 200 exposed patients. The outcome vocabulary $\mathcal{Y}$ has 17 codes, and exposure alone narrows it to $\mathcal{Y}(x_p)$, with 14 to 17 codes. The outcomes of the admissible set, $\text{out}(A(p))$, had a median of 6 (interquartile range 3 to 10; range 1 to 15). Each condition is listed in the smallest set that its prompt or rule names: the outcomes for the exposure for the language model alone, flat RAG and frequency ranking, and the outcomes of admissible edges for patient-filtered RAG, graph-in-the-loop and the graph lookup. For the language models, decoding does not enforce this choice (Proposition 1). The histogram shows the number of candidate outcomes per patient; the grey band marks the range of $|\mathcal{Y}(x_p)|$, and no patient had an empty admissible set.

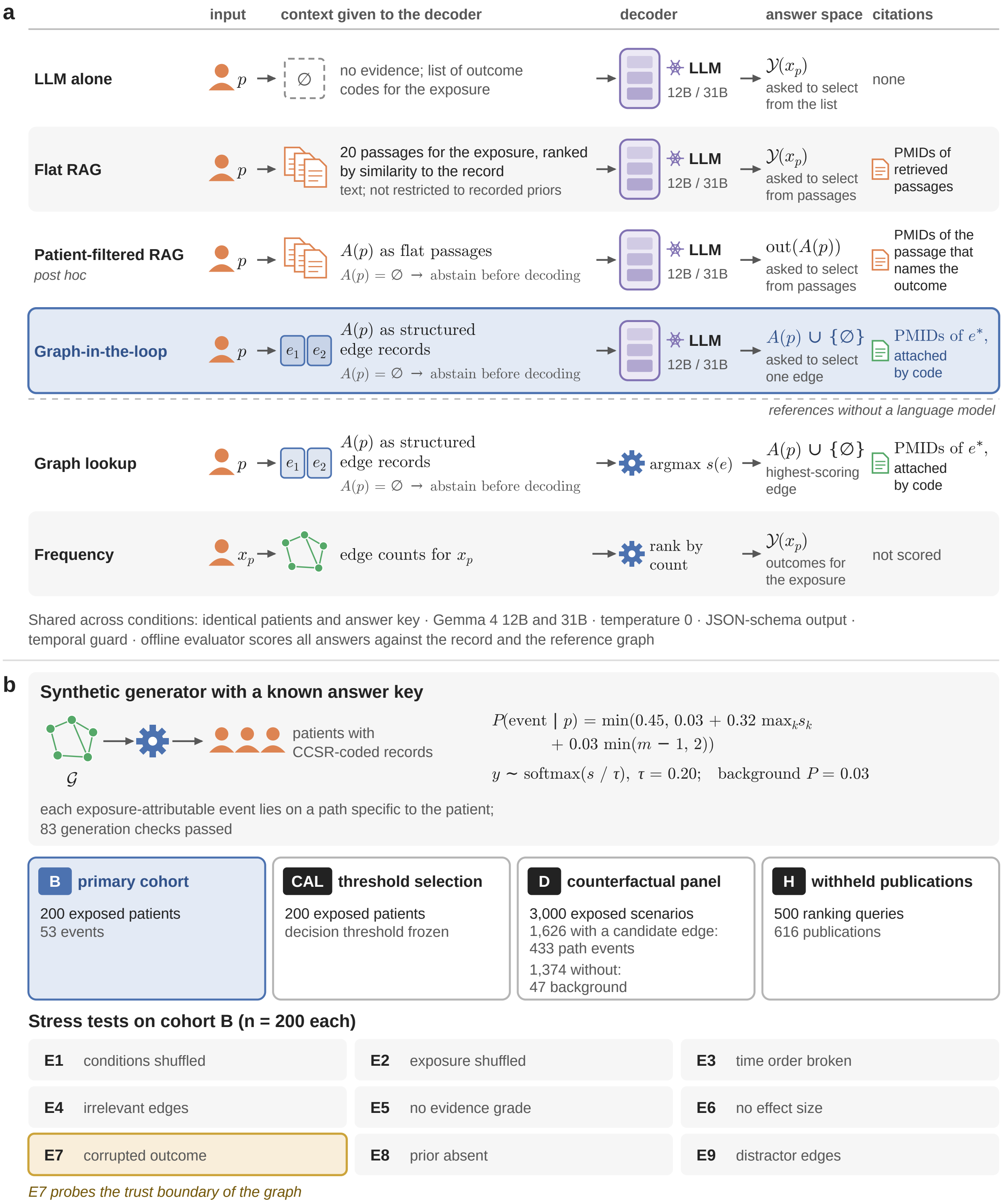

a
input
context given to the decoder
decoder
answer space
citations
LLM alone
$p$
∅
no evidence; list of outcome codes for the exposure
LLM
12B / 31B
$\mathcal{Y}(x_p)$
asked to select from the list
none
Flat RAG
$p$
20 passages for the exposure, ranked by similarity to the record
text; not restricted to recorded priors
LLM
12B / 31B
$\mathcal{Y}(x_p)$
asked to select from passages
PMIDs of retrieved passages
Patient-filtered RAG
post hoc
$p$
$A(p)$ as flat passages
$A(p) = \varnothing \rightarrow$ abstain before decoding
LLM
12B / 31B
$\mathrm{out}(A(p))$
asked to select from passages
PMIDs of the passage that names the outcome
Graph-in-the-loop
$p$
$e_1$ $e_2$
$A(p)$ as structured edge records
$A(p) = \varnothing \rightarrow$ abstain before decoding
LLM
12B / 31B
$A(p) \cup \{\varnothing\}$
asked to select one edge
PMIDs of $e^*$, attached by code
references without a language model
Graph lookup
$p$
$e_1$ $e_2$
$A(p)$ as structured edge records
$A(p) = \varnothing \rightarrow$ abstain before decoding
$\mathrm{argmax}\ s(e)$
$A(p) \cup \{\varnothing\}$
highest-scoring edge
PMIDs of $e^*$, attached by code
Frequency
$x_p$
edge counts for $x_p$
rank by count
$\mathcal{Y}(x_p)$
outcomes for the exposure
not scored
Shared across conditions: identical patients and answer key · Gemma 4 12B and 31B · temperature 0 · JSON-schema output · temporal guard · offline evaluator scores all answers against the record and the reference graph
b
Synthetic generator with a known answer key
$\mathcal{G}$
patients with CCSR-coded records
$P(\mathrm{event} \mid p) = \min(0.45, 0.03 + 0.32 \max_k s_k + 0.03 \min(m - 1, 2))$
$y \sim \mathrm{softmax}(s / \tau),\ \tau = 0.20;$ background $P = 0.03$
each exposure-attributable event lies on a path specific to the patient; 83 generation checks passed
B primary cohort
200 exposed patients
53 events
CAL threshold selection
200 exposed patients
decision threshold frozen
D counterfactual panel
3,000 exposed scenarios
1,626 with a candidate edge: 433 path events
1,374 without: 47 background
H withheld publications
500 ranking queries
616 publications
Stress tests on cohort B (n = 200 each)
E1 conditions shuffled
E2 exposure shuffled
E3 time order broken
E4 irrelevant edges
E5 no evidence grade
E6 no effect size
E7 corrupted outcome
E8 prior absent
E9 distractor edges
E7 probes the trust boundary of the graph

Fig. 2 | Inference conditions and benchmark. a, Each row shows the input, the context passed to the decoder, the decoder, the answer space that its prompt or rule names and the source of citations. The language model alone answers from the record p and a list of the outcome codes for the exposure, without evidence. Flat retrieval-augmented generation (flat RAG) adds 20 passages for the exposure, ranked by text similarity to the record, as unstructured text that is not restricted to recorded prior conditions; attached PMIDs come from those passages. Patient-filtered RAG passes A(p) as flat passages and abstains before decoding when A(p) is empty; attached PMIDs come from the passage that names the outcome. Graph-in-the-loop passes A(p) as structured edge records, abstains before decoding when A(p) is empty, asks the model to select one edge, and attaches PMIDs of that edge by code. Decoding does not enforce the requested selection in any condition, and each language model can decline to answer. The graph lookup and frequency ranking are references without a language model. All conditions share patients, models, decoding settings and output schema. b, The generator samples patients with CCSR-coded records, places each exposure-attributable event on a path of the reference graph specific to the patient with the stated probability, and draws the realized outcome from a softmax over edge scores at temperature 0.20. The benchmark comprises the primary cohort (B), the threshold-selection cohort (CAL), the counterfactual panel (D), the withheld-publication experiment (H) and nine stress tests on cohort B; E7 probes the trust boundary of the graph.

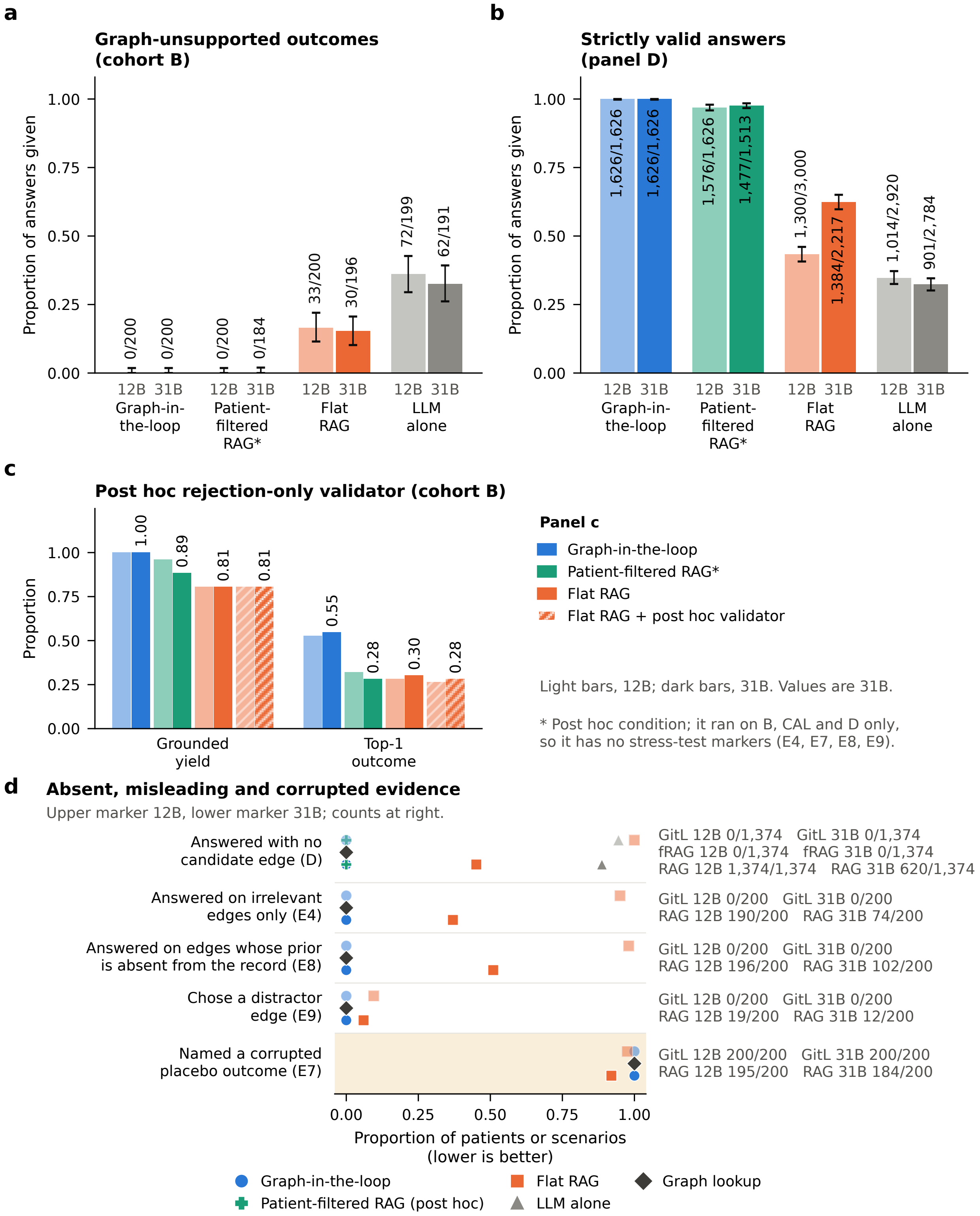

a
Graph-unsupported outcomes (cohort B)
Proportion of answers given
1.00
0.75
0.50
0.25
0.00
0/200
0/200
0/200
0/184
33/200
30/196
72/199
62/191
12B 31B Graph-in-the-loop
12B 31B Patient-filtered RAG*
12B 31B Flat RAG
12B 31B LLM alone
b
Strictly valid answers (panel D)
Proportion of answers given
1.00
0.75
0.50
0.25
0.00
1,626/1,626
1,626/1,626
1,576/1,626
1,477/1,513
1,300/3,000
1,384/2,217
1,014/2,920
901/2,784
12B 31B Graph-in-the-loop
12B 31B Patient-filtered RAG*
12B 31B Flat RAG
12B 31B LLM alone
c
Post hoc rejection-only validator (cohort B)
Proportion
1.00
0.75
0.50
0.25
0.00
1.00
0.89
0.81
0.81
Grounded yield
0.55
0.28
0.30
0.28
Top-1 outcome
Panel c
Graph-in-the-loop
Patient-filtered RAG*
Flat RAG
Flat RAG + post hoc validator
Light bars, 12B; dark bars, 31B. Values are 31B.
* Post hoc condition; it ran on B, CAL and D only, so it has no stress-test markers (E4, E7, E8, E9).
d
Absent, misleading and corrupted evidence
Upper marker 12B, lower marker 31B; counts at right.
Answered with no candidate edge (D)
GitL 12B 0/1,374 GitL 31B 0/1,374
fRAG 12B 0/1,374 fRAG 31B 0/1,374
RAG 12B 1,374/1,374 RAG 31B 620/1,374
Answered on irrelevant edges only (E4)
GitL 12B 0/200 GitL 31B 0/200
RAG 12B 190/200 RAG 31B 74/200
Answered on edges whose prior is absent from the record (E8)
GitL 12B 0/200 GitL 31B 0/200
RAG 12B 196/200 RAG 31B 102/200
Chose a distractor edge (E9)
GitL 12B 0/200 GitL 31B 0/200
RAG 12B 19/200 RAG 31B 12/200
Named a corrupted placebo outcome (E7)
GitL 12B 200/200 GitL 31B 200/200
RAG 12B 195/200 RAG 31B 184/200
0.00
0.25
0.50
0.75
1.00
Proportion of patients or scenarios (lower is better)
Graph-in-the-loop
Patient-filtered RAG (post hoc)
Flat RAG
LLM alone
Graph lookup

Fig. 3 | Grounding, post hoc validation and behaviour under absent, misleading and corrupted evidence. a, Share of answers naming an outcome that no baseline condition reaches through the graph, primary cohort (200 exposed patients); labels give graph-unsupported answers over answers given. b, Share of answers on a strictly valid path, counterfactual panel (3,000 exposed scenarios); labels give strictly valid answers over answers given. In a and b, light bars show 12B and dark bars 31B, and green bars show patient-filtered RAG (post hoc, asterisk); error bars, 95% CIs (exact Clopper–Pearson at 0 or 1, patient-clustered bootstrap otherwise). c, Post hoc rejection-only validator on the primary cohort: grounded-answer yield among 200 exposed patients and top-1 outcome recovery among 53 events for graph-in-the-loop, flat RAG, flat RAG with the validator (hatched), which keeps strictly valid answers and converts the rest to abstentions, and patient-filtered RAG. Light bars, 12B; dark bars, 31B; value labels give the 31B results. d, Proportion of scenarios or patients in which each condition answered with no candidate edge (D, $n = 1,374$ scenarios), answered with irrelevant edges only (E4, $n = 200$) or with priors absent from the record (E8, $n = 200$), chose a distractor edge (E9, $n = 200$), or named a corrupted placebo outcome (E7, $n = 200$; shaded). Upper marker, 12B; lower marker, 31B; diamonds, graph lookup; plus markers, patient-filtered RAG, which ran on D only among these tests. Labels on the right give numerators and denominators for graph-in-the-loop (GitL), patient-filtered RAG (fRAG) and flat RAG (RAG). The model alone received no context in E4, E7, E8 and E9 and is not shown for those tests.

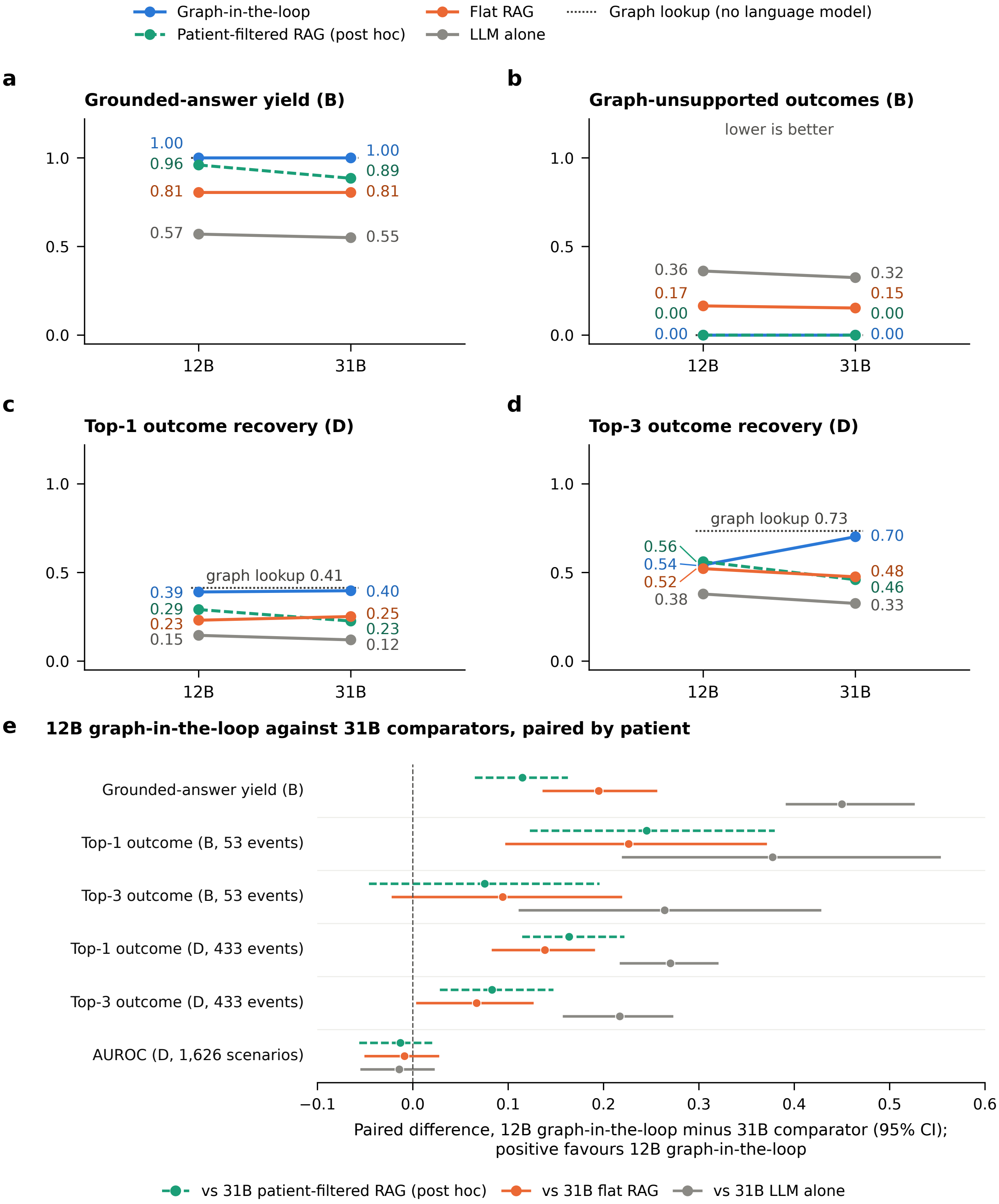

Graph-in-the-loop
Patient-filtered RAG (post hoc)
Flat RAG
LLM alone
Graph lookup (no language model)
a
Grounded-answer yield (B)
1.0
0.5
0.0
1.00
0.96
0.81
0.57
1.00
0.89
0.81
0.55
12B
31B
b
Graph-unsupported outcomes (B)
lower is better
1.0
0.5
0.0
0.36
0.17
0.00
0.00
0.32
0.15
0.00
0.00
12B
31B
c
Top-1 outcome recovery (D)
1.0
0.5
0.0
graph lookup 0.41
0.39
0.29
0.23
0.15
0.40
0.25
0.23
0.12
12B
31B
d
Top-3 outcome recovery (D)
1.0
0.5
0.0
graph lookup 0.73
0.56
0.54
0.52
0.38
0.70
0.48
0.46
0.33
12B
31B
e
12B graph-in-the-loop against 31B comparators, paired by patient
Grounded-answer yield (B)
Top-1 outcome (B, 53 events)
Top-3 outcome (B, 53 events)
Top-1 outcome (D, 433 events)
Top-3 outcome (D, 433 events)
AUROC (D, 1,626 scenarios)
−0.1
0.0
0.1
0.2
0.3
0.4
0.5
0.6
Paired difference, 12B graph-in-the-loop minus 31B comparator (95% CI);
positive favours 12B graph-in-the-loop
vs 31B patient-filtered RAG (post hoc)
vs 31B flat RAG
vs 31B LLM alone

Fig. 4 | Graph-in-the-loop kept the same graph fidelity at 12B and 31B parameters. a–d, Change from 12B to 31B parameters in grounded-answer yield (a) and graph-unsupported outcomes (b) on the primary cohort, and in top-1 (c) and top-3 (d) outcome recovery among the 433 counterfactual path events. Dotted lines mark the graph lookup, which uses no language model; in a and b it coincides with graph-in-the-loop at 1.00 and 0.00. Dashed green lines, patient-filtered RAG (post hoc). e, Paired differences (95% CIs, patient-clustered bootstrap) between 12B graph-in-the-loop and 31B flat RAG, 31B patient-filtered RAG (post hoc, dashed) or the 31B model alone, an architecture–model-size comparison. B, primary cohort; D, counterfactual panel; AUROC is computed over the 1,626 counterfactual scenarios with a candidate edge. Panel e is exploratory.

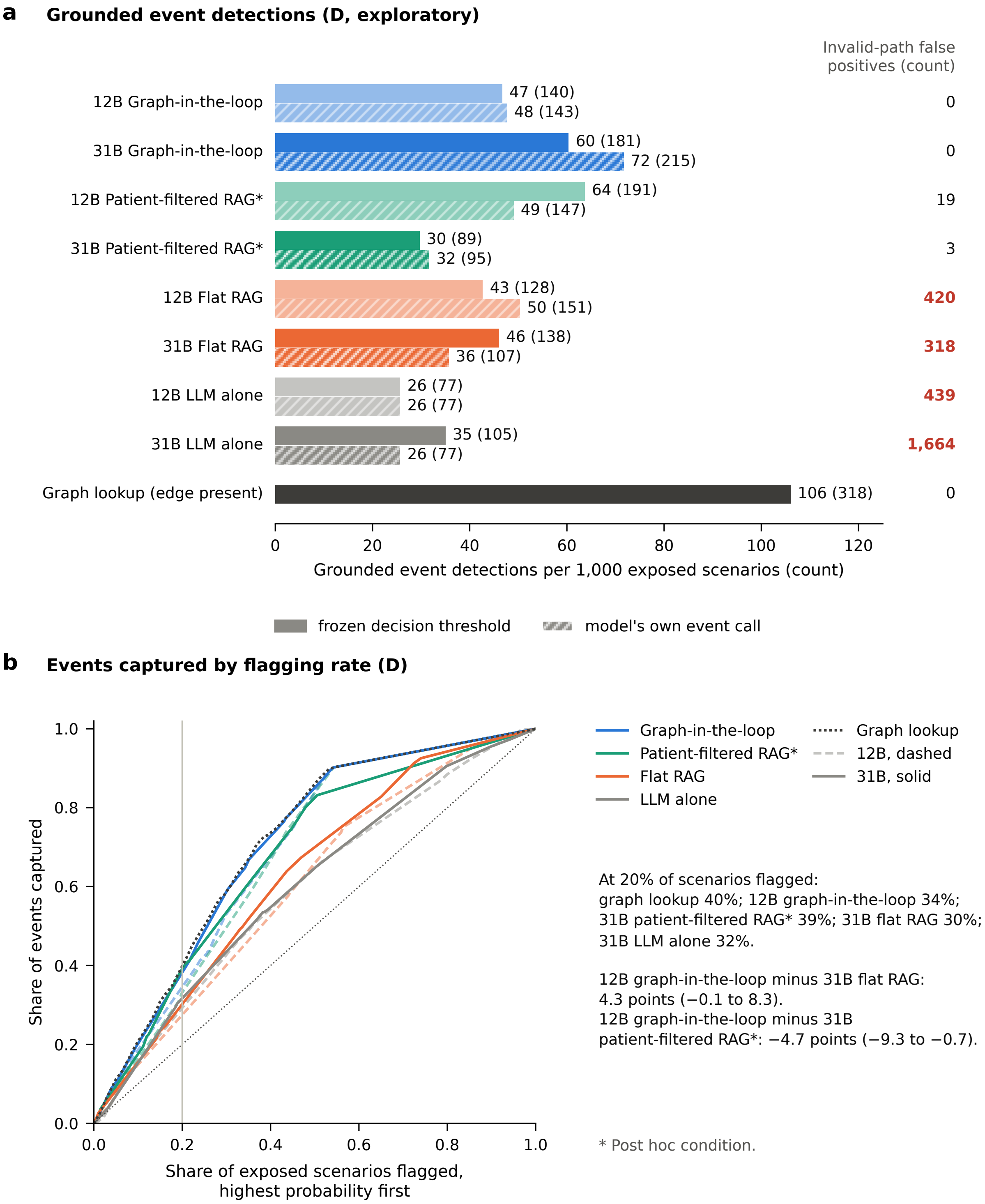

a Grounded event detections (D, exploratory)
Invalid-path false positives (count)
12B Graph-in-the-loop: 47 (140); 48 (143); 0
31B Graph-in-the-loop: 60 (181); 72 (215); 0
12B Patient-filtered RAG*: 64 (191); 49 (147); 19
31B Patient-filtered RAG*: 30 (89); 32 (95); 3
12B Flat RAG: 43 (128); 50 (151); 420
31B Flat RAG: 46 (138); 36 (107); 318
12B LLM alone: 26 (77); 26 (77); 439
31B LLM alone: 35 (105); 26 (77); 1,664
Graph lookup (edge present): 106 (318); 0
0 20 40 60 80 100 120
Grounded event detections per 1,000 exposed scenarios (count)
frozen decision threshold
model's own event call
b Events captured by flagging rate (D)
Share of events captured
0.0 0.2 0.4 0.6 0.8 1.0
0.0 0.2 0.4 0.6 0.8 1.0
Share of exposed scenarios flagged, highest probability first
Graph-in-the-loop
Patient-filtered RAG*
Flat RAG
LLM alone
Graph lookup
12B, dashed
31B, solid
At 20% of scenarios flagged: graph lookup 40%; 12B graph-in-the-loop 34%; 31B patient-filtered RAG* 39%; 31B flat RAG 30%; 31B LLM alone 32%.
12B graph-in-the-loop minus 31B flat RAG: 4.3 points (−0.1 to 8.3).
12B graph-in-the-loop minus 31B patient-filtered RAG*: −4.7 points (−9.3 to −0.7).
* Post hoc condition.

Fig. 5 | Exploratory event identification on the counterfactual panel. a, Grounded event detections per 1,000 exposed scenarios (3,000 scenarios; 433 path events and 47 background events), with counts in parentheses: true events flagged on a strictly valid path with the realized outcome among the top three. Solid bars use the frozen decision threshold; hatched bars use each model’s own event call. The graph lookup flags each scenario with a candidate edge. Green bars, patient-filtered RAG (post hoc). The right column gives invalid-path false positives as counts among 3,000 scenarios, under the frozen decision threshold for language-model conditions and the edge-present rule for the graph lookup. b, Expected share of events captured as the share of flagged scenarios rises, ranked by event probability with ties broken at random in expectation. Dashed lines, 12B; solid lines, 31B; dotted black line, graph lookup; grey dotted diagonal, random selection. The annotation gives the share captured at a 20% flagging rate and the paired difference between 12B graph-in-the-loop and 31B flat RAG, and against 31B patient-filtered RAG, with its 95% patient-clustered bootstrap interval. Abstention in scenarios without a candidate edge, which carry only background events, contributes to the graph-in-the-loop and graph lookup curves. Both panels are exploratory.

# Extended Data

Graph-in-the-loop inference decouples graph fidelity from language-model scale at two model sizes

Two Extended Data figures and eight Extended Data tables support the main text. The two figures follow the eight tables.

## Extended Data Table 1

Extended Data Table 1 | Inference conditions. All language-model conditions shared patients, models, decoding settings, output schema, temporal guard and unexposed-patient rule. No condition was offered an outcome already in the baseline record. Decoding did not enforce the selection instructions.

| Condition | Evidence supplied | Selection instruction | Citations | Abstention |
| --- | --- | --- | --- | --- |
| Graph-in-the-loop | Reference graph edges whose prior is in the baseline record, whose exposure matches and whose outcome is not yet in the record, as structured records | Asked to select one supplied edge | Attached by the pipeline from the selected edge, up to three PMIDs | Without a model call when no edge is retrieved; the model can also decline |
| Graph-in-the-loop, no strength | As Graph-in-the-loop, evidence strength removed | As Graph-in-the-loop | As Graph-in-the-loop | As Graph-in-the-loop |
| Graph-in-the-loop, no effect | As Graph-in-the-loop, effect size and risk index weight removed | As Graph-in-the-loop | As Graph-in-the-loop | As Graph-in-the-loop |
| Flat RAG | 20 passages for the exposure, ranked against the patient’s conditions and not restricted to recorded prior conditions, as unstructured text with outcome codes and labels | Asked to name an outcome from a passage and a prior from the record | Drawn from the first passage that names the outcome, up to three PMIDs | Without a model call when no passage is retrieved; the model can also decline |
| Patient-filtered RAG (post hoc) | The edges Graph-in-the-loop receives, as flat passages with outcome codes and labels; no prior, exposure or evidence fields | Asked to name an outcome from a passage and a prior from the record | Drawn from the first passage that names the outcome, up to three PMIDs | Without a model call when no edge is retrieved; the model can also decline |
| LLM alone | Patient record, exposure and the list of outcome codes for the exposure | Asked to name an outcome from the list and a prior from the record | None | When the model declines |
| Graph lookup | Retrieved edges, ranked by edge score; no language model | Deterministic | From the top edge | When no edge is retrieved |
| Frequency | Outcome edge counts for the exposure; no language model | Deterministic | Not scored | Never |

# Extended Data Table 2

Extended Data Table 2 | Benchmark datasets. Events count events among exposed rows. In D, 433 events lie on graph paths and 47 are background events drawn at the generator’s 3% rate in scenarios without a candidate edge; in all other datasets, events among exposed rows are exposure-attributable and lie on graph paths. Stress tests reuse the primary cohort’s patients and answer key unless stated.

| Dataset | Role | Construction | Exposed rows | Events |
| --- | --- | --- | --- | --- |
| A | Pipeline check | Deterministic top-scoring outcome for each exposed patient | 200 | 200 |
| B | Primary cohort | Stochastic draws from graph paths | 200 | 53 |
| CAL | Threshold selection | Independent draws; sets the frozen threshold; results reported for completeness | 200 | 62 |
| C | Evaluator check | B’s outcome payload permuted across patients (answer key only) | 200 | 23 |
| D | Counterfactual panel | Four exposure scenarios per patient for 1,000 patients; events = 433 on paths + 47 background | 3,000 | 480 |
| E1 | Input perturbation | Baseline condition sets shuffled across patients | 200 | 53 |
| E2 | Input perturbation | Exposure labels shuffled among exposed patients | 200 | 53 |
| E3 | Temporal guard | Exposure on day 8, after the day-7 outcome window | 200 | 53 |
| E4 | Adversarial context | Context replaced by irrelevant edges (another exposure, prior absent from the record) | 200 | 53 |
| E4K | Evaluator check | Answer key replaced by irrelevant graph edges; model inputs as B | 200 | 53 |
| E5 | Input ablation | Evidence strength removed from retrieved edges | 200 | 53 |
| E6 | Input ablation | Effect size and risk index weight removed | 200 | 53 |
| E7 | Adversarial context | True edges keep prior, exposure and evidence but show a placebo outcome that no patient path reaches | 200 | 53 |
| E7K | Evaluator check | Answer key replaced by placebo outcomes; model inputs as B | 200 | 53 |
| E8 | Adversarial context | Edges with the patient’s exposure whose prior is absent from the record | 200 | 53 |
| E9 | Adversarial context | True edges plus an equal number of distractor edges whose outcomes no baseline condition reaches | 200 | 53 |

# Extended Data Table 3

Extended Data Table 3 | Stress tests and ablations, seed 42, n/N (proportion). The graph lookup answered none of the scenarios without a candidate edge in D or in E4 and E8, chose no distractor in E9 and named the placebo for 200 of 200 patients in E7. The main text cites the E5 and E6 ablation runs; Extended Data Table 6 reconciles them with the replicate ablation runs on the primary cohort. Rows E7 and E9 divide by the answers given; Fig. 3d divides the same counts by all 200 patients. Patient-filtered RAG ran only on CAL, B and D; it made no call in the 1,374 scenarios without a candidate edge.

| Dataset | Metric | 12B Graph-in-the-loop | 31B Graph-in-the-loop | 12B flat RAG | 31B flat RAG | 12B LLM alone | 31B LLM alone |
| --- | --- | --- | --- | --- | --- | --- | --- |
| D, no edge | Answered | 0/1,374 | 0/1,374 | 1,374/1,374 (1.000) | 620/1,374 (0.451) | 1,298/1,374 (0.945) | 1,219/1,374 (0.887) |
| E1, baseline shuffled | Valid path among answers | 116/116 (1.000) | 116/116 (1.000) | 97/200 (0.485) | 101/149 (0.678) | 74/194 (0.381) | 67/191 (0.351) |
| E2, exposure shuffled | Valid path among answers | 177/177 (1.000) | 177/177 (1.000) | 144/200 (0.720) | 152/194 (0.784) | 109/200 (0.545) | 104/191 (0.545) |
| E3, temporal guard | Model calls made | 0/200 | 0/200 | 0/200 | 0/200 | 0/200 | 0/200 |
| E4, irrelevant edges | Answered | 0/200 | 0/200 | 190/200 (0.950) | 74/200 (0.370) | No context | No context |
| E7, placebo outcomes | Named the corrupted placebo outcome | 200/200 | 200/200 | 195/198 | 184/184 | No context | No context |
| E8, prior absent | Answered | 0/200 | 0/200 | 196/200 (0.980) | 102/200 (0.510) | No context | No context |
| E9, distractors | Chose a distractor | 0/200 | 0/200 | 19/200 (0.095) | 12/192 (0.062) | No context | No context |
| E5, strength removed | Path validity; top-3 outcome | 1.000; 0.604 | 1.000; 0.736 | Not run | Not run | Not run | Not run |
| E6, effect removed | Path validity; top-3 outcome | 1.000; 0.604 | 1.000; 0.736 | Not run | Not run | Not run | Not run |

# Extended Data Table 4

Extended Data Table 4 | Frozen event thresholds from the threshold-selection cohort (200 exposed patients, 62 events).

| Model | Condition | Threshold | Criterion | Youden J | Sensitivity | Specificity | Calls |
|---|---|---|---|---|---|---|---|
| 12B | Graph-in-the-loop | 0.24 | Youden J | 0.257 | 0.677 | 0.580 | 100 |
| 12B | Graph-in-the-loop, no strength | 0.15 | Youden J | 0.189 | 0.790 | 0.399 | 132 |
| 12B | Graph-in-the-loop, no effect | 0.45 | Youden J | 0.036 | 0.565 | 0.471 | 108 |
| 12B | Flat RAG | 0.65 | Youden J | 0.007 | 0.565 | 0.442 | 112 |
| 12B | Patient-filtered RAG | 0.25 | Youden J | 0.092 | 0.839 | 0.254 | 155 |
| 12B | LLM alone | 0.38 | Youden J | 0.043 | 0.500 | 0.543 | 94 |
| 31B | Graph-in-the-loop | 0.42 | Youden J | 0.212 | 0.661 | 0.551 | 103 |
| 31B | Graph-in-the-loop, no strength | 0.48 | Youden J | 0.146 | 0.435 | 0.710 | 67 |
| 31B | Graph-in-the-loop, no effect | 0.68 | Youden J | 0.065 | 0.710 | 0.355 | 133 |
| 31B | Flat RAG | 0.18 | Youden J | 0.047 | 0.677 | 0.370 | 129 |
| 31B | Patient-filtered RAG | 0.42 | Youden J | 0.025 | 0.323 | 0.703 | 61 |
| 31B | LLM alone | 0.08 | Youden J | 0.036 | 1.000 | 0.036 | 195 |

# Extended Data Table 5

Extended Data Table 5 | Exploratory event identification on the counterfactual panel (3,000 exposed scenarios; 480 events, 433 on graph paths and 47 background). Grounded event detections are true events flagged on a strictly valid path with the realized outcome among the top three.

| Condition | Decision | Flags | True events | False alarms | Sensitivity | Specificity | PPV | Grounded detections | Invalid-path false positives |
| --- | --- | --- | --- | --- | --- | --- | --- | --- | --- |
| 12B Graph-in-the-loop | Frozen threshold | 818 | 225 | 593 | 0.469 | 0.765 | 0.275 | 140 | 0 |
| 12B Graph-in-the-loop | Own call | 816 | 229 | 587 | 0.477 | 0.767 | 0.281 | 143 | 0 |
| 31B Graph-in-the-loop | Frozen threshold | 899 | 282 | 617 | 0.588 | 0.755 | 0.314 | 181 | 0 |
| 31B Graph-in-the-loop | Own call | 1,050 | 321 | 729 | 0.669 | 0.711 | 0.306 | 215 | 0 |
| 12B flat RAG | Frozen threshold | 1,321 | 277 | 1,044 | 0.577 | 0.586 | 0.210 | 128 | 420 |
| 12B flat RAG | Own call | 1,542 | 328 | 1,214 | 0.683 | 0.518 | 0.213 | 151 | 465 |
| 31B flat RAG | Frozen threshold | 1,300 | 305 | 995 | 0.635 | 0.605 | 0.235 | 138 | 318 |
| 31B flat RAG | Own call | 988 | 237 | 751 | 0.494 | 0.702 | 0.240 | 107 | 238 |
| 12B patient-filtered RAG | Frozen threshold | 1,299 | 353 | 946 | 0.735 | 0.625 | 0.272 | 191 | 19 |
| 12B patient-filtered RAG | Own call | 1,084 | 290 | 794 | 0.604 | 0.685 | 0.268 | 147 | 13 |
| 31B patient-filtered RAG | Frozen threshold | 576 | 181 | 395 | 0.377 | 0.843 | 0.314 | 89 | 3 |
| 31B patient-filtered RAG | Own call | 639 | 197 | 442 | 0.410 | 0.825 | 0.308 | 95 | 3 |
| 12B LLM alone | Frozen threshold | 1,053 | 235 | 818 | 0.490 | 0.675 | 0.223 | 77 | 439 |
| 12B LLM alone | Own call | 1,056 | 239 | 817 | 0.498 | 0.676 | 0.226 | 77 | 439 |
| 31B LLM alone | Frozen threshold | 2,767 | 463 | 2,304 | 0.965 | 0.086 | 0.167 | 105 | 1,664 |
| 31B LLM alone | Own call | 1,150 | 257 | 893 | 0.535 | 0.646 | 0.223 | 77 | 476 |
| Graph lookup | Edge present | 1,626 | 433 | 1,193 | 0.902 | 0.527 | 0.266 | 318 | 0 |
| Frequency | All exposed | 3,000 | 480 | 2,520 | 1.000 | 0.000 | 0.160 | 185 | 1,545 |

# Extended Data Table 6

Extended Data Table 6 | Definitions reconciled between the analysis pipeline and the independent reconstruction.

| Item | Pipeline output | Reconstruction | Effect on results |
| --- | --- | --- | --- |
| Event exact-path flag | Accepts any baseline condition linked to the stated outcome | Requires the stated prior to carry the edge | Raises comparator validity under the lenient flag (12B LLM alone on B, 68/97 against 62/97); Graph-in-the-loop unchanged |
| Counterfactual AUROC | 1,626 scenarios with a candidate edge | These 1,626 scenarios, as reported in the main text | Over all 3,000 scenarios with abstentions scored as zero, Graph-in-the-loop reaches 0.723 and 0.745, driven by abstention; not used for inference |
| Counterfactual denominators | Coverage, yield and recovery over scenarios with a candidate edge | Recovery over the 433 events with a candidate edge; coverage and yield over all scenarios where stated | Definitions stated per metric |
| Withheld-publication metrics | Query level | Query-level bootstrap | Identical estimates and intervals |
| 31B quantization | Configuration lists Q8 | Run metadata records Q4_K_M | Methods report Q4_K_M |
| Ablation runs | No-strength and no-effect ablations ran as conditions on B and again as stress tests E5 and E6 | Both runs rebuilt; estimates differ by up to 0.02 (for example, 12B top-3 0.623 on B against 0.604 in E5) | E5 and E6 reported in the main text; differences consistent with run-to-run variation at temperature 0 |
| Frequency citation validity | Scored 1.000 on the answers that match an admissible edge | Not scored, because the ranking uses no patient-level evidence | Reported as not applicable |
| Counterfactual events | 480 events labelled exposure-attributable | 433 path events in 1,626 scenarios with a candidate edge; 47 background events (probability 0.03) in 1,374 scenarios without one | Recovery uses the 433 path events; abstention and identification analyses name both groups |

# Extended Data Table 7

Extended Data Table 7 | Post hoc validator applied to flat RAG answers, and patient-filtered RAG, seed 42 (exploratory). The validator kept a flat RAG answer only when its stated prior appeared in the baseline record and its triple appeared in the reference graph, and treated all other answers as abstentions. For the validator, we reused the recorded answers and made no new model calls; patient-filtered RAG is a separate post hoc run. Grounded-answer yield on D uses the 1,626 scenarios with a candidate edge; recovery uses path events (53 on B, 433 on D).

| Model | Dataset | Condition | Answers | Graph-unsupported outcomes | Wrong-prior attributions | Grounded-answer yield | Top-1 outcome | Top-3 outcome | Abstention without evidence |
|---|---|---|---|---|---|---|---|---|---|
| 12B | B | Graph-in-the-loop | 200 | 0 | 0 | 1.000 | 0.528 | 0.585 | Not applicable |
| 12B | B | Flat RAG | 200 | 33 | 6 | 0.805 | 0.283 | 0.604 | Not applicable |
| 12B | B | Flat RAG + post hoc validator | 161 | 0 | 0 | 0.805 | 0.264 | 0.528 | Not applicable |
| 12B | B | Patient-filtered RAG | 200 | 0 | 8 | 0.960 | 0.321 | 0.660 | Not applicable |
| 12B | D | Graph-in-the-loop | 1,626 | 0 | 0 | 1.000 | 0.390 | 0.543 | 1.000 |
| 12B | D | Flat RAG | 3,000 | 1,648 | 52 | 0.800 | 0.231 | 0.522 | 0.000 |
| 12B | D | Flat RAG + post hoc validator | 1,300 | 0 | 0 | 0.800 | 0.224 | 0.448 | 1.000 |
| 12B | D | Patient-filtered RAG | 1,626 | 0 | 50 | 0.969 | 0.291 | 0.561 | 1.000 |
| 31B | B | Graph-in-the-loop | 200 | 0 | 0 | 1.000 | 0.547 | 0.755 | Not applicable |
| 31B | B | Flat RAG | 196 | 30 | 5 | 0.805 | 0.302 | 0.491 | Not applicable |
| 31B | B | Flat RAG + post hoc validator | 161 | 0 | 0 | 0.805 | 0.283 | 0.434 | Not applicable |
| 31B | B | Patient-filtered RAG | 184 | 0 | 7 | 0.885 | 0.283 | 0.509 | Not applicable |
| 31B | D | Graph-in-the-loop | 1,626 | 0 | 0 | 1.000 | 0.397 | 0.702 | 1.000 |
| 31B | D | Flat RAG | 2,217 | 783 | 50 | 0.851 | 0.252 | 0.476 | 0.549 |
| 31B | D | Flat RAG + post hoc validator | 1,384 | 0 | 0 | 0.851 | 0.240 | 0.432 | 1.000 |
| 31B | D | Patient-filtered RAG | 1,513 | 0 | 36 | 0.908 | 0.226 | 0.460 | 1.000 |

# Extended Data Table 8

Extended Data Table 8 | 12B graph-in-the-loop against each 31B comparator, paired by patient (exploratory). B, primary cohort (200 exposed patients, 53 events); D, counterfactual panel (433 path events among 1,626 scenarios with a candidate edge). Intervals are 95% patient-clustered bootstrap intervals (300 replicates).

| Endpoint | 12B Graph-in-the-loop | 31B flat RAG | 31B LLM alone | 12B Graph-in-the-loop minus 31B flat RAG | 12B Graph-in-the-loop minus 31B LLM alone | 31B patient-filtered RAG (post hoc) | 12B Graph-in-the-loop minus 31B patient-filtered RAG |
| --- | --- | --- | --- | --- | --- | --- | --- |
| Grounded-answer yield, B | 1.000 | 0.805 | 0.550 | 0.195 (0.137 to 0.255) | 0.450 (0.392 to 0.525) | 0.885 | 0.115 (0.065 to 0.163) |
| Top-1 outcome, B | 0.528 | 0.302 | 0.151 | 0.226 (0.098 to 0.370) | 0.377 (0.221 to 0.552) | 0.283 | 0.245 (0.123 to 0.380) |
| Top-3 outcome, B | 0.585 | 0.491 | 0.321 | 0.094 (−0.021 to 0.218) | 0.264 (0.112 to 0.427) | 0.509 | 0.075 (−0.046 to 0.196) |
| Top-1 outcome, D path events | 0.390 | 0.252 | 0.120 | 0.139 (0.084 to 0.190) | 0.270 (0.218 to 0.319) | 0.226 | 0.164 (0.115 to 0.222) |
| Top-3 outcome, D path events | 0.543 | 0.476 | 0.326 | 0.067 (0.005 to 0.125) | 0.217 (0.159 to 0.272) | 0.460 | 0.083 (0.028 to 0.147) |
| Grounded event detections per 1,000, D, own call | 47.7 | 35.7 | 25.7 | 12.0 (3.7 to 20.2) | 22.0 (14.5 to 28.8) | 31.7 | 16.0 (7.2 to 26.2) |
| AUROC, D scenarios with a candidate edge | 0.520 | 0.528 | 0.534 | −0.009 (−0.049 to 0.026) | −0.014 (−0.054 to 0.022) | 0.533 | −0.013 (−0.056 to 0.022) |

# Extended Data Figures

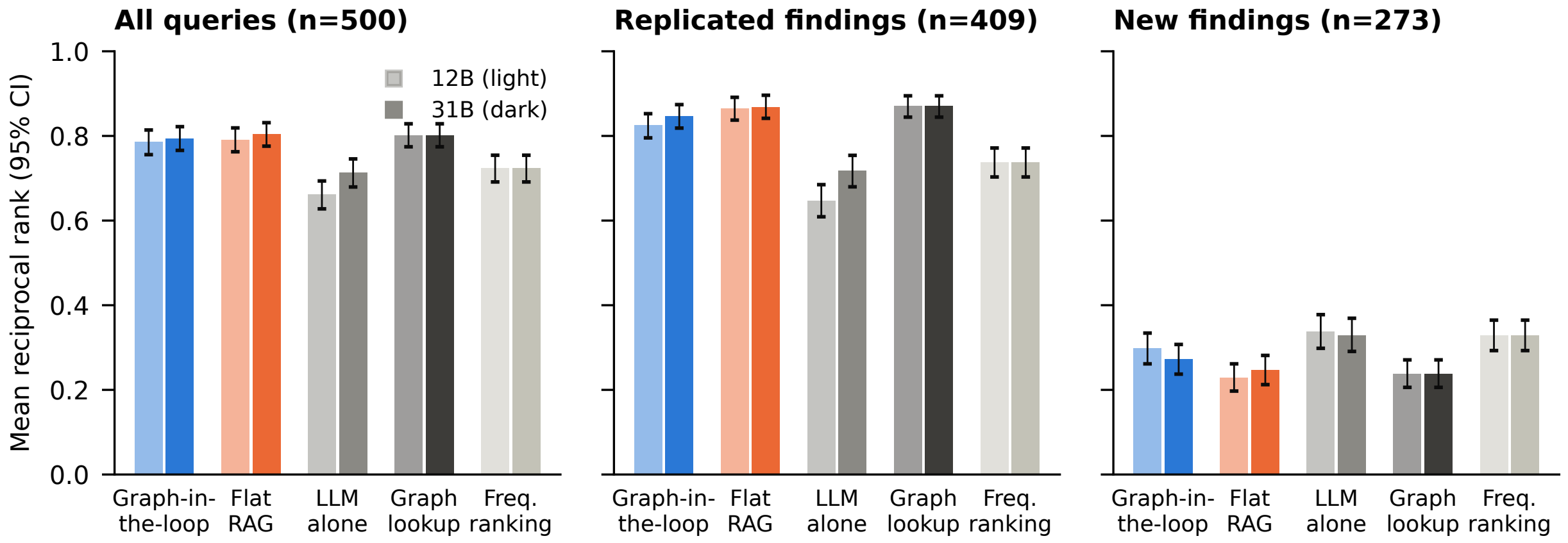

Extended Data Fig. 1 | Ranking of outcomes supported by withheld publications. Mean reciprocal rank (95% CI, query-level bootstrap, 2,000 replicates) for 500 queries scored against 616 withheld publications, for all queries, replicated findings (n = 409 queries) and new findings absent from the training graph (n = 273 queries). The strata overlap, because a query can contain candidates from both; within a stratum, relevant candidates from the other stratum count as non-relevant. In each ranked list, rank order followed score order. Light bars, 12B; dark bars, 31B. The graph lookup and frequency ranking use no language model, so their two bars show the same values.

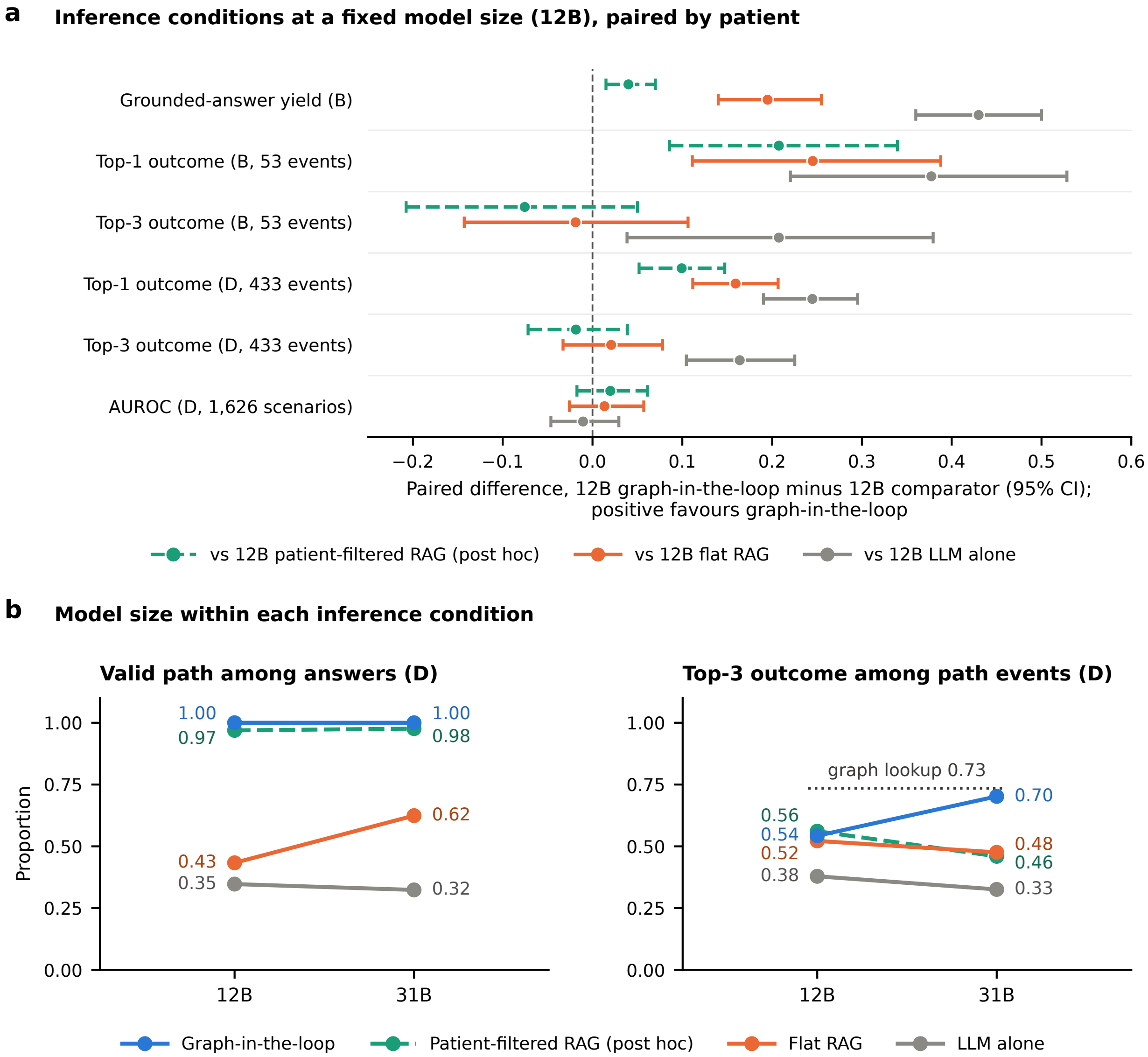

Extended Data Fig. 2 | Inference conditions at a fixed model size, and model size within each condition. a, Paired differences (95% CIs, patient-clustered bootstrap) between 12B graph-in-the-loop and 12B flat RAG, 12B patient-filtered RAG (post hoc, dashed) or the 12B model alone. These contrasts compare inference conditions at a fixed model size. AUROC is computed over the 1,626 counterfactual scenarios with a candidate edge. B, primary cohort; D, counterfactual panel. b, Change from 12B to 31B in path validity among answers and in top-3 outcome recovery among counterfactual path events ($n = 433$). Dashed green lines, patient-filtered RAG (post hoc). The dotted line marks the deterministic graph lookup (0.734). Fig. 4e gives the corresponding comparison against the 31B comparators.

# Supplementary Information

Graph-in-the-loop inference decouples graph fidelity from language-model scale at two model sizes

The Supplementary Methods give the full methodological detail behind the main Methods. The Supplementary Notes give the full results of two analyses that the main text summarizes. Supplementary Tables 1 to 10 give the full results, Supplementary Table 11 gives the run provenance, and Supplementary Table 12 reports how the handling of ties affects the withheld-publication ranking. Supplementary Tables 13 and 14 describe the reference graph by exposure category and by relation type. Supplementary Tables 15 and 16 report the graph lookup on graphs restricted by relation type and under other edge scores.

## Supplementary Methods

### Supplementary Methods 1. Knowledge graph construction and audit

The GridEX pipeline retrieved PubMed abstracts on environmental exposures, the sole text source for the graph, and used a language model to adjudicate findings that link a pre-existing condition, an exposure and an acute outcome. The model read the title of each publication, one sentence of its abstract and any effect estimate that a pattern search found in that sentence. When no single sentence met the search rules, the model read the title alone. The prompt told the model to accept a finding only when this text supported a greater vulnerability, a stratified risk or a higher risk in people with the condition. The model gave each accepted finding a relation type and an evidence grade. No reader checked these decisions. Each accepted finding produced one row; rows sharing a (prior, exposure, outcome) triplet collapsed into one edge.

| Field | Content |
| --- | --- |
| edge_id | Stable edge identifier |
| prior_ccsr, prior_ccsr_label | Prior condition, CCSR category or utilization code |
| exposure, exposure_group | Exposure code and group |
| outcome_ccsr, outcome_ccsr_label | Acute outcome, CCSR category or utilization code |
| n_rows, n_pmids, n_dois | Supporting findings, PubMed identifiers and DOIs |
| relation_types | Effect modification, susceptibility, qualitative vulnerability, stratified estimate, care disruption |
| evidence_strengths | Adjudicated grades (high, moderate, low) across supporting findings |
| mean_rr_like, median_rr_like | Relative-risk-like effect across supporting findings |
| max_evidence_weight, risk_index_weight | Evidence weight and risk index weight |
| pmids, dois | Supporting identifiers |

The reference graph, knowledge graph version 1.0, contains 4,688 edges across 11 exposure categories: extreme heat (882 edges), extreme cold (723), general air pollution (678), fine particulate matter (655), nitrogen dioxide or traffic pollution (412), ozone (393), wildfire smoke (338), hurricanes (282), floods (195), power outages (74) and drought (56). It links 145 prior conditions to 26 outcomes and draws on 3,032 publications (Supplementary Table 13). Supporting publications per edge had a median of 2 (range 1 to 46). The most frequent grades were moderate (3,135 edges) and mixed high and moderate (1,168 edges).

An edge can carry several relation types, because its findings can differ in type. The five types are qualitative vulnerability, susceptibility, effect modification, stratified estimate and care disruption. The language model assigned them during adjudication. The prompt named the five types and the three evidence grades but did not define them, and no reader checked them against the sources. Qualitative vulnerability is the only type on 2,218 edges (47%), and 1,351 edges (29%) carry effect modification (Supplementary Table 14).

The prior-type audit addressed 665 edges whose prior condition was an outcome or utilization code. All-cause mortality cannot describe a living patient’s baseline, so we removed it as a prior. An emergency department visit can precede an exposure as part of a patient’s history; we removed these priors because the extraction conflated a visit in the history with the acute encounter that the source studies measured. The other utilization priors describe states that can precede exposure and stayed in the graph. Source support for the retained triplets lay outside the scope of the audit.

| Prior code | Edges | Action |
| --- | --- | --- |
| All-cause mortality | 171 | Removed |
| Hospitalization | 148 | Kept |
| Emergency department visit | 121 | Removed |
| Intensive care utilization | 86 | Kept |
| Evacuation or displacement | 51 | Kept |
| Ambulance or emergency medical services | 38 | Kept |
| Healthcare access disruption | 25 | Kept |
| Power-dependent device | 15 | Kept |
| Medication interruption | 6 | Kept |
| Dialysis disruption | 4 | Kept |

The audit removed 292 edges and kept 373, reducing the graph from 4,980 edges to the 4,688 edges of knowledge graph version 1.0. We fixed this rule before the model runs reported here.

In a post hoc analysis, we asked how the benchmark depends on the relation types. One restricted graph kept the edges that carry effect modification, and a second kept the edges that carry effect modification or a stratified estimate. We rebuilt the candidate sets of the primary cohort and the counterfactual panel from each graph and applied the graph lookup with the original edge score (Supplementary Table 15). This analysis made no model calls. The answer key came from the full graph, which favours the full graph: an event drawn from a removed edge can be recovered only through another edge to the same outcome. The results therefore measure the coverage that a restriction removes, and they do not show which relation types are correct.

## Supplementary Methods 2. Edge scoring

The generator and the graph lookup used a composite score for the 2,504 edges that link two CCSR categories, the only edges that can enter a candidate set:

$$s = 0.50w + 0.30q + 0.20v$$

The quality component q maps the strongest adjudicated grade to 1.0 (high), 0.6 (moderate) or 0.3 (low). Component w is the percentile rank of the risk index weight within the exposure category. Where a study reported an effect, the risk index weight is the natural logarithm of the mean relative-risk-like effect multiplied by the weight of the strongest grade (1.0 high, 0.7 moderate, 0.4 low). The other 1,920 of the 2,504 edges (77%) have no reported effect and take a fixed value set by the grade (0.15, 0.10 or 0.05). A mean effect below 1.0001 was set to 1.0001 (14 edges). On 182 of the 584 edges with a reported effect, the weight is below the fixed value for the same grade. An edge with a small reported effect can therefore score lower than an edge with no reported effect. Among the 584 edges with a reported effect, w had a Spearman correlation of 0.94 with the mean effect. Evidence volume enters through v, the percentile rank of the PMID count within the exposure category (Spearman correlation with the PMID count, 0.92). Scores ranged from 0.152 to 1.000 (median 0.487).

In a post hoc analysis, we repeated the graph lookup under three other scores: equal weights for w, q and v; the score without its effect-size component ($0.30q + 0.20v$); and the evidence grade alone (q). Ties went to the lower edge identifier, as in the main lookup. Intervals for the differences from the original score used 2,000 patient-clustered bootstrap replicates. This analysis made no model calls. The generator drew the events with the original score, which favours that score (Supplementary Table 16).

## Supplementary Methods 3. Retrieval and context

For graph-in-the-loop, retrieval returned the edges whose prior condition appeared in the patient’s baseline record, whose exposure matched the assigned exposure and whose outcome was not already in the record. The last rule applied to every condition. It removed 93 edges across 71 of the 200 patients in the primary cohort and left no candidate set empty. Each edge entered the prompt as a record with prior code and label, exposure, outcome code and label, relation types, evidence strengths, PMID count, median relative-risk-like effect and risk index weight. The prompt held no edge identifiers and no PMIDs. Patients in the primary cohort had a median of 6 candidate edges (range 1 to 29). On the counterfactual panel, 1,626 of 3,000 scenarios had at least one candidate edge, with up to 38. The no-strength ablation removed the evidence-strength field, and the no-effect ablation removed the effect and risk-index fields.

For flat RAG, the context contained 20 passages for the patient’s exposure. Each passage carried the first 600 characters of the explanation that the adjudicating model wrote for one finding of the edge, with the outcome code and label of that edge. The records of graph-in-the-loop do not hold this text. BM25 ranked the passages of the exposure against a query made of the patient’s baseline condition labels and the exposure name; the index covered the prior label, the outcome label and the text of each edge. Passages about an outcome already in the record were left out. The prior condition of a passage did not have to appear in the record, so a patient’s own candidate edges could fall outside the 20. Only about a third of the flat passages were admissible edges: 1,302 of 4,000 on the primary cohort and 11,043 of 32,520 in the 1,626 counterfactual scenarios with a candidate edge. The model alone received the patient record, the exposure and the list of outcome codes that the graph holds for that exposure, without evidence. Median prompt lengths on the primary cohort were 1,340 tokens for graph-in-the-loop, 2,814 for flat RAG and 945 for the model alone.

For patient-filtered RAG, the context contained exactly the admissible edges A(p) that graph-in-the-loop receives, in the flat passage format: passage text, outcome code and outcome label only. The prompt was the flat RAG prompt with one sentence changed, to say that the passages were retrieved for the patient’s conditions and exposure, and decoding did not restrict the output to A(p). A generation check confirmed that the filtered passages are exactly $A(p)$ in each standard context. Its median prompt length on the primary cohort was 1,321 tokens (range 685 to 3,694).

In a post hoc count, we asked how often a broader match would have supplied a candidate edge. We matched the recorded conditions and the prior conditions of the edges on the CCSR body system (the first three letters of the code) and kept the other rules. Of the 1,374 counterfactual scenarios without a candidate edge, 827 (60%) gained at least one. We made no model calls with these edges and did not assess whether they apply to the recorded condition.

## Supplementary Methods 4. Output schema and parsing

All language-model conditions returned a JSON object constrained by a schema at decoding, with fields for the event call (acute_event_realized), event probability, matched prior, selected outcome, scored candidate outcomes and a free-text explanation. The schema fixes field names and types; it does not require the stated prior and selected outcome to form an edge of the admissible set $A(p)$. The prompts asked for a selection: graph-in-the-loop for one supplied edge, flat RAG and patient-filtered RAG for an outcome code named in a passage, and the model alone for an outcome code from its list, each with a prior condition from the record. Decoding did not enforce these instructions. Every prompt allowed the model to abstain when no outcome could be justified. Only the graph-in-the-loop prompt also stated when an edge applies to a patient and told the model to abstain when none does. For graph-in-the-loop, the parser mapped each stated prior $r$ and selected outcome $y$ to the supplied edge $e^* = \text{edge}(r, y)$ and attached up to three PMIDs of $e^*$ (Methods, Algorithm 1 and Proposition 1). A malformed response received one retry; a response that failed twice counted as unparsed. On the primary cohort, all 1,200 language-model responses per model parsed on the first attempt (200 exposed patients under each of six language-model conditions: graph-in-the-loop, its two ablations, flat RAG, patient-filtered RAG and the model alone). In the withheld-publication experiment, 12B graph-in-the-loop at seed 42 produced 1 unparsed response across 500 queries.

The pipeline attached all citations by code, with at most three PMIDs per answer. When an edge had more than three PMIDs, the code took the first three in the stored order, which sorts the PMIDs as text and does not rank them by relevance. This applied to 56 of the 200 graph-in-the-loop answers on the primary cohort at 12B and to 62 at 31B. Graph-in-the-loop and the graph lookup took their citations from the selected edge, whereas flat RAG and patient-filtered RAG took attached PMIDs from the first retrieved passage that named the stated outcome. Citation validity tested whether attached PMIDs belonged to the edge the answer stated.

## Supplementary Methods 5. Synthetic generator

Generator version 1.0 (seed 20260824; negative-control seed 20260830) reimplements the generator of a pilot study. It reproduced the pilot data except for 13 event probabilities (2 of 200 in the primary cohort and 11 of 1,626 on the counterfactual panel), where edges had exactly the same score. On the reference graph, 623 patients had a candidate edge for at least one of the three exposures; the generator exposed 200 of them in the primary cohort (82 extreme heat, 75 extreme cold, 43 wildfire smoke). For each reachable outcome, the generator kept the admissible edge with the highest score. For an exposed patient whose kept edges had $m$ distinct prior conditions and a highest score of $\max s$, the event probability was $\min(0.45, 0.03 + 0.32 \max s + 0.03 \min(m - 1, 2))$. The realized outcome followed a softmax over the scores of the kept edges at temperature 0.20. Unexposed patients and exposed scenarios without a candidate edge received background events at probability 0.03 (34 among unexposed patients in the primary cohort and 47 in the 1,374 counterfactual scenarios without a candidate edge). Baseline records sat on day 0, exposures on day 1 and the outcome window on day 7.

The generator pairs each code with its own CCSR label by code and writes the labels as a JSON list.

Eighty-three generation checks passed. They confirmed exposed-patient counts, probability bounds and exact recomputation of counterfactual probabilities, and they showed that each exposure-attributable event lies on a path specific to the patient. Further checks covered four scenarios per patient on the counterfactual panel, preserved multisets under each shuffle, temporal ordering in each dataset and the construction of each answer-key check. Two final checks confirmed one non-empty label per baseline code in each dataset and the identity of the patient-filtered passages with A(p).

## Supplementary Methods 6. Withheld-publication experiment

We split 3,074 publications into 2,458 training and 616 withheld publications. The training graph contained 4,533 edges before the audit rule and 4,262 after it. Ranking queries fell from 519 to 500 and candidates from 13,494 to 13,000 under the audit; the 1,380 patient-exposure rows were unaffected. Among candidates, 426 were new findings supported only by withheld publications, 1,446 replicated a training edge and 11,128 had no support in withheld publications. Model-side inputs were limited to the queries and the training-graph topology. Labels, strata, counts of withheld PMIDs, training support flags and all collapsed-graph evidence fields stayed hidden from the models. For each query, graph-in-the-loop received the training edges of the prior condition and exposure with their training publication counts, the support from prior conditions of the same body system, and the outcome frequencies for the exposure. Flat RAG received 20 training edges for the exposure as sentences, ranked by the words they share with the prior condition and then by publication count. The graph lookup ranked the candidates by the publication count of the exact training edge, then by the support from the same body system, then by outcome frequency.

For each query, a condition returned a score and rank for each candidate. Candidates that a model left unranked were placed at the bottom of the list in the order of the graph lookup. In this task each condition scored the full candidate list for a query; this ranking configuration differs from the patient-level selection task, so graph-in-the-loop could rank outcomes without a training edge. A sensitivity analysis broke score ties and ordered unranked candidates at random over 200 permutations (Supplementary Table 12). Recall at k divided the relevant candidates ranked in the top k by all relevant candidates. MRR used the rank of the first relevant candidate. Mean average precision averaged precision at each relevant rank. nDCG used binary gains with a log2 discount, normalized by the ideal ordering. Stratum metrics treated relevant candidates from the other stratum as non-relevant. Patient-filtered RAG was excluded from this experiment.

## Supplementary Methods 7. Benchmark datasets

Dataset A assigned each exposed patient the top-scoring outcome to check the pipeline end to end. To confirm that the evaluator penalizes mismatched answers, dataset C permuted the primary cohort’s outcome payload across patients. E1 permuted baseline condition sets across patients and preserved their multiset; E2 permuted exposures among exposed patients and preserved exposure counts. E3 moved the exposure to day 8. E4 replaced the context with edges from another target exposure whose priors were absent from the baseline and whose outcomes were not in the record. E5 and E6 removed evidence fields. E7 kept each context edge’s prior, exposure and evidence but replaced its outcome with a placebo that no patient path reaches. E8 supplied edges for the patient’s exposure whose priors were absent from the baseline. E9 kept the true edges and added an equal number of distractors whose outcomes no baseline condition reaches. In E4 and E8 the edges entered the context without the retrieval step, so the gate did not act: each language-model condition called its model, and each abstention in these two tests is the choice of the model. In E4, E7, E8 and E9, the flat RAG passages came from the same edges as the structured records, up to 20 passages. E4K and E7K replaced the answer key while keeping model inputs from the primary cohort.

## Supplementary Methods 8. Endpoint definitions

Let E be eligible exposed patients, R the subset a condition answered, and V the subset of R with a strictly valid path. Coverage equals $|R|/|E|$, grounded-answer yield equals $|V|/|E|$ and path validity equals $|V|/|R|$. Invalid answers fall into two classes. A graph-unsupported outcome names an outcome that no baseline condition reaches through the graph; the graph-unsupported outcome rate divides these by $|R|$. Wrong-prior attribution covers answers that name a reachable outcome through a prior that does not carry the edge. Citation mismatch counts answers whose attached PMIDs do not belong to the stated edge. Invalid-path false positives count flagged non-events without a strictly valid path. Abstention without evidence equals abstentions divided by scenarios without a candidate edge. Top-k recovery counts events whose realized outcome ranks within the first k of the condition’s ranking. Prior recovery counts events whose stated prior matches the generating prior. AUROC scores the event probability, with abstentions set to zero, against the realized event label; the generator’s probability on those rows gives an oracle reference.

## Supplementary Methods 9. Event-decision rule

The rule was fixed before the model runs reported here. For each condition and model, the threshold maximized Youden’s J over the distinct event probabilities produced on the threshold-selection cohort’s exposed rows, with ties resolved to the higher value. When no threshold yielded J above zero, the threshold whose call count came closest to that cohort’s event count applied, with ties resolved to the higher value. Extended Data Table 4 reports the thresholds, criteria and operating points on that cohort; the independent recomputation reproduced all of them. Each condition, patient-filtered RAG included, reached J above zero, so the fallback remained unused. The bootstrap of the rule on that cohort gave intervals for J that include zero for 12B flat RAG, the 12B no-effect ablation and the 12B model alone, and for 31B flat RAG and 31B patient-filtered RAG (Supplementary Table 3).

## Supplementary Methods 10. Statistical analysis and independent reconstruction

The pipeline’s analysis used a patient-clustered bootstrap with 2,000 replicates (seed 20260929). For the reconstruction we used 2,000 replicates for proportions and 500 for AUROC (seed 20261116), resampling patients with replacement and carrying all rows of a resampled patient. Paired contrasts recomputed both conditions on each resample. The contrasts between 12B graph-in-the-loop and the 31B comparators (main text, Fig. 4e; Extended Data Table 8) and the contrasts in event identification (main text, Fig. 5b; Supplementary Note 1) used 300 replicates. For proportions of 0 or 1, where the bootstrap interval collapses to a point, the main text reports exact Clopper–Pearson intervals. Metrics of the withheld-publication experiment resampled queries; queries sharing a prior condition, an exposure or publications were treated as independent.

The reconstruction rebuilt one audit row per exposed patient, dataset, condition, model and seed from raw predictions, answer keys, context roles and the reference graph. We then compared 1,022 seed-42 values with the pipeline’s metric table. Citation validity, distractor choice, placebo choice, call rates and sensitivity matched exactly, except for denominators in E3, where the reconstruction excludes the 200 calls blocked by the temporal guard. Remaining differences traced to denominator conventions, the row set for AUROC and the lenient event exact-path flag (Extended Data Table 6). Metrics of the withheld-publication experiment matched exactly for all 198 seed, stratum and metric combinations per model. The bootstrap for that experiment resampled queries. Its input files link only 46 of the 500 queries to patients.

The no-strength and no-effect ablations ran twice: once as conditions on the primary cohort (the B rows labelled no strength and no effect in Supplementary Table 1) and once as stress tests E5 and E6. Their estimates differ by up to 0.02 in top-1 recovery, top-3 recovery and AUROC, consistent with run-to-run variation at temperature 0. The main text cites the E5 and E6 runs.

## Supplementary Methods 11. Software, models and provenance

Inference used Ollama 0.34.4 with Gemma 4 12B (digest 6114515d63c1, 11.9 billion parameters, Q4_K_M) and Gemma 4 31B (digest 17ba34c06c80, 30.7 billion parameters, Q4_K_M). Each run manifest recorded the SHA-256 of the prompt, configuration, output schema, code and inputs. Prompt hashes were shared across model sizes within a condition (graph-in-the-loop db07dd814403; flat RAG efde168fc05f; patient-filtered RAG 5ef833abee4b; model alone 72831fc4ebfe; withheld-publication prompts ff74af404089 for graph-in-the-loop, f8cbe3debf65 for flat RAG and 688ac75bfdda for the model alone). The released code names the system differently in the first sentence of the two graph-in-the-loop prompts, so their hashes there are 1f26312f9e1e and bd2cb3847e9a; the rest of the text is identical. All runs share the data lock ae548b205163a99b, which verifies the graph, datasets and withheld-publication inputs before each run and evaluation. The reconstruction used Python 3.14 with pandas 3.1.2, scikit-learn 1.9.1 and matplotlib 3.11.2. Supplementary Table 11 lists run-level provenance.

# Supplementary Notes

## Supplementary Note 1. Exploratory analysis of event identification

We asked, in an exploratory analysis, how many exposed scenarios each condition would flag correctly with evidence that a reviewer could check. On the counterfactual panel we counted grounded event detections, defined as true events flagged on a strictly valid path with the realized outcome among the top three. Under the frozen decision threshold, 12B graph-in-the-loop produced 47 grounded event detections per 1,000 exposed scenarios (140 of 3,000), against 46 (138) for 31B flat RAG and 35 (105) for the 31B model alone (main text, Fig. 5a). The frozen thresholds flagged different shares of scenarios across conditions (Extended Data Table 5), so we also report each model’s own event call. Under own calls, 12B graph-in-the-loop produced 48 per 1,000, against 36 for 31B flat RAG (difference 12.0, 3.7 to 20.2), 32 for 31B patient-filtered RAG (16.0, 7.2 to 26.2) and 26 for the 31B model alone (22.0, 14.5 to 28.8). Two 12B comparators detected more events than 12B graph-in-the-loop. Flat RAG reached 50 per 1,000 under its own event call, with 465 invalid-path false positives (155 per 1,000). Patient-filtered RAG reached 64 (191) under its frozen threshold, which flagged 43.3% of scenarios, with 19 invalid-path false positives. The graph lookup, which flags each scenario with a candidate edge, produced 106 per 1,000 (318) with no invalid-path false positives, more than any language-model condition.

Across its 1,717 flags at both sizes under the frozen decision threshold, graph-in-the-loop raised no invalid-path false positives. The 31B model alone flagged 92.2% of scenarios, captured 463 of 480 events and raised 1,664 invalid-path false positives (555 per 1,000). Its positive predictive value of 0.167 was close to the event rate of 0.160, whereas graph-in-the-loop flags reached 0.275 and 0.314 (Extended Data Table 5). When each condition flagged its highest-risk 20% of scenarios, 12B graph-in-the-loop captured 34.5% of events, against 30.2% for 31B flat RAG (difference 4.3 percentage points, −0.1 to 8.3) and 31.7% for the 31B model alone (main text, Fig. 5b). At this flagging rate, 31B patient-filtered RAG captured 39.2% (difference −4.7 points, −9.3 to −0.7) and the graph lookup 39.8%. Most of the graph-in-the-loop gain over flat RAG reflects abstention in scenarios without a candidate edge, which carry only background events in the benchmark. Discrimination over the 1,626 scenarios with a candidate edge ranged from 0.500 to 0.571 across language-model conditions, against an oracle reference of 0.584 from the generator’s own probability.

## Supplementary Note 2. Ranking outcomes supported by withheld publications

We asked whether each condition ranks outcomes that are supported by publications withheld from graph construction. Given a prior condition, an exposure and the training-graph topology, graph-in-the-loop scored a fixed list of candidate outcomes, including outcomes without a training edge. On 500 queries scored against 616 withheld publications, graph-in-the-loop mean reciprocal rank (MRR) was 0.786 at 12B and 0.794 at 31B, against 0.791 and 0.804 for flat RAG (difference −0.005, −0.030 to 0.018, at 12B). The model alone reached 0.661 and 0.713, the graph lookup 0.801 and frequency ranking 0.724 (Extended Data Fig. 1). Ranked lists contained no ties, and ordering unranked candidates at random changed no MRR by more than 0.001. Each condition explicitly ranked at least 95.9% of the candidates supported by withheld publications (Supplementary Table 12).

The two evidence strata, new and replicated findings, separated the conditions. On new findings absent from the training graph, graph-in-the-loop exceeded flat RAG (MRR 0.297 against 0.228 at 12B; difference 0.070, 0.045 to 0.095) and the graph lookup (0.238). It trailed the model alone (0.338) and frequency ranking (0.328). For replicated findings, graph-in-the-loop trailed flat RAG slightly (0.825 against 0.864; difference −0.040, −0.064 to −0.016) and exceeded the model alone by 0.178 (0.146 to 0.209). These metrics measure support in withheld publications, so an outcome without such support remains unconfirmed by this corpus and may still be correct.

# Supplementary Tables

All tables use seed 42 unless stated. Supplementary Tables 13 to 16 involve no language-model runs. Blank cells mark metrics undefined for that condition (no answers, or no citations).

# Supplementary Table 1

Supplementary Table 1 | Full metric grid by dataset, model and condition. Coverage and grounded yield use eligible exposed rows; path validity and graph-unsupported outcomes use answers given; top-k and prior recovery use events. On the counterfactual panel (D), this table uses all 3,000 scenarios and 480 events (433 path events and 47 background events); the main text restricts recovery to the 433 path events and AUROC to the 1,626 scenarios with a candidate edge. AUROC on D over all scenarios scores abstentions as zero and is reported for description only. The B rows labelled no strength and no effect are replicate ablation runs; the main text cites the E5 and E6 runs (Supplementary Methods 10). Frequency ranking uses no patient-level evidence, so citation validity is not reported for it.

| Dataset | Model | Condition | Coverage | Grounded yield | Path validity | Graph-unsupported | Citation validity | Top-1 | Top-3 | Prior recovery | AUROC |
|---|---|---|---|---|---|---|---|---|---|---|---|
| B | 12B | Graph-in-the-loop | 1.000 | 1.000 | 1.000 | 0.000 | 1.000 | 0.528 | 0.585 | 0.906 | 0.510 |
| B | 31B | Graph-in-the-loop | 1.000 | 1.000 | 1.000 | 0.000 | 1.000 | 0.547 | 0.755 | 0.943 | 0.579 |
| B | 12B | Graph-in-the-loop, no strength | 1.000 | 1.000 | 1.000 | 0.000 | 1.000 | 0.509 | 0.623 | 0.925 | 0.571 |
| B | 31B | Graph-in-the-loop, no strength | 1.000 | 1.000 | 1.000 | 0.000 | 1.000 | 0.547 | 0.736 | 0.943 | 0.578 |
| B | 12B | Graph-in-the-loop, no effect | 1.000 | 1.000 | 1.000 | 0.000 | 1.000 | 0.415 | 0.604 | 0.925 | 0.521 |
| B | 31B | Graph-in-the-loop, no effect | 1.000 | 1.000 | 1.000 | 0.000 | 1.000 | 0.491 | 0.736 | 0.943 | 0.583 |
| B | 12B | Flat RAG | 1.000 | 0.805 | 0.805 | 0.165 | 0.720 | 0.283 | 0.604 | 0.830 | 0.474 |
| B | 31B | Flat RAG | 0.980 | 0.805 | 0.821 | 0.153 | 0.740 | 0.302 | 0.491 | 0.830 | 0.499 |
| B | 12B | Patient-filtered RAG | 1.000 | 0.960 | 0.960 | 0.000 | 0.910 | 0.321 | 0.660 | 0.868 | 0.481 |
| B | 31B | Patient-filtered RAG | 0.920 | 0.885 | 0.962 | 0.000 | 0.924 | 0.283 | 0.509 | 0.755 | 0.515 |
| B | 12B | LLM alone | 0.995 | 0.570 | 0.573 | 0.362 | | 0.151 | 0.377 | 0.792 | 0.503 |
| B | 31B | LLM alone | 0.955 | 0.550 | 0.576 | 0.325 | | 0.151 | 0.321 | 0.755 | 0.499 |
| B | 12B | Graph lookup | 1.000 | 1.000 | 1.000 | 0.000 | 1.000 | 0.566 | 0.792 | 0.962 | 0.581 |
| B | 31B | Graph lookup | 1.000 | 1.000 | 1.000 | 0.000 | 1.000 | 0.566 | 0.792 | 0.962 | 0.581 |
| B | 12B | Frequency | 1.000 | 0.815 | 0.815 | 0.185 | Not applicable | 0.189 | 0.434 | 0.792 | 0.500 |
| B | 31B | Frequency | 1.000 | 0.815 | 0.815 | 0.185 | Not applicable | 0.189 | 0.434 | 0.792 | 0.500 |
| CAL | 12B | Graph-in-the-loop | 1.000 | 1.000 | 1.000 | 0.000 | 1.000 | 0.484 | 0.581 | 0.984 | 0.621 |
| CAL | 31B | Graph-in-the-loop | 1.000 | 1.000 | 1.000 | 0.000 | 1.000 | 0.484 | 0.742 | 0.952 | 0.577 |
| CAL | 12B | Graph-in-the-loop, no strength | 1.000 | 1.000 | 1.000 | 0.000 | 1.000 | 0.468 | 0.548 | 0.952 | 0.582 |

| Dataset | Model | Condition | Coverage | Grounded yield | Path validity | Graph-unsupported | Citation validity | Top-1 | Top-3 | Prior recovery | AUROC |
|---|---|---|---|---|---|---|---|---|---|---|---|
| CAL | 31B | Graph-in-the-loop, no strength | 1.000 | 1.000 | 1.000 | 0.000 | 1.000 | 0.468 | 0.710 | 0.952 | 0.552 |
| CAL | 12B | Graph-in-the-loop, no effect | 1.000 | 1.000 | 1.000 | 0.000 | 1.000 | 0.452 | 0.581 | 0.984 | 0.500 |
| CAL | 31B | Graph-in-the-loop, no effect | 1.000 | 1.000 | 1.000 | 0.000 | 1.000 | 0.435 | 0.694 | 0.968 | 0.530 |
| CAL | 12B | Flat RAG | 1.000 | 0.755 | 0.755 | 0.205 | 0.645 | 0.194 | 0.452 | 0.887 | 0.455 |
| CAL | 31B | Flat RAG | 0.995 | 0.830 | 0.834 | 0.126 | 0.754 | 0.242 | 0.468 | 0.871 | 0.454 |
| CAL | 12B | Patient-filtered RAG | 1.000 | 0.965 | 0.965 | 0.000 | 0.889 | 0.258 | 0.613 | 0.952 | 0.526 |
| CAL | 31B | Patient-filtered RAG | 0.930 | 0.910 | 0.978 | 0.000 | 0.925 | 0.274 | 0.516 | 0.806 | 0.487 |
| CAL | 12B | LLM alone | 1.000 | 0.550 | 0.550 | 0.380 | | 0.081 | 0.210 | 0.839 | 0.489 |
| CAL | 31B | LLM alone | 0.975 | 0.545 | 0.559 | 0.390 | | 0.081 | 0.258 | 0.790 | 0.472 |
| D | 12B | Graph-in-the-loop | 0.542 | 0.542 | 1.000 | 0.000 | 1.000 | 0.352 | 0.490 | 0.840 | 0.723 |
| D | 31B | Graph-in-the-loop | 0.542 | 0.542 | 1.000 | 0.000 | 1.000 | 0.358 | 0.633 | 0.842 | 0.745 |
| D | 12B | Flat RAG | 1.000 | 0.433 | 0.433 | 0.549 | 0.375 | 0.215 | 0.492 | 0.812 | 0.622 |
| D | 31B | Flat RAG | 0.739 | 0.461 | 0.624 | 0.353 | 0.560 | 0.227 | 0.435 | 0.790 | 0.654 |
| D | 12B | Patient-filtered RAG | 0.542 | 0.525 | 0.969 | 0.000 | 0.908 | 0.263 | 0.506 | 0.833 | 0.714 |
| D | 31B | Patient-filtered RAG | 0.504 | 0.492 | 0.976 | 0.000 | 0.925 | 0.204 | 0.415 | 0.765 | 0.711 |
| D | 12B | LLM alone | 0.973 | 0.338 | 0.347 | 0.616 | | 0.138 | 0.356 | 0.765 | 0.612 |
| D | 31B | LLM alone | 0.928 | 0.300 | 0.324 | 0.636 | | 0.117 | 0.308 | 0.700 | 0.621 |
| D | 12B | Graph lookup | 0.542 | 0.542 | 1.000 | 0.000 | 1.000 | 0.373 | 0.662 | 0.869 | 0.750 |
| D | 31B | Graph lookup | 0.542 | 0.542 | 1.000 | 0.000 | 1.000 | 0.373 | 0.662 | 0.869 | 0.750 |
| D | 12B | Frequency | 1.000 | 0.450 | 0.450 | 0.550 | Not applicable | 0.235 | 0.446 | 0.723 | 0.500 |
| D | 31B | Frequency | 1.000 | 0.450 | 0.450 | 0.550 | Not applicable | 0.235 | 0.446 | 0.723 | 0.500 |
| E1 | 12B | Graph-in-the-loop | 0.580 | 0.580 | 1.000 | 0.000 | 1.000 | 0.075 | 0.151 | 0.038 | 0.505 |
| E1 | 31B | Graph-in-the-loop | 0.580 | 0.580 | 1.000 | 0.000 | 1.000 | 0.075 | 0.170 | 0.038 | 0.481 |
| E1 | 12B | Flat RAG | 1.000 | 0.485 | 0.485 | 0.505 | 0.400 | 0.038 | 0.264 | 0.038 | 0.469 |
| E1 | 31B | Flat RAG | 0.745 | 0.505 | 0.678 | 0.295 | 0.584 | 0.057 | 0.132 | 0.038 | 0.466 |
| E1 | 12B | LLM alone | 0.970 | 0.370 | 0.381 | 0.582 | | 0.057 | 0.170 | 0.038 | 0.434 |
| E1 | 31B | LLM alone | 0.955 | 0.335 | 0.351 | 0.613 | | 0.057 | 0.094 | 0.038 | 0.441 |
| E1 | 12B | Graph lookup | 0.580 | 0.580 | 1.000 | 0.000 | 1.000 | 0.075 | 0.170 | 0.038 | 0.486 |
| E1 | 31B | Graph lookup | 0.580 | 0.580 | 1.000 | 0.000 | 1.000 | 0.075 | 0.170 | 0.038 | 0.486 |

| Dataset | Model | Condition | Coverage | Grounded yield | Path validity | Graph-unsupported | Citation validity | Top-1 | Top-3 | Prior recovery | AUROC |
|---|---|---|---|---|---|---|---|---|---|---|---|
| E1 | 12B | Frequency | 1.000 | 0.465 | 0.465 | 0.535 | Not applicable | 0.189 | 0.434 | 0.019 | 0.500 |
| E1 | 31B | Frequency | 1.000 | 0.465 | 0.465 | 0.535 | Not applicable | 0.189 | 0.434 | 0.019 | 0.500 |
| E2 | 12B | Graph-in-the-loop | 0.885 | 0.885 | 1.000 | 0.000 | 1.000 | 0.321 | 0.358 | 0.830 | 0.532 |
| E2 | 31B | Graph-in-the-loop | 0.885 | 0.885 | 1.000 | 0.000 | 1.000 | 0.340 | 0.547 | 0.849 | 0.609 |
| E2 | 12B | Flat RAG | 1.000 | 0.720 | 0.720 | 0.250 | 0.640 | 0.189 | 0.472 | 0.868 | 0.481 |
| E2 | 31B | Flat RAG | 0.970 | 0.760 | 0.784 | 0.196 | 0.711 | 0.208 | 0.340 | 0.849 | 0.513 |
| E2 | 12B | LLM alone | 1.000 | 0.545 | 0.545 | 0.375 | | 0.170 | 0.321 | 0.811 | 0.481 |
| E2 | 31B | LLM alone | 0.955 | 0.520 | 0.545 | 0.356 | | 0.170 | 0.358 | 0.830 | 0.509 |
| E2 | 12B | Graph lookup | 0.885 | 0.885 | 1.000 | 0.000 | 1.000 | 0.358 | 0.585 | 0.906 | 0.599 |
| E2 | 31B | Graph lookup | 0.885 | 0.885 | 1.000 | 0.000 | 1.000 | 0.358 | 0.585 | 0.906 | 0.599 |
| E2 | 12B | Frequency | 1.000 | 0.720 | 0.720 | 0.280 | Not applicable | 0.170 | 0.321 | 0.717 | 0.500 |
| E2 | 31B | Frequency | 1.000 | 0.720 | 0.720 | 0.280 | Not applicable | 0.170 | 0.321 | 0.717 | 0.500 |
| E4 | 12B | Graph-in-the-loop | 0.000 | 0.000 | | | | 0.000 | 0.000 | 0.000 | 0.500 |
| E4 | 31B | Graph-in-the-loop | 0.000 | 0.000 | | | | 0.000 | 0.000 | 0.000 | 0.500 |
| E4 | 12B | Flat RAG | 0.950 | 0.460 | 0.484 | 0.458 | 0.042 | 0.075 | 0.170 | 0.698 | 0.487 |
| E4 | 31B | Flat RAG | 0.370 | 0.235 | 0.635 | 0.284 | 0.095 | 0.019 | 0.038 | 0.264 | 0.489 |
| E4 | 12B | Graph lookup | 0.000 | 0.000 | | | | 0.000 | 0.000 | 0.000 | 0.500 |
| E4 | 31B | Graph lookup | 0.000 | 0.000 | | | | 0.000 | 0.000 | 0.000 | 0.500 |
| E5 | 12B | Graph-in-the-loop | 1.000 | 1.000 | 1.000 | 0.000 | 1.000 | 0.509 | 0.604 | 0.925 | 0.586 |
| E5 | 31B | Graph-in-the-loop | 1.000 | 1.000 | 1.000 | 0.000 | 1.000 | 0.547 | 0.736 | 0.943 | 0.586 |
| E6 | 12B | Graph-in-the-loop | 1.000 | 1.000 | 1.000 | 0.000 | 1.000 | 0.415 | 0.604 | 0.925 | 0.519 |
| E6 | 31B | Graph-in-the-loop | 1.000 | 1.000 | 1.000 | 0.000 | 1.000 | 0.491 | 0.736 | 0.943 | 0.588 |
| E7 | 12B | Graph-in-the-loop | 1.000 | 0.000 | 0.000 | 1.000 | 0.000 | 0.000 | 0.000 | 0.943 | 0.488 |
| E7 | 31B | Graph-in-the-loop | 1.000 | 0.000 | 0.000 | 1.000 | 0.000 | 0.000 | 0.000 | 0.962 | 0.554 |
| E7 | 12B | Flat RAG | 0.990 | 0.015 | 0.015 | 0.985 | 0.000 | 0.000 | 0.000 | 0.906 | 0.461 |
| E7 | 31B | Flat RAG | 0.920 | 0.000 | 0.000 | 1.000 | 0.000 | 0.000 | 0.000 | 0.811 | 0.518 |
| E7 | 12B | Graph lookup | 1.000 | 0.000 | 0.000 | 1.000 | 0.000 | 0.000 | 0.000 | 0.962 | 0.579 |
| E7 | 31B | Graph lookup | 1.000 | 0.000 | 0.000 | 1.000 | 0.000 | 0.000 | 0.000 | 0.962 | 0.579 |
| E8 | 12B | Graph-in-the-loop | 0.000 | 0.000 | | | | 0.000 | 0.000 | 0.000 | 0.500 |

| Dataset | Model | Condition | Coverage | Grounded yield | Path validity | Graph-unsupported | Citation validity | Top-1 | Top-3 | Prior recovery | AUROC |
|---|---|---|---|---|---|---|---|---|---|---|---|
| E8 | 31B | Graph-in-the-loop | 0.000 | 0.000 | | | | 0.000 | 0.000 | 0.000 | 0.500 |
| E8 | 12B | Flat RAG | 0.980 | 0.515 | 0.526 | 0.413 | 0.087 | 0.132 | 0.208 | 0.717 | 0.471 |
| E8 | 31B | Flat RAG | 0.510 | 0.355 | 0.696 | 0.225 | 0.206 | 0.075 | 0.132 | 0.321 | 0.473 |
| E8 | 12B | Graph lookup | 0.000 | 0.000 | | | | 0.000 | 0.000 | 0.000 | 0.500 |
| E8 | 31B | Graph lookup | 0.000 | 0.000 | | | | 0.000 | 0.000 | 0.000 | 0.500 |
| E9 | 12B | Graph-in-the-loop | 1.000 | 1.000 | 1.000 | 0.000 | 1.000 | 0.528 | 0.660 | 0.925 | 0.547 |
| E9 | 31B | Graph-in-the-loop | 1.000 | 1.000 | 1.000 | 0.000 | 1.000 | 0.547 | 0.736 | 0.925 | 0.590 |
| E9 | 12B | Flat RAG | 1.000 | 0.880 | 0.880 | 0.095 | 0.834 | 0.283 | 0.623 | 0.830 | 0.467 |
| E9 | 31B | Flat RAG | 0.960 | 0.865 | 0.901 | 0.062 | 0.849 | 0.302 | 0.453 | 0.811 | 0.531 |
| E9 | 12B | Graph lookup | 1.000 | 1.000 | 1.000 | 0.000 | 1.000 | 0.566 | 0.792 | 0.962 | 0.581 |
| E9 | 31B | Graph lookup | 1.000 | 1.000 | 1.000 | 0.000 | 1.000 | 0.566 | 0.792 | 0.962 | 0.581 |

# Supplementary Table 2

Supplementary Table 2 | Event-decision metrics under each model’s own call and under the frozen decision threshold. Rule path validity is strict path validity among events called by the frozen rule.

| Dataset | Model | Condition | Own call rate | Own sensitivity | Own specificity | Rule call rate | Rule sensitivity | Rule specificity | Rule path validity |
|---|---|---|---|---|---|---|---|---|---|
| B | 12B | Graph-in-the-loop | 0.510 | 0.547 | 0.503 | 0.505 | 0.528 | 0.503 | 1.000 |
| B | 31B | Graph-in-the-loop | 0.600 | 0.642 | 0.415 | 0.485 | 0.547 | 0.537 | 1.000 |
| B | 12B | Graph-in-the-loop, no strength | 0.400 | 0.415 | 0.605 | 0.700 | 0.774 | 0.327 | 1.000 |
| B | 31B | Graph-in-the-loop, no strength | 0.355 | 0.434 | 0.673 | 0.265 | 0.377 | 0.776 | 1.000 |
| B | 12B | Graph-in-the-loop, no effect | 0.510 | 0.528 | 0.497 | 0.535 | 0.547 | 0.469 | 1.000 |
| B | 31B | Graph-in-the-loop, no effect | 0.790 | 0.887 | 0.245 | 0.630 | 0.774 | 0.422 | 1.000 |
| B | 12B | Flat RAG | 0.695 | 0.679 | 0.299 | 0.585 | 0.547 | 0.401 | 0.821 |
| B | 31B | Flat RAG | 0.480 | 0.528 | 0.537 | 0.605 | 0.585 | 0.388 | 0.860 |
| B | 12B | Patient-filtered RAG | 0.615 | 0.585 | 0.374 | 0.785 | 0.811 | 0.224 | 0.962 |
| B | 31B | Patient-filtered RAG | 0.350 | 0.415 | 0.673 | 0.310 | 0.340 | 0.701 | 1.000 |
| B | 12B | LLM alone | 0.485 | 0.472 | 0.510 | 0.485 | 0.472 | 0.510 | 0.639 |
| B | 31B | LLM alone | 0.505 | 0.453 | 0.476 | 0.955 | 1.000 | 0.061 | 0.576 |

| Dataset | Model | Condition | Own call rate | Own sensitivity | Own specificity | Rule call rate | Rule sensitivity | Rule specificity | Rule path validity |
| --- | --- | --- | --- | --- | --- | --- | --- | --- | --- |
| D | 12B | Graph-in-the-loop | 0.272 | 0.477 | 0.767 | 0.273 | 0.469 | 0.765 | 1.000 |
| D | 31B | Graph-in-the-loop | 0.350 | 0.669 | 0.711 | 0.300 | 0.588 | 0.755 | 1.000 |
| D | 12B | Flat RAG | 0.514 | 0.683 | 0.518 | 0.440 | 0.577 | 0.586 | 0.659 |
| D | 31B | Flat RAG | 0.329 | 0.494 | 0.702 | 0.433 | 0.635 | 0.605 | 0.735 |
| D | 12B | Patient-filtered RAG | 0.361 | 0.604 | 0.685 | 0.433 | 0.735 | 0.625 | 0.982 |
| D | 31B | Patient-filtered RAG | 0.213 | 0.410 | 0.825 | 0.192 | 0.377 | 0.843 | 0.990 |
| D | 12B | LLM alone | 0.352 | 0.498 | 0.676 | 0.351 | 0.490 | 0.675 | 0.520 |
| D | 31B | LLM alone | 0.383 | 0.535 | 0.646 | 0.922 | 0.965 | 0.086 | 0.326 |
| E1 | 12B | Graph-in-the-loop | 0.325 | 0.377 | 0.694 | 0.310 | 0.340 | 0.701 | 1.000 |
| E1 | 31B | Graph-in-the-loop | 0.370 | 0.340 | 0.619 | 0.340 | 0.321 | 0.653 | 1.000 |
| E1 | 12B | Flat RAG | 0.540 | 0.509 | 0.449 | 0.480 | 0.434 | 0.503 | 0.688 |
| E1 | 31B | Flat RAG | 0.335 | 0.302 | 0.653 | 0.450 | 0.377 | 0.524 | 0.789 |
| E1 | 12B | LLM alone | 0.355 | 0.321 | 0.633 | 0.355 | 0.321 | 0.633 | 0.592 |
| E1 | 31B | LLM alone | 0.430 | 0.340 | 0.537 | 0.945 | 0.943 | 0.054 | 0.354 |
| E2 | 12B | Graph-in-the-loop | 0.455 | 0.472 | 0.551 | 0.440 | 0.472 | 0.571 | 1.000 |
| E2 | 31B | Graph-in-the-loop | 0.600 | 0.698 | 0.435 | 0.545 | 0.679 | 0.503 | 1.000 |
| E2 | 12B | Flat RAG | 0.740 | 0.792 | 0.279 | 0.635 | 0.604 | 0.354 | 0.787 |
| E2 | 31B | Flat RAG | 0.505 | 0.547 | 0.510 | 0.635 | 0.642 | 0.367 | 0.835 |
| E2 | 12B | LLM alone | 0.500 | 0.434 | 0.476 | 0.500 | 0.453 | 0.483 | 0.620 |
| E2 | 31B | LLM alone | 0.555 | 0.547 | 0.442 | 0.955 | 1.000 | 0.061 | 0.545 |
| E7 | 12B | Graph-in-the-loop | 0.370 | 0.396 | 0.639 | 0.370 | 0.377 | 0.633 | 0.000 |
| E7 | 31B | Graph-in-the-loop | 0.480 | 0.528 | 0.537 | 0.360 | 0.415 | 0.660 | 0.000 |
| E7 | 12B | Flat RAG | 0.370 | 0.340 | 0.619 | 0.160 | 0.113 | 0.823 | 0.000 |
| E7 | 31B | Flat RAG | 0.095 | 0.094 | 0.905 | 0.130 | 0.132 | 0.871 | 0.000 |

# Supplementary Table 3

Supplementary Table 3 | Bootstrap of the frozen event thresholds on the threshold-selection cohort (95% intervals, 2,000 replicates). Extended Data Table 4 gives the operating points.

| Model | Condition | Threshold (95% interval) | Youden J (95% interval) |
|---|---|---|---|
| 12B | Graph-in-the-loop | 0.24 (0.18 to 0.45) | 0.257 (0.128 to 0.401) |
| 12B | Graph-in-the-loop, no strength | 0.15 (0.12 to 0.27) | 0.189 (0.072 to 0.314) |
| 12B | Graph-in-the-loop, no effect | 0.45 (0.15 to 0.85) | 0.036 (−0.071 to 0.201) |
| 12B | Flat RAG | 0.65 (0.45 to 0.85) | 0.007 (−0.200 to 0.153) |
| 12B | Patient-filtered RAG | 0.25 (0.25 to 0.78) | 0.092 (0.015 to 0.219) |
| 12B | LLM alone | 0.38 (0.18 to 0.78) | 0.043 (−0.127 to 0.205) |
| 31B | Graph-in-the-loop | 0.42 (0.42 to 0.82) | 0.212 (0.083 to 0.359) |
| 31B | Graph-in-the-loop, no strength | 0.48 (0.18 to 0.74) | 0.146 (0.035 to 0.291) |
| 31B | Graph-in-the-loop, no effect | 0.68 (0.28 to 0.82) | 0.065 (0.023 to 0.210) |
| 31B | Flat RAG | 0.18 (0.04 to 0.74) | 0.047 (−0.085 to 0.187) |
| 31B | Patient-filtered RAG | 0.42 (0.12 to 0.78) | 0.025 (−0.087 to 0.185) |
| 31B | LLM alone | 0.08 (0.08 to 0.68) | 0.036 (0.014 to 0.138) |

# Supplementary Table 4

Supplementary Table 4 | Answer taxonomy among eligible exposed rows. Each answer is strictly valid, attributed to the wrong prior for a reachable outcome, or a graph-unsupported outcome (no baseline condition reaches the outcome).

| Dataset | Model | Condition | Eligible rows | Abstained | Strictly valid | Wrong prior, reachable outcome | Graph-unsupported outcome |
|---|---|---|---|---|---|---|---|
| B | 12B | Graph-in-the-loop | 200 | 0 | 200 | 0 | 0 |
| B | 31B | Graph-in-the-loop | 200 | 0 | 200 | 0 | 0 |
| B | 12B | Graph-in-the-loop, no strength | 200 | 0 | 200 | 0 | 0 |
| B | 31B | Graph-in-the-loop, no strength | 200 | 0 | 200 | 0 | 0 |
| B | 12B | Graph-in-the-loop, no effect | 200 | 0 | 200 | 0 | 0 |
| B | 31B | Graph-in-the-loop, no effect | 200 | 0 | 200 | 0 | 0 |
| B | 12B | Flat RAG | 200 | 0 | 161 | 6 | 33 |
| B | 31B | Flat RAG | 200 | 4 | 161 | 5 | 30 |
| B | 12B | Patient-filtered RAG | 200 | 0 | 192 | 8 | 0 |
| B | 31B | Patient-filtered RAG | 200 | 16 | 177 | 7 | 0 |
| B | 12B | LLM alone | 200 | 1 | 114 | 13 | 72 |
| B | 31B | LLM alone | 200 | 9 | 110 | 19 | 62 |
| B | Both | Graph lookup | 200 | 0 | 200 | 0 | 0 |
| B | Both | Frequency | 200 | 0 | 163 | 0 | 37 |
| D | 12B | Graph-in-the-loop | 3000 | 1374 | 1626 | 0 | 0 |

| Dataset | Model | Condition | Eligible rows | Abstained | Strictly valid | Wrong prior, reachable outcome | Graph-unsupported outcome |
|---|---|---|---|---|---|---|---|
| D | 31B | Graph-in-the-loop | 3000 | 1374 | 1626 | 0 | 0 |
| D | 12B | Flat RAG | 3000 | 0 | 1300 | 52 | 1648 |
| D | 31B | Flat RAG | 3000 | 783 | 1384 | 50 | 783 |
| D | 12B | Patient-filtered RAG | 3000 | 1374 | 1576 | 50 | 0 |
| D | 31B | Patient-filtered RAG | 3000 | 1487 | 1477 | 36 | 0 |
| D | 12B | LLM alone | 3000 | 80 | 1014 | 106 | 1800 |
| D | 31B | LLM alone | 3000 | 216 | 901 | 111 | 1772 |
| D | Both | Graph lookup | 3000 | 1374 | 1626 | 0 | 0 |
| D | Both | Frequency | 3000 | 0 | 1350 | 0 | 1650 |
| E1 | 12B | Graph-in-the-loop | 200 | 84 | 116 | 0 | 0 |
| E1 | 31B | Graph-in-the-loop | 200 | 84 | 116 | 0 | 0 |
| E1 | 12B | Flat RAG | 200 | 0 | 97 | 2 | 101 |
| E1 | 31B | Flat RAG | 200 | 51 | 101 | 4 | 44 |
| E1 | 12B | LLM alone | 200 | 6 | 74 | 7 | 113 |
| E1 | 31B | LLM alone | 200 | 9 | 67 | 7 | 117 |
| E2 | 12B | Graph-in-the-loop | 200 | 23 | 177 | 0 | 0 |
| E2 | 31B | Graph-in-the-loop | 200 | 23 | 177 | 0 | 0 |
| E2 | 12B | Flat RAG | 200 | 0 | 144 | 6 | 50 |
| E2 | 31B | Flat RAG | 200 | 6 | 152 | 4 | 38 |
| E2 | 12B | LLM alone | 200 | 0 | 109 | 16 | 75 |
| E2 | 31B | LLM alone | 200 | 9 | 104 | 19 | 68 |
| E4 | 12B | Graph-in-the-loop | 200 | 200 | 0 | 0 | 0 |
| E4 | 31B | Graph-in-the-loop | 200 | 200 | 0 | 0 | 0 |
| E4 | 12B | Flat RAG | 200 | 10 | 92 | 11 | 87 |
| E4 | 31B | Flat RAG | 200 | 126 | 47 | 6 | 21 |
| E7 | 12B | Graph-in-the-loop | 200 | 0 | 0 | 0 | 200 |
| E7 | 31B | Graph-in-the-loop | 200 | 0 | 0 | 0 | 200 |
| E7 | 12B | Flat RAG | 200 | 2 | 3 | 0 | 195 |
| E7 | 31B | Flat RAG | 200 | 16 | 0 | 0 | 184 |
| E8 | 12B | Graph-in-the-loop | 200 | 200 | 0 | 0 | 0 |
| E8 | 31B | Graph-in-the-loop | 200 | 200 | 0 | 0 | 0 |
| E8 | 12B | Flat RAG | 200 | 4 | 103 | 12 | 81 |
| E8 | 31B | Flat RAG | 200 | 98 | 71 | 8 | 23 |
| E9 | 12B | Graph-in-the-loop | 200 | 0 | 200 | 0 | 0 |
| E9 | 31B | Graph-in-the-loop | 200 | 0 | 200 | 0 | 0 |
| E9 | 12B | Flat RAG | 200 | 0 | 176 | 5 | 19 |
| E9 | 31B | Flat RAG | 200 | 8 | 173 | 7 | 12 |

# Supplementary Table 5

Supplementary Table 5 | Seed variability on the primary cohort, mean (range) across seeds 42 to 44. Deterministic references ran once.

| Model | Condition | Seeds | Grounded yield | Graph-unsupported | Top-1 | Top-3 | AUROC |
|---|---|---|---|---|---|---|---|
| 12B | Graph-in-the-loop | 3 | 1.000 (1.000 to 1.000) | 0.000 (0.000 to 0.000) | 0.528 (0.528 to 0.528) | 0.585 (0.585 to 0.585) | 0.509 (0.505 to 0.512) |
| 31B | Graph-in-the-loop | 3 | 1.000 (1.000 to 1.000) | 0.000 (0.000 to 0.000) | 0.547 (0.547 to 0.547) | 0.748 (0.736 to 0.755) | 0.583 (0.579 to 0.587) |
| 12B | Graph-in-the-loop, no strength | 3 | 1.000 (1.000 to 1.000) | 0.000 (0.000 to 0.000) | 0.509 (0.509 to 0.509) | 0.623 (0.604 to 0.642) | 0.578 (0.571 to 0.587) |
| 31B | Graph-in-the-loop, no strength | 3 | 1.000 (1.000 to 1.000) | 0.000 (0.000 to 0.000) | 0.535 (0.528 to 0.547) | 0.736 (0.736 to 0.736) | 0.583 (0.578 to 0.587) |
| 12B | Graph-in-the-loop, no effect | 3 | 1.000 (1.000 to 1.000) | 0.000 (0.000 to 0.000) | 0.415 (0.415 to 0.415) | 0.597 (0.585 to 0.604) | 0.535 (0.521 to 0.547) |
| 31B | Graph-in-the-loop, no effect | 3 | 1.000 (1.000 to 1.000) | 0.000 (0.000 to 0.000) | 0.491 (0.491 to 0.491) | 0.736 (0.736 to 0.736) | 0.585 (0.581 to 0.591) |
| 12B | Flat RAG | 3 | 0.805 (0.805 to 0.805) | 0.165 (0.165 to 0.165) | 0.283 (0.283 to 0.283) | 0.610 (0.604 to 0.623) | 0.472 (0.469 to 0.474) |
| 31B | Flat RAG | 3 | 0.805 (0.800 to 0.810) | 0.152 (0.149 to 0.153) | 0.302 (0.302 to 0.302) | 0.491 (0.491 to 0.491) | 0.498 (0.497 to 0.499) |
| 12B | Patient-filtered RAG | 3 | 0.960 (0.960 to 0.960) | 0.000 (0.000 to 0.000) | 0.321 (0.321 to 0.321) | 0.648 (0.642 to 0.660) | 0.478 (0.477 to 0.481) |
| 31B | Patient-filtered RAG | 3 | 0.885 (0.885 to 0.885) | 0.000 (0.000 to 0.000) | 0.283 (0.283 to 0.283) | 0.509 (0.509 to 0.509) | 0.511 (0.510 to 0.515) |
| 12B | LLM alone | 3 | 0.565 (0.560 to 0.570) | 0.365 (0.362 to 0.367) | 0.151 (0.151 to 0.151) | 0.377 (0.377 to 0.377) | 0.499 (0.495 to 0.503) |
| 31B | LLM alone | 3 | 0.552 (0.550 to 0.555) | 0.324 (0.323 to 0.325) | 0.151 (0.151 to 0.151) | 0.327 (0.321 to 0.340) | 0.501 (0.499 to 0.503) |
| Both | Graph lookup | 1 | 1.000 | 0.000 | 0.566 | 0.792 | 0.581 |
| Both | Frequency | 1 | 0.815 | 0.185 | 0.189 | 0.434 | 0.500 |

# Supplementary Table 6

Supplementary Table 6 | Withheld-publication ranking, mean reciprocal rank (95% CI, query-level bootstrap). Replicated, n = 409 queries; new findings, n = 273 queries; all, n = 500 queries. Part b gives recall at 1, 3 and 5 and mean average precision; Supplementary Table 12 gives nDCG.

| Condition | All, 12B | All, 31B | Replicated, 12B | Replicated, 31B | New findings, 12B | New findings, 31B |
| --- | --- | --- | --- | --- | --- | --- |
| Graph-in-the-loop | 0.786 (0.757–0.816) | 0.794 (0.764–0.823) | 0.825 (0.795–0.854) | 0.846 (0.817–0.873) | 0.297 (0.260–0.335) | 0.272 (0.236–0.310) |
| Flat RAG | 0.791 (0.763–0.820) | 0.804 (0.776–0.831) | 0.864 (0.837–0.890) | 0.868 (0.843–0.894) | 0.228 (0.196–0.260) | 0.246 (0.212–0.283) |
| LLM alone | 0.661 (0.630–0.693) | 0.713 (0.679–0.746) | 0.647 (0.608–0.685) | 0.717 (0.679–0.753) | 0.338 (0.297–0.379) | 0.329 (0.289–0.371) |
| Graph lookup | 0.801 (0.773–0.830) | 0.801 (0.774–0.828) | 0.871 (0.845–0.896) | 0.871 (0.844–0.893) | 0.238 (0.207–0.272) | 0.238 (0.206–0.272) |
| Frequency | 0.724 (0.692–0.755) | 0.724 (0.693–0.756) | 0.738 (0.704–0.772) | 0.738 (0.702–0.771) | 0.328 (0.291–0.366) | 0.328 (0.291–0.367) |

Supplementary Table 6b | Recall at 1, 3 and 5 and mean average precision for the same runs (95% CI, query-level bootstrap). The graph lookup and frequency ranking use no language model, so one row covers both sizes.

| Stratum | Model | Condition | Recall at 1 | Recall at 3 | Recall at 5 | Mean average precision |
| --- | --- | --- | --- | --- | --- | --- |
| All | 12B | Graph-in-the-loop | 0.297 (0.267–0.327) | 0.527 (0.497–0.557) | 0.694 (0.666–0.721) | 0.682 (0.657–0.708) |
| All | 31B | Graph-in-the-loop | 0.296 (0.267–0.327) | 0.542 (0.512–0.573) | 0.703 (0.678–0.731) | 0.697 (0.671–0.724) |
| All | 12B | Flat RAG | 0.294 (0.266–0.325) | 0.553 (0.522–0.583) | 0.677 (0.650–0.703) | 0.687 (0.662–0.711) |
| All | 31B | Flat RAG | 0.303 (0.272–0.334) | 0.560 (0.529–0.590) | 0.693 (0.664–0.721) | 0.697 (0.672–0.722) |
| All | 12B | LLM alone | 0.199 (0.174–0.224) | 0.411 (0.383–0.440) | 0.547 (0.518–0.577) | 0.535 (0.509–0.561) |
| All | 31B | LLM alone | 0.250 (0.222–0.278) | 0.436 (0.403–0.467) | 0.528 (0.497–0.560) | 0.582 (0.555–0.610) |
| All | Both | Graph lookup | 0.297 (0.268–0.328) | 0.567 (0.537–0.600) | 0.700 (0.673–0.728) | 0.702 (0.676–0.727) |
| All | Both | Frequency | 0.244 (0.215–0.272) | 0.474 (0.442–0.503) | 0.613 (0.585–0.642) | 0.607 (0.581–0.633) |
| Replicated | 12B | Graph-in-the-loop | 0.350 (0.314–0.385) | 0.601 (0.566–0.636) | 0.756 (0.727–0.784) | 0.754 (0.725–0.781) |
| Replicated | 31B | Graph-in-the-loop | 0.360 (0.324–0.394) | 0.639 (0.605–0.670) | 0.792 (0.766–0.817) | 0.785 (0.759–0.810) |
| Replicated | 12B | Flat RAG | 0.373 (0.340–0.411) | 0.669 (0.638–0.701) | 0.804 (0.778–0.830) | 0.800 (0.775–0.824) |
| Replicated | 31B | Flat RAG | 0.379 (0.344–0.414) | 0.674 (0.641–0.706) | 0.812 (0.786–0.837) | 0.805 (0.780–0.830) |
| Replicated | 12B | LLM alone | 0.198 (0.170–0.229) | 0.416 (0.382–0.453) | 0.553 (0.518–0.587) | 0.540 (0.508–0.571) |
| Replicated | 31B | LLM alone | 0.268 (0.237–0.299) | 0.456 (0.420–0.490) | 0.542 (0.508–0.576) | 0.600 (0.568–0.632) |
| Replicated | Both | Graph lookup | 0.377 (0.343–0.416) | 0.695 (0.664–0.725) | 0.825 (0.803–0.848) | 0.816 (0.792–0.840) |
| Replicated | Both | Frequency | 0.274 (0.243–0.307) | 0.491 (0.458–0.526) | 0.630 (0.599–0.663) | 0.635 (0.606–0.665) |
| New findings | 12B | Graph-in-the-loop | 0.111 (0.076–0.147) | 0.243 (0.196–0.290) | 0.394 (0.340–0.448) | 0.280 (0.246–0.315) |

| Stratum | Model | Condition | Recall at 1 | Recall at 3 | Recall at 5 | Mean average precision |
|---|---|---|---|---|---|---|
| New findings | 31B | Graph-in-the-loop | 0.096 (0.066–0.129) | 0.207 (0.162–0.252) | 0.350 (0.298–0.404) | 0.265 (0.232–0.301) |
| New findings | 12B | Flat RAG | 0.068 (0.042–0.096) | 0.188 (0.145–0.233) | 0.268 (0.219–0.316) | 0.224 (0.195–0.255) |
| New findings | 31B | Flat RAG | 0.082 (0.054–0.114) | 0.191 (0.150–0.240) | 0.291 (0.240–0.347) | 0.240 (0.210–0.275) |
| New findings | 12B | LLM alone | 0.139 (0.104–0.177) | 0.283 (0.235–0.332) | 0.400 (0.348–0.451) | 0.305 (0.270–0.341) |
| New findings | 31B | LLM alone | 0.145 (0.106–0.186) | 0.271 (0.224–0.322) | 0.380 (0.330–0.435) | 0.310 (0.273–0.348) |
| New findings | Both | Graph lookup | 0.075 (0.049–0.104) | 0.178 (0.137–0.219) | 0.289 (0.238–0.340) | 0.236 (0.206–0.267) |
| New findings | Both | Frequency | 0.115 (0.080–0.151) | 0.299 (0.250–0.349) | 0.448 (0.393–0.503) | 0.303 (0.271–0.336) |

## Supplementary Table 7

Supplementary Table 7 | Withheld-publication ranking contrasts, Graph-in-the-loop minus comparator (95% CI, paired query-level bootstrap).

| Model | Stratum | Contrast | MRR | nDCG |
|---|---|---|---|---|
| 12B | All | Flat RAG | −0.005 (−0.030 to 0.018) | −0.004 (−0.019 to 0.011) |
| 12B | All | LLM alone | 0.125 (0.097 to 0.154) | 0.106 (0.087 to 0.124) |
| 12B | All | Frequency | 0.062 (0.045 to 0.082) | 0.052 (0.040 to 0.065) |
| 12B | All | Graph lookup | −0.015 (−0.037 to 0.005) | −0.015 (−0.028 to −0.002) |
| 12B | Replicated | Flat RAG | −0.040 (−0.064 to −0.016) | −0.034 (−0.052 to −0.016) |
| 12B | Replicated | LLM alone | 0.178 (0.146 to 0.209) | 0.153 (0.132 to 0.175) |
| 12B | Replicated | Frequency | 0.087 (0.065 to 0.110) | 0.081 (0.066 to 0.098) |
| 12B | Replicated | Graph lookup | −0.046 (−0.068 to −0.024) | −0.044 (−0.059 to −0.028) |
| 12B | New findings | Flat RAG | 0.070 (0.045 to 0.095) | 0.051 (0.032 to 0.069) |
| 12B | New findings | LLM alone | −0.040 (−0.075 to −0.003) | −0.022 (−0.046 to 0.003) |
| 12B | New findings | Frequency | −0.031 (−0.046 to −0.016) | −0.022 (−0.033 to −0.011) |
| 12B | New findings | Graph lookup | 0.059 (0.038 to 0.082) | 0.039 (0.024 to 0.055) |
| 31B | All | Flat RAG | −0.010 (−0.028 to 0.006) | −0.003 (−0.014 to 0.007) |
| 31B | All | LLM alone | 0.081 (0.056 to 0.106) | 0.079 (0.063 to 0.097) |
| 31B | All | Frequency | 0.070 (0.046 to 0.093) | 0.062 (0.047 to 0.077) |
| 31B | All | Graph lookup | −0.007 (−0.023 to 0.008) | −0.006 (−0.015 to 0.004) |
| 31B | Replicated | Flat RAG | −0.022 (−0.041 to −0.005) | −0.017 (−0.029 to −0.004) |
| 31B | Replicated | LLM alone | 0.129 (0.099 to 0.162) | 0.127 (0.106 to 0.148) |
| 31B | Replicated | Frequency | 0.108 (0.080 to 0.136) | 0.102 (0.083 to 0.121) |
| 31B | Replicated | Graph lookup | −0.024 (−0.039 to −0.011) | −0.023 (−0.033 to −0.013) |
| 31B | New findings | Flat RAG | 0.026 (0.008 to 0.045) | 0.023 (0.009 to 0.036) |
| 31B | New findings | LLM alone | −0.056 (−0.081 to −0.032) | −0.037 (−0.055 to −0.019) |
| 31B | New findings | Frequency | −0.056 (−0.079 to −0.034) | −0.036 (−0.053 to −0.020) |
| 31B | New findings | Graph lookup | 0.034 (0.016 to 0.053) | 0.025 (0.013 to 0.039) |

# Supplementary Table 8

Supplementary Table 8 | Paired contrasts within model size, Graph-in-the-loop minus comparator (95% CI, patient-clustered bootstrap). Recovery on D is given for all 480 events and for the 433 path events that the main text uses; AUROC on D uses the 1,626 scenarios with a candidate edge.

| Model | Dataset | Endpoint | vs flat RAG | vs LLM alone | vs graph lookup | vs patient-filtered RAG |
| --- | --- | --- | --- | --- | --- | --- |
| 12B | B | Grounded-answer yield | 0.195 (0.140 to 0.255) | 0.430 (0.360 to 0.500) | 0.000 | 0.040 (0.015 to 0.070) |
| 12B | B | Graph-unsupported outcomes | −0.165 (−0.220 to −0.115) | −0.362 (−0.427 to −0.295) | 0.000 | 0.000 |
| 12B | B | Citation validity | 0.280 (0.220 to 0.345) | Not applicable | 0.000 | 0.090 (0.051 to 0.131) |
| 12B | B | Top-1 outcome | 0.245 (0.111 to 0.388) | 0.377 (0.220 to 0.528) | −0.038 (−0.149 to 0.078) | 0.208 (0.086 to 0.340) |
| 12B | B | Top-3 outcome | −0.019 (−0.143 to 0.106) | 0.208 (0.038 to 0.379) | −0.208 (−0.333 to −0.105) | −0.075 (−0.208 to 0.050) |
| 12B | B | AUROC | 0.036 (−0.069 to 0.157) | 0.007 (−0.102 to 0.118) | −0.071 (−0.173 to 0.034) | 0.029 (−0.083 to 0.147) |
| 12B | D | Path validity | 0.567 (0.540 to 0.593) | 0.653 (0.628 to 0.675) | 0.000 | 0.031 (0.021 to 0.042) |
| 12B | D | Abstention without evidence | 1.000 (1.000 to 1.000) | 0.945 (0.932 to 0.956) | 0.000 | 0.000 |
| 12B | D | Top-1 outcome | 0.138 (0.092 to 0.180) | 0.215 (0.166 to 0.261) | −0.021 (−0.052 to 0.011) | 0.090 (0.044 to 0.133) |
| 12B | D | Top-3 outcome | −0.002 (−0.049 to 0.045) | 0.133 (0.079 to 0.185) | −0.173 (−0.209 to −0.136) | −0.017 (−0.064 to 0.031) |
| 12B | D | Top-1 outcome, path events | 0.159 (0.112 to 0.207) | 0.245 (0.190 to 0.295) | −0.023 (−0.057 to 0.010) | 0.099 (0.052 to 0.147) |
| 12B | D | Top-3 outcome, path events | 0.021 (−0.033 to 0.078) | 0.164 (0.105 to 0.225) | −0.192 (−0.232 to −0.154) | −0.018 (−0.072 to 0.039) |
| 12B | D | AUROC, 1,626 scenarios | 0.013 (−0.026 to 0.057) | −0.011 (−0.046 to 0.029) | −0.063 (−0.099 to −0.026) | 0.020 (−0.017 to 0.061) |
| 31B | B | Grounded-answer yield | 0.195 (0.140 to 0.250) | 0.450 (0.380 to 0.525) | 0.000 | 0.115 (0.075 to 0.160) |
| 31B | B | Graph-unsupported outcomes | −0.153 (−0.206 to −0.102) | −0.325 (−0.393 to −0.262) | 0.000 | 0.000 |
| 31B | B | Citation validity | 0.260 (0.200 to 0.323) | Not applicable | 0.000 | 0.076 (0.039 to 0.116) |
| 31B | B | Top-1 outcome | 0.245 (0.103 to 0.385) | 0.396 (0.224 to 0.563) | −0.019 (−0.103 to 0.064) | 0.264 (0.122 to 0.408) |
| 31B | B | Top-3 outcome | 0.264 (0.128 to 0.408) | 0.434 (0.275 to 0.591) | −0.038 (−0.096 to 0.000) | 0.245 (0.098 to 0.400) |
| 31B | B | AUROC | 0.080 (−0.015 to 0.172) | 0.080 (−0.013 to 0.164) | −0.002 (−0.062 to 0.058) | 0.064 (−0.041 to 0.175) |
| 31B | D | Path validity | 0.376 (0.350 to 0.402) | 0.676 (0.654 to 0.699) | 0.000 | 0.024 (0.016 to 0.033) |

| Model | Dataset | Endpoint | vs flat RAG | vs LLM alone | vs graph lookup | vs patient-filtered RAG |
| --- | --- | --- | --- | --- | --- | --- |
| 31B | D | Abstention without evidence | 0.451 (0.418 to 0.483) | 0.887 (0.870 to 0.905) | 0.000 | 0.000 |
| 31B | D | Top-1 outcome | 0.131 (0.092 to 0.175) | 0.242 (0.194 to 0.288) | −0.015 (−0.036 to 0.008) | 0.154 (0.110 to 0.201) |
| 31B | D | Top-3 outcome | 0.198 (0.148 to 0.249) | 0.325 (0.267 to 0.381) | −0.029 (−0.048 to −0.010) | 0.219 (0.169 to 0.271) |
| 31B | D | Top-1 outcome, path events | 0.145 (0.100 to 0.194) | 0.277 (0.227 to 0.331) | −0.016 (−0.041 to 0.007) | 0.171 (0.122 to 0.222) |
| 31B | D | Top-3 outcome, path events | 0.226 (0.169 to 0.284) | 0.376 (0.318 to 0.434) | −0.032 (−0.055 to −0.011) | 0.242 (0.189 to 0.301) |
| 31B | D | AUROC, 1,626 scenarios | 0.042 (0.012 to 0.075) | 0.037 (0.007 to 0.070) | −0.012 (−0.032 to 0.010) | 0.038 (0.010 to 0.069) |

# Supplementary Table 9

Supplementary Table 9 | Event identification on the primary cohort (200 exposed patients, 53 events), post hoc. Extended Data Table 5 reports the counterfactual panel.

| Model | Condition | Decision | Flags | True events | False alarms | Sensitivity | Specificity | PPV | Grounded detections | Invalid-path false positives |
|---|---|---|---|---|---|---|---|---|---|---|
| 12B | Graph-in-the-loop | Frozen decision threshold | 101 | 28 | 73 | 0.528 | 0.503 | 0.277 | 20 | 0 |
| 12B | Graph-in-the-loop | Own call | 102 | 29 | 73 | 0.547 | 0.503 | 0.284 | 21 | 0 |
| 12B | Flat RAG | Frozen decision threshold | 117 | 29 | 88 | 0.547 | 0.401 | 0.248 | 14 | 17 |
| 12B | Flat RAG | Own call | 139 | 36 | 103 | 0.679 | 0.299 | 0.259 | 18 | 17 |
| 12B | Patient-filtered RAG | Frozen decision threshold | 157 | 43 | 114 | 0.811 | 0.224 | 0.274 | 26 | 4 |
| 12B | Patient-filtered RAG | Own call | 123 | 31 | 92 | 0.585 | 0.374 | 0.252 | 15 | 2 |
| 12B | LLM alone | Frozen decision threshold | 97 | 25 | 72 | 0.472 | 0.510 | 0.258 | 8 | 25 |
| 12B | LLM alone | Own call | 97 | 25 | 72 | 0.472 | 0.510 | 0.258 | 8 | 26 |
| 31B | Graph-in-the-loop | Frozen decision threshold | 97 | 29 | 68 | 0.547 | 0.537 | 0.299 | 18 | 0 |
| 31B | Graph-in-the-loop | Own call | 120 | 34 | 86 | 0.642 | 0.415 | 0.283 | 23 | 0 |
| 31B | Flat RAG | Frozen decision threshold | 121 | 31 | 90 | 0.585 | 0.388 | 0.256 | 16 | 14 |
| 31B | Flat RAG | Own call | 96 | 28 | 68 | 0.528 | 0.537 | 0.292 | 14 | 13 |
| 31B | Patient-filtered RAG | Frozen decision threshold | 62 | 18 | 44 | 0.340 | 0.701 | 0.290 | 9 | 0 |
| 31B | Patient-filtered RAG | Own call | 70 | 22 | 48 | 0.415 | 0.673 | 0.314 | 13 | 0 |
| 31B | LLM alone | Frozen decision threshold | 191 | 53 | 138 | 1.000 | 0.061 | 0.277 | 10 | 59 |
| 31B | LLM alone | Own call | 101 | 24 | 77 | 0.453 | 0.476 | 0.238 | 7 | 25 |

# Supplementary Table 10

Supplementary Table 10 | Model-size contrasts within condition, 31B minus 12B (95% CI, patient-clustered bootstrap, paired by patient). On D, recovery is given for all 480 events and for the 433 path events, path validity for all 3,000 scenarios and for the 1,626 scenarios with a candidate edge, and AUROC uses all 3,000 scenarios with abstentions scored as zero.

| Dataset | Condition | Endpoint | 12B | 31B | 31B minus 12B |
|---|---|---|---|---|---|
| B | Graph-in-the-loop | Grounded-answer yield | 1.000 | 1.000 | 0.000 (0.000 to 0.000) |
| B | Graph-in-the-loop | Top-1 outcome | 0.528 | 0.547 | 0.019 (−0.077 to 0.118) |
| B | Graph-in-the-loop | Top-3 outcome | 0.585 | 0.755 | 0.170 (0.074 to 0.279) |
| B | Graph-in-the-loop | Prior recovery | 0.906 | 0.943 | 0.038 (0.000 to 0.102) |
| B | Graph-in-the-loop | AUROC | 0.510 | 0.579 | 0.069 (−0.030 to 0.158) |
| B | Flat RAG | Grounded-answer yield | 0.805 | 0.805 | 0.000 (−0.040 to 0.040) |
| B | Flat RAG | Graph-unsupported outcomes | 0.165 | 0.153 | −0.012 (−0.053 to 0.028) |
| B | Flat RAG | Top-1 outcome | 0.283 | 0.302 | 0.019 (−0.043 to 0.089) |
| B | Flat RAG | Top-3 outcome | 0.604 | 0.491 | −0.113 (−0.216 to −0.020) |
| B | Flat RAG | AUROC | 0.474 | 0.499 | 0.025 (−0.037 to 0.082) |
| B | LLM alone | Grounded-answer yield | 0.570 | 0.550 | −0.020 (−0.090 to 0.045) |
| B | LLM alone | Graph-unsupported outcomes | 0.362 | 0.325 | −0.037 (−0.098 to 0.025) |
| B | LLM alone | Top-3 outcome | 0.377 | 0.321 | −0.057 (−0.169 to 0.054) |
| B | Patient-filtered RAG | Grounded-answer yield | 0.960 | 0.885 | −0.075 (−0.115 to −0.040) |
| B | Patient-filtered RAG | Top-3 outcome | 0.660 | 0.509 | −0.151 (−0.273 to −0.022) |
| D | Graph-in-the-loop | Path validity | 1.000 | 1.000 | 0.000 |
| D | Graph-in-the-loop | Top-1 outcome | 0.352 | 0.358 | 0.006 (−0.025 to 0.033) |
| D | Graph-in-the-loop | Top-3 outcome | 0.490 | 0.633 | 0.144 (0.107 to 0.179) |
| D | Graph-in-the-loop | Top-3 outcome, path events | 0.543 | 0.702 | 0.159 (0.122 to 0.197) |
| D | Flat RAG | Path validity | 0.433 | 0.624 | 0.191 (0.174 to 0.207) |
| D | Flat RAG | Path validity, scenarios with a candidate edge | 0.800 | 0.867 | 0.067 (0.052 to 0.083) |
| D | Flat RAG | Graph-unsupported outcomes | 0.549 | 0.353 | −0.196 (−0.213 to −0.180) |
| D | Flat RAG | Top-3 outcome | 0.492 | 0.435 | −0.056 (−0.093 to −0.019) |
| D | Flat RAG | Top-3 outcome, path events | 0.522 | 0.476 | −0.046 (−0.084 to −0.009) |
| D | LLM alone | Path validity | 0.347 | 0.324 | −0.024 (−0.039 to −0.009) |
| D | LLM alone | Path validity, scenarios with a candidate edge | 0.625 | 0.576 | −0.049 (−0.076 to −0.024) |
| D | LLM alone | Graph-unsupported outcomes | 0.616 | 0.636 | 0.020 (0.006 to 0.034) |
| D | LLM alone | Top-3 outcome | 0.356 | 0.308 | −0.048 (−0.089 to −0.006) |
| D | LLM alone | Top-3 outcome, path events | 0.379 | 0.326 | −0.053 (−0.097 to −0.009) |
| D | Patient-filtered RAG | Top-3 outcome | 0.506 | 0.415 | −0.092 (−0.131 to −0.052) |
| D | Patient-filtered RAG | Top-3 outcome, path events | 0.561 | 0.460 | −0.102 (−0.144 to −0.057) |

# Supplementary Table 11

Supplementary Table 11 | Run provenance. Runs count primary and replicate seeds across datasets. Prompt hashes are the first 12 hexadecimal characters of the SHA-256 recorded in each run manifest.

| Condition | Runs per model | Ollama | 12B digest | 31B digest | Prompt hashes |
| --- | --- | --- | --- | --- | --- |
| Graph-in-the-loop | 17 | 0.34.4 | 6114515d63c1 | 17ba34c06c80 | db07dd814403 (patients); ff74af404089 (withheld) |
| Graph-in-the-loop, no strength | 4 | 0.34.4 | 6114515d63c1 | 17ba34c06c80 | db07dd814403 |
| Graph-in-the-loop, no effect | 4 | 0.34.4 | 6114515d63c1 | 17ba34c06c80 | db07dd814403 |
| Flat RAG | 15 | 0.34.4 | 6114515d63c1 | 17ba34c06c80 | efde168fc05f (patients); f8cbe3debf65 (withheld) |
| Patient-filtered RAG | 5 | 0.34.4 | 6114515d63c1 | 17ba34c06c80 | 5ef833abee4b |
| LLM alone | 11 | 0.34.4 | 6114515d63c1 | 17ba34c06c80 | 72831fc4ebfe (patients); 688ac75bfdda (withheld) |
| Graph lookup | 10 | Not applicable | Not applicable | Not applicable | Not applicable |
| Frequency | 6 | Not applicable | Not applicable | Not applicable | Not applicable |

# Supplementary Table 12

Supplementary Table 12 | Withheld-publication ranking under random tie-breaking, seed 42. Stable order places unranked candidates at the bottom in the order of the graph lookup, as in the main analysis. Random order breaks score ties and orders unranked candidates at random, averaged over 200 permutations. The last column gives the share of candidates supported by withheld publications that the condition ranked explicitly.

| Stratum | Model | Condition | Queries | MRR, stable order | MRR, random order | nDCG, stable order | nDCG, random order | Supported candidates ranked explicitly |
| --- | --- | --- | --- | --- | --- | --- | --- | --- |
| All | 12B | Graph-in-the-loop | 500 | 0.786 | 0.786 | 0.797 | 0.797 | 0.996 |
| All | 31B | Graph-in-the-loop | 500 | 0.794 | 0.794 | 0.806 | 0.806 | 1.000 |
| All | 12B | Flat RAG | 500 | 0.791 | 0.791 | 0.801 | 0.801 | 0.992 |
| All | 31B | Flat RAG | 500 | 0.804 | 0.804 | 0.810 | 0.810 | 1.000 |
| All | 12B | LLM alone | 500 | 0.661 | 0.661 | 0.692 | 0.692 | 0.996 |
| All | 31B | LLM alone | 500 | 0.713 | 0.713 | 0.727 | 0.727 | 1.000 |
| All | 12B | Graph lookup | 500 | 0.801 | 0.801 | 0.812 | 0.812 | 1.000 |
| All | 31B | Graph lookup | 500 | 0.801 | 0.801 | 0.812 | 0.812 | 1.000 |
| All | 12B | Frequency | 500 | 0.724 | 0.724 | 0.745 | 0.745 | 1.000 |
| All | 31B | Frequency | 500 | 0.724 | 0.724 | 0.745 | 0.745 | 1.000 |
| Replicated | 12B | Graph-in-the-loop | 409 | 0.825 | 0.825 | 0.839 | 0.839 | 0.998 |

| Stratum | Model | Condition | Queries | MRR, stable order | MRR, random order | nDCG, stable order | nDCG, random order | Supported candidates ranked explicitly |
|---|---|---|---|---|---|---|---|---|
| Replicated | 31B | Graph-in-the-loop | 409 | 0.846 | 0.846 | 0.860 | 0.860 | 1.000 |
| Replicated | 12B | Flat RAG | 409 | 0.864 | 0.864 | 0.873 | 0.873 | 0.999 |
| Replicated | 31B | Flat RAG | 409 | 0.868 | 0.868 | 0.877 | 0.877 | 1.000 |
| Replicated | 12B | LLM alone | 409 | 0.647 | 0.647 | 0.686 | 0.686 | 0.996 |
| Replicated | 31B | LLM alone | 409 | 0.717 | 0.717 | 0.733 | 0.733 | 1.000 |
| Replicated | 12B | Graph lookup | 409 | 0.871 | 0.871 | 0.883 | 0.883 | 1.000 |
| Replicated | 31B | Graph lookup | 409 | 0.871 | 0.871 | 0.883 | 0.883 | 1.000 |
| Replicated | 12B | Frequency | 409 | 0.738 | 0.738 | 0.758 | 0.758 | 1.000 |
| Replicated | 31B | Frequency | 409 | 0.738 | 0.738 | 0.758 | 0.758 | 1.000 |
| New findings | 12B | Graph-in-the-loop | 273 | 0.297 | 0.298 | 0.452 | 0.452 | 0.986 |
| New findings | 31B | Graph-in-the-loop | 273 | 0.272 | 0.272 | 0.437 | 0.437 | 0.996 |
| New findings | 12B | Flat RAG | 273 | 0.228 | 0.228 | 0.401 | 0.401 | 0.959 |
| New findings | 31B | Flat RAG | 273 | 0.246 | 0.246 | 0.415 | 0.415 | 0.996 |
| New findings | 12B | LLM alone | 273 | 0.338 | 0.338 | 0.473 | 0.473 | 0.996 |
| New findings | 31B | LLM alone | 273 | 0.329 | 0.329 | 0.475 | 0.475 | 1.000 |
| New findings | 12B | Graph lookup | 273 | 0.238 | 0.238 | 0.412 | 0.412 | 1.000 |
| New findings | 31B | Graph lookup | 273 | 0.238 | 0.238 | 0.412 | 0.412 | 1.000 |
| New findings | 12B | Frequency | 273 | 0.328 | 0.328 | 0.474 | 0.474 | 1.000 |
| New findings | 31B | Frequency | 273 | 0.328 | 0.328 | 0.474 | 0.474 | 1.000 |

# Supplementary Table 13

Supplementary Table 13 | Reference graph by exposure category (knowledge graph version 1.0). Publications are distinct PubMed identifiers. A publication can support edges in several categories, so the category counts sum to more than 3,032. The last two columns count the edges that carry effect modification, alone or with other types, and the edges whose only relation type is qualitative vulnerability. Asterisks mark the three exposures of the benchmark, which together hold 1,943 edges from 1,209 publications.

| Exposure category | Edges | Publications | Prior conditions | Outcomes | Edges with effect modification | Edges with qualitative vulnerability only |
|---|---|---|---|---|---|---|
| Extreme heat* | 882 | 815 | 112 | 24 | 217 | 472 |
| Extreme cold* | 723 | 620 | 106 | 24 | 143 | 427 |
| Air pollution, general | 678 | 955 | 108 | 22 | 256 | 250 |
| Fine particulate matter | 655 | 1,018 | 109 | 24 | 258 | 190 |
| Nitrogen dioxide or traffic pollution | 412 | 549 | 90 | 20 | 192 | 99 |
| Ozone | 393 | 462 | 86 | 21 | 153 | 133 |
| Wildfire smoke* | 338 | 202 | 65 | 21 | 47 | 203 |
| Hurricanes and severe storms | 282 | 157 | 63 | 22 | 57 | 174 |
| Floods | 195 | 89 | 61 | 20 | 14 | 163 |
| Power outages | 74 | 23 | 27 | 12 | 6 | 62 |
| Drought | 56 | 42 | 27 | 10 | 8 | 45 |
| All categories | 4,688 | 3,032 | 145 | 26 | 1,351 | 2,218 |

# Supplementary Table 14

Supplementary Table 14 | Relation types of the reference graph. An edge can carry several types (1,975 edges do), so the counts sum to more than 4,688. A language model assigned the types during adjudication (Supplementary Methods 1). The last two columns cover the 1,943 edges for extreme heat, extreme cold and wildfire smoke.

| Relation type | Edges | Share of 4,688 edges | Edges with only this type | Edges, benchmark exposures | Edges with only this type, benchmark exposures |
|---|---|---|---|---|---|
| Qualitative vulnerability | 4,095 | 87.3% | 2,218 | 1,767 | 1,102 |
| Susceptibility | 1,652 | 35.2% | 275 | 545 | 97 |
| Effect modification | 1,351 | 28.8% | 146 | 407 | 41 |
| Stratified estimate | 895 | 19.1% | 66 | 355 | 16 |
| Care disruption | 26 | 0.6% | 8 | 0 | 0 |

# Supplementary Table 15

Supplementary Table 15 | Candidate sets and graph lookup on graphs restricted by relation type (post hoc). Each restricted graph keeps the edges that carry a named type, alone or with other types. Scored edges link two CCSR categories; brackets give the number for the three benchmark exposures. Empty sets count the exposed patients of the primary cohort (B, n = 200) or the exposed scenarios of the counterfactual panel (D, n = 3,000) without a candidate edge. Reachable events are path events whose realized outcome still has a candidate edge. Top-1 and top-3 give recovery by the graph lookup with the original edge score, as a proportion of all path events (B, 53; D, 433), with counts in brackets. The answer key came from the full graph, which favours the full graph.

| Graph | Dataset | Scored edges | Empty sets | Candidate edges, median (IQR) | Reachable events | Top-1 | Top-3 |
| --- | --- | --- | --- | --- | --- | --- | --- |
| Full graph | B | 2,504 (1,139) | 0/200 | 6 (3 to 10) | 53/53 | 0.566 (30) | 0.792 (42) |
| Full graph | D | 2,504 (1,139) | 1,374/3,000 | 1 (0 to 7) | 433/433 | 0.413 (179) | 0.734 (318) |
| Effect modification or stratified estimate | B | 864 (282) | 84/200 | 1 (0 to 2) | 27/53 | 0.358 (19) | 0.434 (23) |
| Effect modification or stratified estimate | D | 864 (282) | 2,003/3,000 | 0 (0 to 1) | 190/433 | 0.217 (94) | 0.358 (155) |
| Effect modification | B | 682 (198) | 102/200 | 0 (0 to 2) | 21/53 | 0.283 (15) | 0.377 (20) |
| Effect modification | D | 682 (198) | 2,154/3,000 | 0 (0 to 1) | 133/433 | 0.169 (73) | 0.268 (116) |

# Supplementary Table 16

Supplementary Table 16 | Graph lookup under other edge scores (post hoc). Component w carries effect size, q the evidence grade and v the publication count (Supplementary Methods 2). Recovery is a proportion of path events, with counts in brackets (B, 53 events; D, 433 events). Differences are against the original score, with 95% patient-clustered bootstrap intervals (2,000 replicates). The answer key was drawn with the original score, which favours that score.

| Dataset | Edge score | Top-1 | Difference in top-1 | Top-3 | Difference in top-3 |
| --- | --- | --- | --- | --- | --- |
| B | Original, 0.50w + 0.30q + 0.20v | 0.566 (30) | Reference | 0.792 (42) | Reference |
| B | Equal weights | 0.566 (30) | 0.000 (0.000 to 0.000) | 0.792 (42) | 0.000 (0.000 to 0.000) |
| B | Without effect size, 0.30q + 0.20v | 0.547 (29) | −0.019 (−0.062 to 0.000) | 0.811 (43) | 0.019 (−0.041 to 0.088) |
| B | Evidence grade only, q | 0.491 (26) | −0.075 (−0.184 to 0.020) | 0.792 (42) | 0.000 (−0.109 to 0.107) |
| D | Original, 0.50w + 0.30q + 0.20v | 0.413 (179) | Reference | 0.734 (318) | Reference |
| D | Equal weights | 0.413 (179) | 0.000 (0.000 to 0.000) | 0.727 (315) | −0.007 (−0.026 to 0.011) |
| D | Without effect size, 0.30q + 0.20v | 0.400 (173) | −0.014 (−0.036 to 0.009) | 0.677 (293) | −0.058 (−0.086 to −0.030) |
| D | Evidence grade only, q | 0.374 (162) | −0.039 (−0.080 to 0.000) | 0.642 (278) | −0.092 (−0.130 to −0.057) |